\pdfoutput=1
\documentclass[10pt,twocolumn,letterpaper]{article}

\usepackage[pagenumbers]{cvpr}

\usepackage{amsmath}
\usepackage{amssymb}
\usepackage{booktabs}
\usepackage{multirow}
\usepackage{colortbl}
\usepackage{tikz}
\usetikzlibrary{arrows.meta,positioning}

\definecolor{cvprblue}{rgb}{0.21,0.49,0.74}
\usepackage[pagebackref,breaklinks,colorlinks,allcolors=cvprblue]{hyperref}
\usepackage{orcidlink}

\newcommand{\method}{RPDrive\xspace}
\definecolor{keygeo}{HTML}{8E44D6}
\definecolor{keysem}{HTML}{1B9E77}
\definecolor{keydyn}{HTML}{E08A00}
\definecolor{keyqry}{HTML}{CC0099}
\newcommand{\keybox}[1]{\textcolor{#1}{\rule{0.9ex}{0.9ex}}}
\newcommand{\keyframe}[1]{{\setlength{\fboxsep}{0pt}\setlength{\fboxrule}{0.7pt}\textcolor{#1}{\fbox{\rule{0pt}{0.75ex}\rule{0.75ex}{0pt}}}}}

\title{\method: Rich Multi-Teacher Distillation for Plain Driving VLMs}

\author{%
Jesper Ericsson\,\orcidlink{0009-0006-4836-9423}\textsuperscript{1,2} \quad
Thomas Gustafsson\,\orcidlink{0009-0000-4549-1593}\textsuperscript{2} \quad
Mohammad Nazari\textsuperscript{2}\\
Truls Nyberg\,\orcidlink{0000-0002-2069-6581}\textsuperscript{1,2} \quad
Olov Andersson\,\orcidlink{0000-0001-7248-1112}\textsuperscript{1}\\[2pt]
\textsuperscript{1}KTH Royal Institute of Technology, Sweden \qquad
\textsuperscript{2}TRATON AB, Sweden\\[2pt]
{\tt\small \{jesperik, olovand\}@kth.se \quad \{thomas.gustafsson, mohammad.nazari, truls.nyberg\}@scania.com}
}

\begin{document}
\addtocontents{toc}{\protect\setcounter{tocdepth}{-10}}

\maketitle

\begin{abstract}
Vision-language models (VLMs) offer strong semantic reasoning for driving, but their 2D pre-training gives weak grounding in metric geometry and motion. Recent works distill 3D teacher features into added modules or tokens, inherit the teachers' errors, and learn motion from forecasts rather than observed flow. We introduce \method, a driving VLM that distills geometry, semantics, and scene flow into its existing visual tokens, with no extra parameters or costs at inference. Offline refinement with LiDAR corrects the geometry teacher's depth, and feature refitting carries the correction into the distillation targets. The flow teacher supplies motion observed between frames, and questions at prompted pixels train the model to state depth, semantics, and motion all in language. \method states depth more accurately than its raw teacher and other depth VLMs, surpasses larger models on spatial question answering, and has the lowest open-loop collision rate among compared methods, with no loss of general visual question answering ability beyond what regular language fine-tuning incurs. These results show that richer physical supervision can improve driving within a standard VLM.
Project page: \url{https://jesperik.github.io/rpdrive/}.
\end{abstract}

\section{Introduction}
\label{sec:intro}

\begin{figure}[t]
\centering
\includegraphics[width=\linewidth]{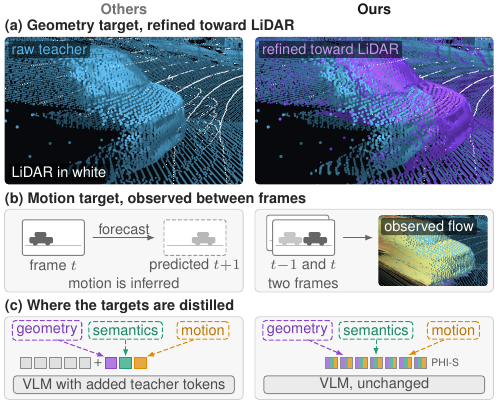}
\caption{\textbf{Rich at training, plain at inference.} The distillation targets are built from what the training data holds. (a)~The raw geometry teacher (blue) is off from LiDAR (white) on driving scenes, and we refine it (purple) toward LiDAR before distillation. (b)~Motion is typically inferred from forecasting, whereas we distill flow observed between frames. (c)~Multi-teacher models typically distill into added tokens for each teacher, whereas we distill into the patch tokens the VLM already has, balanced with PHI-S~\cite{ranzinger2024phis}, leaving the model architecture unchanged.}%
\label{fig:teaser}
\end{figure}

Vision-Language Models~\cite{radford2021clip,liu2023llava,qwen2025qwen3vl} (VLMs) have emerged as powerful reasoning modules in autonomous driving~\cite{tian2024drivevlm,drivelm2024,wang2024omnidrive,hwang2024emma,jiang2024senna}, offering open-vocabulary recognition and rich commonsense priors. However, because they are pre-trained on 2D and text data, they suffer from a representational deficiency in 3D space~\cite{yang2025vsibench,chen2024spatialvlm,ego3dbench2026,surds2025}. Existing spatial instruction tuning~\cite{drivelm2024,wang2024omnidrive} offers only sparse supervision, forcing models to infer depth, pose, and motion implicitly from 2D appearance~\cite{lecdrive2026,depthvlm2026}. Instead, we suggest that driving VLMs should anchor their visual representations in 3D scene geometry and dynamics, and have the ability to express these through language.

Prior work has attempted to close this 3D gap. One line supervises depth through text at prompted pixels, which lets a standard VLM reach expert accuracy~\cite{depthlm2025,cai2026vlm3} but relies on large data and training scale. A second~\cite{wang2026vggdrive,wu2025spatialmllm,fan2025vlm3r,li2026spacedrive,gui2026geocotdrive} passes features or predictions from a 3D foundation model~\cite{wang2025vggt,unidepthv2,lin2025depthanything3} into the VLM at inference, incurring the runtime overhead of an extra network. A third makes the training supervision dense, through a depth head~\cite{depthvlm2026,depthevidence2026,vlga2026} or by distilling frozen teachers that are dropped at inference~\cite{huang2025threedrs,spatiolm2026,omnispace2026,lecdrive2026,lastvla2026,shi20263dthinkvla,wozniak2026hilda}. These teachers are however distilled largely unchanged. Off-the-shelf geometry teachers often suffer from large depth errors on driving scenes~\cite{drivingdepth2026}, which the student inherits (\cref{fig:teaser}a), and motion is typically learned indirectly by predicting the future state~\cite{lastvla2026,coworldvla2026,fsdrive2025,tan2026lcdrive} rather than from observed flow (\cref{fig:teaser}b). The model itself typically changes as well, through added inputs such as camera poses or depth~\cite{omnispace2026,huang2025threedrs}, a network parallel to a frozen VLM~\cite{spatiolm2026}, or tokens added for each teacher~\cite{lecdrive2026,coworldvla2026,lastvla2026,qin2025covt} (\cref{fig:teaser}c). We ask: \emph{Can richer physical supervision improve driving within a standard VLM?}

We introduce \textbf{\method}, a driving VLM that is \emph{rich at training and plain at inference} (\cref{fig:teaser}). It distills geometry, semantics and scene flow from frozen teachers into the patch tokens the VLM already has, and learns to state the teacher outputs in language.

The training is rich because LiDAR can correct teacher geometry and observed video can supply motion targets. We first refine the geometry teacher's depth toward sparse LiDAR using learned Laplacian refinement. It moves points along their camera rays while penalizing changes to local surface structure. The teacher's features are then refitted~\cite{marigolddc2024} so that its frozen decoder reproduces the refined depth, carrying the correction into both depth and feature supervision. A flow teacher~\cite{sucar2026vdpm} reads every frame between the two keyframes the student sees and supplies \emph{observed} motion, and a semantic teacher~\cite{simeoni2025dinov3} adds dense semantics.

The model stays plain because the teachers densely supervise its native patch tokens. The teachers' feature spaces are balanced so that none dominates~\cite{heinrich2025radiov25,ranzinger2024phis}. Questions at prompted pixels teach the model to state the teachers' quantities as text, jointly with driving visual question answering (VQA), trajectory prediction as text, and general VQA. At inference, the teachers, the LiDAR and the calibration are dropped, and all text outputs come from the base architecture, with no extra parameters, tokens or inputs.

We find that the dense distillation improves spatial question answering, geometry refinement improves depth prediction, and scene-flow supervision improves motion-related driving answers. \method outperforms dedicated VLMs on depth prediction and larger VLMs on driving spatial VQA, and achieves the lowest collision rate among the compared methods in open-loop planning. Our contributions are:
\begin{itemize}
    \item \textbf{Perception through language.} We distill geometry, semantics, and scene flow from frozen teachers into a VLM's existing visual tokens, incurring no added model parameters or inference costs, and train it to state each of their quantities in language at prompted pixels. It states depth more accurately than other depth VLMs using dedicated decoders.
    \item \textbf{Refined geometry distillation targets.} We correct the teacher's depth with LiDAR before distillation, through a Laplacian refinement with learned weights, and refit its features so that the correction reaches the distillation targets. The refinement nearly halves the teacher's depth error while preserving its shape, and makes the student more accurate than the raw teacher.
    \item \textbf{Transfer to driving.} \method surpasses larger models on driving spatial VQA, and its language trajectories have the lowest collision rate in open-loop planning among the compared methods, with no loss of general VQA ability beyond what regular fine-tuning incurs.
\end{itemize}

\section{Related Work}
\label{sec:related}

\begin{figure*}[t]
\centering
\includegraphics[width=\textwidth]{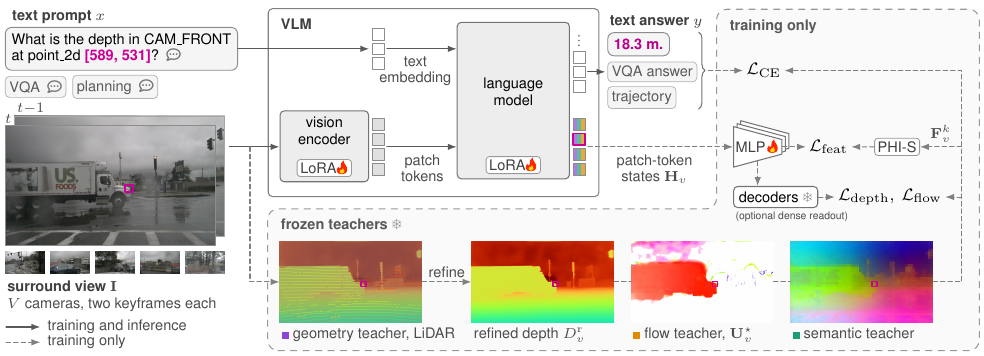}
\caption{\textbf{\method.} The VLM receives a prompt $x$ and the surround view $\mathbf{I}$ and keeps its architecture, with LoRA weights merged after training. Three frozen teachers supply \keybox{keygeo}~geometry, \keybox{keydyn}~motion, and \keybox{keysem}~dense semantics, and the geometry teacher's depth is first refined toward LiDAR (\cref{sec:method:targets}). One MLP head per teacher maps the patch-token states $\mathbf{H}_v$ to the PHI-S-balanced teacher features ($\mathcal{L}_{\mathrm{feat}}$), which the teachers' frozen decoders turn into depth and flow ($\mathcal{L}_{\mathrm{depth}}$, $\mathcal{L}_{\mathrm{flow}}$,~\cref{sec:method:alignment,sec:method:flow}). Perception questions about a \keyframe{keyqry}~prompted pixel, VQA and planning are answered as text and trained with $\mathcal{L}_{\mathrm{CE}}$ (\cref{sec:method:language}). Stage one trains the heads alone, and stage two adds the LoRA weights (\cref{sec:method:training}). At inference only the solid path remains, and the heads and decoders can be kept for an optional dense readout.}
\label{fig:method}
\end{figure*}

\paragraph{Distilling Teachers into VLMs.} Distillation transfers dense priors from teachers during training, incurring no extra inference cost. Single-teacher works align the VLM's visual tokens to one frozen 3D foundation model~\cite{huang2025threedrs,omnispace2026}, or distill into an adapter~\cite{shi20263dthinkvla} or a network beside a frozen VLM~\cite{spatiolm2026}. Multi-teacher works add semantic~\cite{simeoni2025dinov3}, segmentation~\cite{sam3} or video world model~\cite{jepa,cosmos} teachers, and distill each teacher's features from tokens of its own, as learnable tokens~\cite{lecdrive2026,coworldvla2026} or autoregressively generated thought tokens~\cite{lastvla2026,qin2025covt}. Drive-KD~\cite{drivekd2026} instead takes larger driving VLMs as its teachers. Non-distillation works supervise perception with 3D labels, through learnable query tokens and task heads~\cite{onedrive2026} or a separate perception expert~\cite{unidrivevla2026}. Metric depth is learned by a standard VLM from text supervision at prompted pixels, given enough data~\cite{depthlm2025,cai2026vlm3}, or through a dense head co-trained with language~\cite{depthvlm2026,depthevidence2026}. The most closely related distillation works are OmniSpace~\cite{omnispace2026} and LECDrive~\cite{lecdrive2026}. OmniSpace aligns the patch tokens directly to a single teacher, averaging its noisy targets over time rather than refining them. LECDrive distills three teachers, each into eight added learnable tokens per view, without including a motion teacher. Sharing one set of tokens among several teachers is the setting of agglomerative encoders~\cite{amradio,theia2024}, which standardize each teacher's features so that none dominates~\cite{ranzinger2024phis,heinrich2025radiov25}, a recipe since applied to driving perception backbones~\cite{drivezero2026}. We bring this balancing into the VLM and distill three teachers' features into the patch tokens the base model already has, incurring no extra parameters or inference runtime. We supervise teacher outputs as text answers at prompted pixels, training jointly on general VQA to preserve general capability.

\paragraph{Refining the Teacher.} A distilled student inherits its teacher's systematic errors~\cite{depthvlm2026}. In driving, LiDAR can be used to minimize those errors. Depth foundation models have been prompted or calibrated with LiDAR depth at inference~\cite{promptda2024,priorda2025}, and their depth has been aligned to LiDAR by global scale and shift to serve as training targets~\cite{dvgt2025,drivetok2026}. DrivingDepth~\cite{drivingdepth2026} shows a frozen 3D feedforward model to be far off on nuScenes~\cite{nuscenes2020} and learns a per-pixel scale correction of its depth from LiDAR prompts. The correction runs at inference requiring LiDAR input, and the corrected depth is the end product. Concurrently, FounRef~\cite{founref2026} refines a frozen depth prior toward LiDAR with a training-free quadratic solver, also at inference. Our refinement instead learns its weights from held-out LiDAR and is applied once, followed by a refit of the teacher's features, which the student then learns from. LiDAR data is therefore not needed at inference.

\paragraph{Motion in Driving VLMs.} Driving VLMs given several frames as input typically learn motion only through the answer loss~\cite{marcu2024lingoqa,nuinstruct2024}. Where motion is supervised, it is mostly as a forecast~\cite{tan2026lcdrive}, from which the student must infer motion indirectly. LaST-VLA~\cite{lastvla2026} and CoWorld-VLA~\cite{coworldvla2026} distill the features of video world models that predict future frames from a single image, and FSDrive~\cite{fsdrive2025} generates a future frame as a visual chain of thought. Occupancy flow has been supervised directly using occupancy-flow labels, where LiDAR is also given as input~\cite{drivepi2026}. Feed-forward 4D models now estimate 3D motion from image pairs~\cite{flow4r2026} or whole clips~\cite{sucar2026vdpm,any4d2025,zhang2026d4rt}, and driving geometry from streaming video~\cite{dvgt2v2026}. We distill scene flow alongside geometry and semantics from two-frame clips of each camera, so that observed motion enters the same patch tokens and can be expressed through language.

\section{Method}
\label{sec:method}

\Cref{fig:method} introduces \method, a pre-trained VLM with its architecture retained, and fine-tuned via multi-teacher distillation. Its input is a text prompt $x$ and two consecutive keyframes from each of $V$ surround-view cameras,
\begin{equation}
\mathbf{I} = \big\{\mathbf{I}_v\big\}_{v=1}^{V} \in \mathbb{R}^{2\times V\times H\times W\times 3}, \qquad \mathbf{I}_v = \big(I_v^{t-1}, I_v^{t}\big),
\label{eq:input}
\end{equation}
where $\mathbf{I}_v$ holds the previous and the current keyframe image of camera $v$. The VLM with parameters $\theta$ maps the inputs to the last-layer states $\mathbf{H}$ of its input tokens and to its generated text answer $y$ as
\begin{equation}
f_\theta(\mathbf{I}, x) = (\mathbf{H}, y),
\label{eq:model}
\end{equation}
where $y = (y_1,\dots,y_L)$ is decoded autoregressively from $p_\theta(y_l \mid y_{<l}, \mathbf{I}, x)$. Fine-tuning supervises both outputs. Dense teacher alignment acts on the $N$ vision patch tokens of each camera $v$, with states $\mathbf{H}_v\subset\mathbf{H}$, $\mathbf{H}_v\in\mathbb{R}^{N\times d}$, where $\mathbf{h}_{v,i}$ is the state of token $i$ (\cref{sec:method:alignment}). Pixel-level perception questions, VQA, and planning (\cref{sec:method:language}) all supervise $y$. At inference, \method answers all three through $y$ alone, remaining identical in architecture and parameter count to the base VLM. During training we supervise the model with three frozen teachers supplying 3D geometry~\cite{lin2025depthanything3}, dense semantics~\cite{simeoni2025dinov3}, and flow~\cite{sucar2026vdpm}. Driving depends on what is in the scene as well as on where it is and how it moves. The geometry and flow teachers describe surfaces and their motion. The semantic teacher adds dense appearance features. Through the perception questions, we make the readout of the teachers' quantities in text an explicit training task, teaching the VLM to express these through language.

\subsection{Teacher Targets}
\label{sec:method:targets}

We run each teacher $k\in\{\mathrm{geo},\mathrm{sem},\mathrm{flow}\}$ on each camera separately. Each returns a feature map $\mathbf{F}^k_v \in \mathbb{R}^{4N\times D_k}$ with one feature per teacher token, on a grid twice as fine as the patch tokens $\mathbf{H}_v$, so that four teacher tokens lie under each patch token. The geometry teacher gives the intermediate features that its frozen depth head $\mathcal{D}_{\mathrm{geo}}$ decodes, and through that head a relative depth map. The semantic teacher gives its last-layer patch features. The flow teacher gives the features of its decoder at the current and the previous keyframe and, through its frozen point head $\mathcal{D}_{\mathrm{flow}}$, the 3D points of both. Their difference is the scene flow of the current frame (\cref{sec:method:flow}). We cache the features per keyframe as the distillation targets (\cref{sec:supp:implementation}). Since the teachers' features differ in scale, we balance them with PHI-S~\cite{ranzinger2024phis}, as in the agglomerative RADIO encoders~\cite{amradio,heinrich2025radiov25}, and write $\tilde{\mathbf{F}}^k_{v,j}$ for the balanced feature of teacher token $j$.

\begin{figure}[t]
\centering
\includegraphics[width=0.85\linewidth]{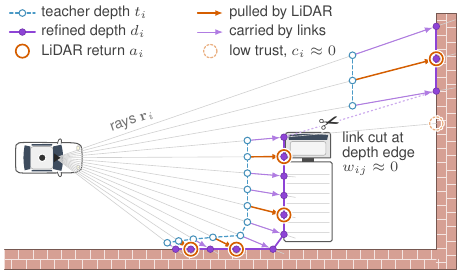}
\caption{\textbf{Refining the depth teacher.} Schematic of learned Laplacian refinement. Each pixel stays on its camera ray $\mathbf{r}_i$ and only its depth changes. LiDAR returns pull the pixels they hit, and the learnable links of~\cref{eq:laplacian} carry the change to their neighbors, so the refined surfaces keep the teacher's shape. The link $w_{ij}$ across the depth edge between the truck and the wall is ``cut'', so each surface moves on its own. A return that the LiDAR saw past the truck's edge receives a low trust $c_i$ and does not pull the truck.}
\label{fig:correction}
\end{figure}

\paragraph{Refining the depth teacher.} The teacher's depth is relative. One scale per view fitted to LiDAR removes its global error, but local errors remain~\cite{drivingdepth2026}, and a student distilled from it would inherit them. We therefore refine the teacher's depth toward LiDAR, using a Laplacian refinement with \emph{learned} weights. The idea is to move each point of the teacher's depth map along its camera ray until it meets the LiDAR, while keeping the local shape the teacher predicted. See~\cref{fig:correction} for a schematic overview.

We first scale the teacher's depth to meters by the median ratio of LiDAR to teacher depth in the view, with the keyframe's LiDAR sweep projected into the camera. Each pixel then keeps its position, and only its depth changes. With $t_i$ being the teacher's depth at pixel $i$ and $d_i$ its refined depth, its 3D point is $d_i\mathbf{r}_i$, where $\mathbf{r}_i$ back-projects the pixel through the camera intrinsics. The pixels hit by a LiDAR return form the set $\mathcal{A}$, with $a_i$ being the LiDAR depth anchor. The refined depths minimize the energy%
\begin{equation}
\begin{split}
E(d) = {}& \sum_{(i,j)} w_{ij}\,\frac{\lVert (d_i\mathbf{r}_i - d_j\mathbf{r}_j) - (t_i\mathbf{r}_i - t_j\mathbf{r}_j)\rVert^2}{\bar{t}_{ij}^{\,2}} \\
&+ \lambda \sum_{i\in\mathcal{A}} c_i\,\frac{(d_i-a_i)^2}{a_i^2},
\end{split}
\label{eq:laplacian}
\end{equation}
where the first sum runs over pairs of neighboring pixels, or links, and $\bar{t}_{ij}$ is their mean teacher depth. The first term keeps the offset between neighboring points as the teacher placed it, which preserves the teacher's surfaces. The second pulls each pixel with a return toward its LiDAR depth, with a fixed weight $\lambda$. Both are divided by depth, as the offsets and the teacher's errors grow with distance, so near and far points count alike. The stiffness $w_{ij}$ of each link and the trust $c_i$ of each return decide how the two trade off. The energy has the form of the fast bilateral solver's objective~\cite{barron2016bilateral}.%

We \emph{learn} the weights using two U-Nets~\cite{unet}, one for the near and one for the far range. The U-Nets read the image, the teacher's log depth and the LiDAR residual, and predict $w_{ij}$ and $c_i$. We train them end-to-end through the minimization of~\cref{eq:laplacian}. In each step a subset of the LiDAR sweep rings is withheld and the refined depth is scored on those returns, so the networks learn to refine the depth where there is no LiDAR. The result is the refined depth $D^{\mathrm{r}}_v$.~\Cref{sec:supp:implementation} provides a more detailed description.

\paragraph{Refitting the features.} The refined depth is a target for the decoded readout, but the distillation targets are the features. Similar to Marigold-DC~\cite{marigolddc2024}, we fit an offset $\boldsymbol{\delta}$ on the view's features by gradient descent so that the frozen depth head decodes them to the refined depth,
\begin{equation}
\boldsymbol{\delta}^{\star} = \arg\min_{\boldsymbol{\delta}}\ \big\lVert \log \mathcal{D}_{\mathrm{geo}}\big(\mathbf{F}^{\mathrm{geo}}_v + \boldsymbol{\delta}\big) - \log D^{\mathrm{r}}_v \big\rVert_1,
\label{eq:refit}
\end{equation}
and cache $\mathbf{F}^{\mathrm{geo}}_v + \boldsymbol{\delta}^{\star}$ as the geometry target. The refinement thereby enters the feature targets.

\subsection{Dense Alignment}
\label{sec:method:alignment}

A two-layer MLP $g_k$ per teacher maps the state of patch token $i$ to the features of its four teacher tokens, $\hat{\mathbf{F}}^k_{v,i} = g_k(\mathbf{h}_{v,i})$. We train each feature group with MSE and cosine distance losses to its balanced target,
\begin{equation}
\mathcal{L}^k_{\mathrm{feat}} = \frac{1}{VN}\sum_{v,i} \Big[\big\lVert \hat{\mathbf{F}}^k_{v,i} - \tilde{\mathbf{F}}^k_{v,i}\big\rVert_2^2 + 1 - \cos\big(\hat{\mathbf{F}}^k_{v,i}, \tilde{\mathbf{F}}^k_{v,i}\big)\Big].
\label{eq:code}
\end{equation}
For the geometry and flow teachers, we also decode the predicted features through the frozen heads, so the loss penalizes errors in depth and flow rather than in feature space alone.

The predicted geometry features pass through the frozen depth head into a dense depth map. We make it metric without LiDAR by a per-camera scale $s_v$, which a scale head predicts from the mean $\bar{\mathbf{h}}_v = \frac{1}{N}\sum_i \mathbf{h}_{v,i}$ of the camera's patch-token states (see~\cref{sec:supp:implementation} for more details),
\begin{equation}
\hat{D}_v = s_v\, \mathcal{D}_{\mathrm{geo}}\big(\hat{\mathbf{F}}^{\mathrm{geo}}_v\big).
\label{eq:decoded}
\end{equation}
The decoded depth $\hat{D}_v$ is trained against a target $D^{\star}_v$ that holds LiDAR where there is a return and the refined depth $D^{\mathrm{r}}_v$ elsewhere,
\begin{equation}
\begin{split}
\mathcal{L}_{\mathrm{depth}} = {}& \big\lVert \log \hat{D}_v - \log D^{\star}_v \big\rVert_1 + \big\lvert \log s_v - \log s^{\star}_v \big\rvert \\
&+ 1 - \cos\big(\mathbf{n}(\hat{D}_v), \mathbf{n}(D^{\mathrm{r}}_v)\big).
\end{split}
\label{eq:depth}
\end{equation}
The first term fits the depth in log space, the second fits the predicted scale $s_v$ to $s^{\star}_v$, the median ratio of LiDAR to decoded depth, and the third aligns the surface normals $\mathbf{n}(\cdot)$ with those of the refined depth.
The predicted flow features pass through the teacher's frozen point head into a dense flow map $\hat{\mathbf{U}}_v$ with its own loss $\mathcal{L}_{\mathrm{flow}}$. These pixel-level losses reach the patch tokens through the frozen decoders.

\subsection{Flow from Two Frames}
\label{sec:method:flow}

The model sees the previous and the current keyframe of each camera, and its vision encoder embeds each image patch at both times into one patch token, as the base model does for video~\cite{qwen2025qwen3vl}. The flow teacher supervises the motion. It runs on all the camera's frames between the previous and the current keyframe, and its time-conditioned decoder places the pixels of the current frame at any chosen time. We keep its features at the two keyframe times as two feature groups, the current features $\mathbf{F}^{\mathrm{now}}_v$ and their change $\mathbf{F}^{\Delta}_v$, the previous features minus the current ones. For each pixel of the current frame, the teacher's point head gives two 3D positions of the surface point it sees, one now from $\mathbf{F}^{\mathrm{now}}_v$ and one at the previous keyframe from $\mathbf{F}^{\mathrm{now}}_v + \mathbf{F}^{\Delta}_v$. Their difference is how far that point moved, the flow target,
\begin{equation}
\mathbf{U}^{\star}_v = \mathcal{D}_{\mathrm{flow}}\big(\mathbf{F}^{\mathrm{now}}_v\big) - \mathcal{D}_{\mathrm{flow}}\big(\mathbf{F}^{\mathrm{now}}_v + \mathbf{F}^{\Delta}_v\big).
\label{eq:flow}
\end{equation}
The flow is expressed in the current camera, which the teacher uses as its fixed world frame, so static points have zero flow. We make it metric by the median ratio of LiDAR to the flow teacher's own depth in the view. The patch tokens of \method are aligned to both $\mathbf{F}^{\mathrm{now}}_v$ and $\mathbf{F}^{\Delta}_v$ by~\cref{eq:code}, and the dense flow readout $\hat{\mathbf{U}}_v$ applies~\cref{eq:flow} to the predicted features, with a flow scale head of its own in place of the LiDAR ratio. The flow loss is an end-point error, $\mathcal{L}_{\mathrm{flow}} = \mathrm{EPE}_{\mathrm{mov}} + \mathrm{EPE}_{\mathrm{sta}}$, in which we average moving and static pixels separately, split by a flow magnitude threshold proportional to depth, because the static road and sky would otherwise dominate the mean. As for depth (\cref{eq:depth}), $\mathcal{L}_{\mathrm{flow}}$ also includes an $\ell_1$ loss on the log of the flow scale head's output against the LiDAR ratio.

\begin{figure*}[t]
\centering
\includegraphics[width=0.9\textwidth]{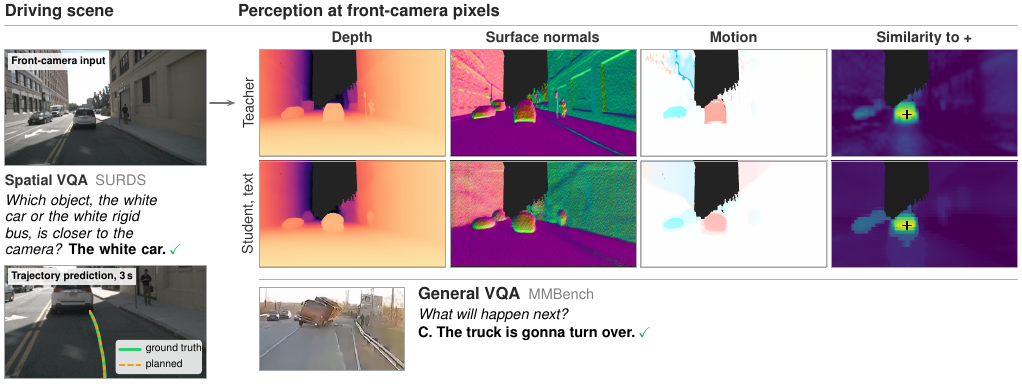}

\caption{\textbf{The outputs of \method} on one validation frame. Right: teacher targets (top) and the student's text answers to one perception question per pixel (bottom). Normals are computed from each row's depth over a four-pixel baseline, and similarity is to the pixel marked with a cross. Left: the input, a spatial question from SURDS~\cite{surds2025} and the planned trajectory against the ground truth. Bottom right: a general question from MMBench~\cite{liu2024mmbench}. \checkmark{} marks a correct answer.}
\label{fig:qualitative}
\end{figure*}

\subsection{Language Tasks}
\label{sec:method:language}

The system prompt and the camera clips form a scene prefix that we encode once per frame. Three language tasks follow the prefix as conversations, each trained as text with a cross-entropy loss. A block mask lets each conversation see only the prefix, as at inference.

\paragraph{Pixel-level perception questions.} Dense alignment places the priors in the patch tokens. To teach the VLM to express them through its native next-token prediction, we prompt it about pixels and train its answers as text towards the teachers' targets. For each camera of a frame, we ask for a teacher's quantity at random pixels, \eg, ``\emph{What is the depth in CAM\_FRONT at point\_2d $[x, y]$ and $[x, y]$?}'', and the model answers with the values alone in the order asked, \eg, ``\emph{14.2 m and 6.8 m.}'' The answers are the teachers' targets at the pixel. See~\cref{sec:supp:implementation} for more examples.

We train them as text with the usual cross-entropy over the answer's tokens $y_{1:L}$,
\begin{equation}
\mathcal{L}_{\mathrm{perc}} = -\sum_{l=1}^{L} \log p_\theta\big(y_l \mid y_{<l}, \mathbf{I}, x\big),
\label{eq:text}
\end{equation}
and use no learnable tokens or heads. We ask seven quantities. Six come from the geometry and flow teachers, such as the depth and the velocity at a pixel. The semantic teacher has no decoder, so its question instead asks for the \emph{cosine similarity} of its features at two pixels, \eg, ``\emph{0.86}''.

\paragraph{Driving and general VQA.} The driving conversations are the frame's own records from driving VQA datasets. A general conversation from a general VQA corpus, drawn in a separate batch without the scene, retains the base model's general ability. Both are trained with the cross-entropy of~\cref{eq:text} on their answer tokens, which we write $\mathcal{L}_{\mathrm{vqa}}$.

\paragraph{Trajectory prediction.} The planning conversation states the ego state and the navigation command and asks for the trajectory as text (a list of future positions in meters). Its loss $\mathcal{L}_{\mathrm{traj}}$ is again the cross-entropy of~\cref{eq:text}.

\subsection{Training and Inference}
\label{sec:method:training}

\paragraph{Objective.} We group the text losses into $\mathcal{L}_{\mathrm{CE}}$, a weighted sum of $\mathcal{L}_{\mathrm{perc}}$, $\mathcal{L}_{\mathrm{vqa}}$ and $\mathcal{L}_{\mathrm{traj}}$. Only $\mathcal{L}_{\mathrm{vqa}}$ relies on annotation. $\mathcal{L}_{\mathrm{traj}}$ is supervised by the recorded ego motion, and every other term of the objective by the frozen teachers and LiDAR. The full objective sums the feature distillation losses, the decoded depth and flow losses, and the text losses, with weights listed in~\cref{sec:supp:implementation},
\begin{equation}
\begin{split}
\mathcal{L} = {}& \sum_{k} \lambda^k_{\mathrm{feat}}\, \mathcal{L}^k_{\mathrm{feat}} + \lambda_{\mathrm{depth}}\, \mathcal{L}_{\mathrm{depth}} \\
&+ \lambda_{\mathrm{flow}}\, \mathcal{L}_{\mathrm{flow}} + \mathcal{L}_{\mathrm{CE}}.
\end{split}
\label{eq:total}
\end{equation}

\paragraph{Training.} We train low-rank adapters (LoRA)~\cite{hu2022lora} in the language model and the vision encoder, and the heads. Training has two stages. Stage one trains the heads with the VLM frozen, so the readouts fit the geometry the base tokens already carry before the adapters move them. Stage two trains the adapters and the heads together with the conversations, according to~\cref{eq:total}.

\paragraph{Inference.} For the language-based tasks defined in~\cref{sec:method:language}, \method is the base model with its LoRA weights merged, so its architecture is unchanged. The text readouts need nothing beyond the model itself. The dense readouts from~\cref{sec:method:alignment,sec:method:flow} use the feature heads and the teachers' frozen decoders. The rest of the teachers, the LiDAR and the extrinsic calibration are dropped.

\section{Experiments}
\label{sec:experiments}

We show qualitative examples of the outputs from  \method in \Cref{fig:qualitative}. The resulting VLM is able to accurately reproduce -- in language -- the teacher's depth map with accurate surface normals, the motion of cars, and semantic similarity, while achieving strong results on driving VQA and planning. All produced without task-specific heads.
\Cref{sec:supp:results} gives more examples and results for a 2B model. Qwen3-VL-SFT is our control, trained without the teacher distillation and the perception question losses. In all tables, the best result is in \textbf{bold} and the second best \underline{underlined}.

\subsection{Setup}
\label{sec:exp:setup}

We train on the nuScenes training split~\cite{nuscenes2020}, with six cameras at $896\times512$ and the keyframe's LiDAR sweep, and evaluate on its validation split. The driving conversations come from SURDS~\cite{surds2025}, NuScenes-QA~\cite{qian2024nuscenesqa}, NuInstruct~\cite{nuinstruct2024}, OmniDrive~\cite{wang2024omnidrive} and DriveLM~\cite{drivelm2024}, and the general VQA from FineVision~\cite{finevision2025}. We build \method on Qwen3-VL-4B-Instruct~\cite{qwen2025qwen3vl}, with DepthAnythingv3~\cite{lin2025depthanything3}, DINOv3~\cite{simeoni2025dinov3} and V-DPM~\cite{sucar2026vdpm} as teachers. Stage one fits the heads for two epochs, and stage two adds LoRA~\cite{hu2022lora} adapters of rank 16 for six epochs, with AdamW. The stage-two checkpoints are further fine-tuned for two epochs on the respective benchmarks to ensure a fair comparison. Depth is $\delta_1$ on DepthVLM-Bench's nuScenes split~\cite{depthvlm2026}, with no scale fitted to LiDAR. Driving and spatial VQA use each benchmark's official scorer, general ability the mean change on seven VLMEvalKit~\cite{vlmevalkit} benchmarks, and planning the protocol of OmniDrive~\cite{wang2024omnidrive,li2024bevplanner}. \Cref{sec:supp:implementation} gives all settings.

\subsection{Depth}
\label{sec:exp:depth_estimation}

\Cref{tab:depth} reports metric depth on the official test points of DepthVLM-Bench. Through text alone, \method reaches a $\delta_1$ of 0.854, above DepthVLM-8B (0.831), which reads depth from a dedicated head. Without the refinement the text $\delta_1$ is 0.798 (\cref{tab:depth}), level with the raw teacher (0.802), so the margin over the teacher comes from refining its targets. The text and decoded readouts agree within 0.002, so the language model states depth as accurately as the frozen decoder reads it from the patch tokens. \method outperforms every depth VLM network and only underperforms one of the \emph{specialist} depth networks (not a VLM), UniDepthV2 (0.872).

\Cref{tab:refinement-change} evaluates the refinement of the teacher itself, against DrivingDepth, which refines a larger variant of the same teacher. Each method is compared with the model it refines. Our refinement lowers the AbsRel by 45\,\% (from 15.9\,\% to 8.8\,\%), against 30\,\% for DrivingDepth, and raises $\delta_1$ by 11.6 points against 5.5. It also keeps the teacher's edges. EdgeCR falls by 8\,\%, less than a third of the 26\,\% that DrivingDepth loses. This is the purpose of the first term of~\cref{eq:laplacian}, which preserves the surfaces the teacher predicted. DrivingDepth gains slightly more pixels within 0.2\,m (30.5 against 28.2 points). A complete comparison of refinement networks can be viewed in~\cref{sec:supp:results}.

\begin{table}[t]
\centering
\caption{\textbf{Metric depth.} $\delta_1$ on the nuScenes test points of DepthVLM-Bench~\cite{depthvlm2026}. \emph{Text} is \method's textual output; \emph{decoded} uses the MLP and teacher's frozen depth head. $^\ddagger$Our evaluation of the raw teacher, reported as 0.790 in~\cite{depthvlm2026}.}
\label{tab:depth}
\small
\setlength{\tabcolsep}{4pt}
\begin{tabular}{@{}llc@{}}
\toprule
Method & Size & $\delta_1\uparrow$ \\
\midrule
\multicolumn{3}{@{}l}{\emph{Depth experts}} \\
Metric3Dv2~\cite{metric3dv2} & -- & 0.747 \\
DepthAnythingv3~\cite{lin2025depthanything3} (teacher)$^\ddagger$ & -- & \underline{0.802} \\
UniDepthV2~\cite{unidepthv2} & -- & \textbf{0.872} \\
\midrule
\midrule
\multicolumn{3}{@{}l}{\emph{VLMs, zero-shot}} \\
GPT-5.5 & -- & 0.276 \\
Qwen3-VL-4B~\cite{qwen2025qwen3vl} & 4B & 0.040 \\
Qwen3-VL-8B~\cite{qwen2025qwen3vl} & 8B & 0.118 \\
SpatialRGPT~\cite{cheng2024spatialrgpt} & 8B & 0.116 \\
\midrule
\multicolumn{3}{@{}l}{\emph{VLMs trained for depth}} \\
DepthLM~\cite{depthlm2025} & 12B & 0.736 \\
Youtu-VL~\cite{youtuvl2026} & 4B & 0.698 \\
DepthVLM~\cite{depthvlm2026} & 4B & 0.821 \\
DepthVLM~\cite{depthvlm2026} & 8B & 0.831 \\
\midrule
\rowcolor{gray!12}
\method, text & 4B & \textbf{0.854} \\
\quad w/o teacher refinement & 4B & 0.798 \\
\method, decoded & 4B & \underline{0.852} \\
\bottomrule
\end{tabular}
\end{table}

\begin{table}[t]
\centering
\caption{\textbf{Refining the depth teacher.} Change of each metric from the model that is refined. Evaluation setup according to DrivingDepth~\cite{drivingdepth2026}. In02 is the share of pixels within 0.2\,m, and EdgeCR (ECR) and RevEdgeCR (RECR) measure depth--image edge alignment. For AbsRel, EdgeCR and RevEdgeCR the change is relative to the unrefined value, and for $\delta_1$, $\delta_{.5}$ and In02 it is the difference in percentage points.}
\label{tab:refinement-change}
\scriptsize
\setlength{\tabcolsep}{2.5pt}
\resizebox{\linewidth}{!}{%
\begin{tabular}{@{}ll cccccc@{}}
\toprule
Method & Refines & AbsRel$\downarrow$ & $\delta_1\uparrow$ & $\delta_{.5}\uparrow$ & In02$\uparrow$ & ECR$\uparrow$ & RECR$\uparrow$ \\
\midrule
DrivingDepth~\cite{drivingdepth2026} & DA3-G & $-29.5$\,\% & $+5.5$ & $+13.0$ & \textbf{\boldmath$+30.5$} & $-25.9$\,\% & $-12.5$\,\% \\
\rowcolor{gray!12}
Our refinement & DA3-L & \textbf{\boldmath$-44.8$\,\%} & \textbf{\boldmath$+11.6$} & \textbf{\boldmath$+20.4$} & $+28.2$ & \textbf{\boldmath$-8.2$\,\%} & \textbf{\boldmath$-3.2$\,\%} \\
\bottomrule
\end{tabular}}
\end{table}

\subsection{Driving and Spatial VQA}
\label{sec:exp:qa}

\Cref{tab:surds,tab:nuinstruct} report the spatial and driving benchmarks. On SURDS, \method leads with a score of 86.7, above the 8B LaST-VLA (84.3) at half its size, and it also leads on the five tasks other than depth (84.1 against 81.2). Its largest gain is on \emph{yaw} (86.3), the task that rises most as teachers are added (\cref{sec:exp:ablations}). LaST-VLA-8B, at twice the size, remains ahead on the left-right questions (90.3 against 87.0), and Qwen3-VL-SFT on pixel localization (76.2 against 73.3), the only task answered in image coordinates. On NuInstruct, whose motion questions draw on the distilled flow, \method leads on the spatial metrics and reaches an Avg$^\ast$ of 47.4, with the lowest MAE (1.43) and the highest risk-object mAP (45.0) of all compared models. Its Avg$^\ast$ is above those of the 8B RoboTron-Drive and GaussianDWM++ and the 7B VGGDrive and LECDrive. Only OmniSpace is higher (48.5), mainly through BLEU.

\begin{table}[t]
\centering
\caption{\textbf{SURDS.} Results using the official scorer on the question's single image~\cite{surds2025}. On the depth task the correct option is \emph{always} the widest, and the fine-tuned models in the table learn to exploit this shortcut. \emph{w/o depth} thus reports the score average excluding the depth. Qwen-Drive-1.0 reports only the overall score.}
\label{tab:surds}
\resizebox{\linewidth}{!}{%
\begin{tabular}{@{}ll cccccc cc@{}}
\toprule
Method & Size & Yaw & Pixel & Depth & Dist. & L/R & F/B & Score & w/o depth \\
\midrule
Qwen2.5-VL-72B & 72B & 11.6 & 6.1 & 44.0 & 58.0 & 66.2 & 14.9 & 33.5 & 31.4 \\
SURDS~\cite{surds2025} & 3B & 21.0 & 44.8 & 69.8 & 49.3 & 51.4 & 8.5 & 40.8 & 35.0 \\
Cheng~et~al.~\cite{cheng2026perception} & 3B & 49.1 & 19.2 & 95.4 & 77.6 & 87.5 & 79.6 & 68.1 & 62.6 \\
Qwen-Drive-1.0-SFT~\cite{qwendrive2026} & 4B & -- & -- & -- & -- & -- & -- & 66.1 & -- \\
InternVL3-2B, SFT~\cite{lastvla2026} & 2B & 37.3 & 48.9 & \underline{99.9} & 80.5 & 82.8 & 78.0 & 71.2 & 65.5 \\
InternVL3-8B, SFT~\cite{lastvla2026} & 8B & 45.2 & 61.8 & \textbf{100.0} & 82.0 & 86.2 & 84.4 & 76.6 & 71.9 \\
LaST-VLA~\cite{lastvla2026} & 2B & 60.5 & 54.1 & \textbf{100.0} & 84.3 & \underline{89.2} & \textbf{88.2} & 79.4 & 75.3 \\
LaST-VLA~\cite{lastvla2026} & 8B & \underline{70.2} & 71.3 & \textbf{100.0} & \textbf{86.0} & \textbf{90.3} & \underline{88.0} & \underline{84.3} & \underline{81.2} \\
\midrule
Qwen3-VL-SFT & 4B & 65.2 & \textbf{76.2} & \textbf{100.0} & 83.5 & 85.6 & 86.6 & 82.8 & 79.4 \\
\rowcolor{gray!12}
\method & 4B & \textbf{86.3} & \underline{73.3} & \textbf{100.0} & \underline{85.9} & 87.0 & 87.9 & \textbf{86.7} & \textbf{84.1} \\
\bottomrule
\end{tabular}}
\end{table}

\begin{table}[t]
\centering
\caption{\textbf{NuInstruct.} Metrics of NuInstruct~\cite{nuinstruct2024} and Avg$^\ast$ of VGGDrive~\cite{wang2026vggdrive}, with LECDrive's scorer~\cite{lecdrive2026}. $^\ddagger$Contemporaneous.}
\label{tab:nuinstruct}
\resizebox{\linewidth}{!}{%
\begin{tabular}{@{}ll ccccc@{}}
\toprule
Method & Size & MAE$\downarrow$ & Acc. & mAP & BLEU & Avg$^\ast$ \\
\midrule
GPT-4o (zero-shot) & -- & 9.93 & 10.6 & 0.0 & 7.1 & 1.9 \\
BEV-InMLLM~\cite{nuinstruct2024} & -- & 9.08 & 32.5 & 21.9 & 35.2 & 20.1 \\
RoboTron-Drive~\cite{drivemm2024} & 8B & \underline{1.56} & \underline{64.7} & 39.0 & \underline{83.0} & 46.3 \\
VGGT-Dist~\cite{wang2026vggdrive} & 7B & 3.73 & 56.2 & 28.5 & 79.2 & 40.1 \\
VGGDrive~\cite{wang2026vggdrive} & 7B & 3.08 & 56.4 & 37.5 & 81.1 & 43.0 \\
LECDrive$^\ddagger$~\cite{lecdrive2026} & 7B & 3.57 & 57.0 & 38.2 & 82.4 & 43.5 \\
OmniSpace~\cite{omnispace2026} & 4B & 2.01 & \textbf{64.8} & 40.4 & \textbf{90.7} & \textbf{48.5} \\
GaussianDWM++~\cite{gaussiandwmpp2026} & 8B & 2.41 & 58.0 & \underline{42.6} & 76.4 & 43.7 \\
\midrule
Qwen3-VL-SFT & 4B & 1.69 & 59.7 & 21.6 & 79.1 & 39.7 \\
\rowcolor{gray!12}
\method & 4B & \textbf{1.43} & 64.1 & \textbf{45.0} & 81.8 & \underline{47.4} \\
\bottomrule
\end{tabular}}
\end{table}

\begin{table*}[t]
\centering
\caption{\textbf{Ablations on \method}, on the stage-two model, each variant trained once. $\delta_1$ is the text depth on DepthVLM-Bench. SURDS uses our six two-frame views (as in training), and lists the score with its yaw and distance tasks. NuInstruct lists Avg$^\ast$, the mean absolute errors of the ego-motion, other-motion and speed questions, and the risk-object mAP. Planning on nuScenes gives the average L2 in meters and the average collision rate in percent. General is the change from the base model. Row without teachers is Qwen3-VL-SFT.}
\label{tab:ablations-main}
\footnotesize
\setlength{\tabcolsep}{4.5pt}
\begin{tabular}{@{}*{3}{>{\centering\arraybackslash}p{0.75cm}} c ccc ccccc cc c@{}}
\toprule
\multicolumn{3}{c}{Teachers} & Depth & \multicolumn{3}{c}{SURDS} & \multicolumn{5}{c}{NuInstruct} & \multicolumn{2}{c}{Planning} & Gen.VQA \\
\cmidrule(lr){1-3}\cmidrule(lr){4-4}\cmidrule(lr){5-7}\cmidrule(lr){8-12}\cmidrule(lr){13-14}\cmidrule(lr){15-15}
Geo. & Sem. & Flow & $\delta_1\uparrow$ & Score & Yaw & Dist. & Avg$^\ast$ & Ego$\downarrow$ & Other$\downarrow$ & Speed$\downarrow$ & mAP & L2$\downarrow$ & Col.$\downarrow$ & change \\
\midrule
 &  &  & 0.120 & 73.4 & 42.9 & 78.9 & 39.0 & 1.25 & 1.44 & 2.59 & 18.7 & 0.36 & 0.30 & \underline{$-4.2$} \\
\checkmark &  &  & 0.848 & 81.2 & 63.7 & 82.7 & \underline{45.4} & 0.78 & 1.33 & 2.45 & 39.8 & \underline{0.33} & 0.22 & $-4.7$ \\
\checkmark & \checkmark &  & \textbf{0.854} & \underline{81.3} & 65.8 & 83.0 & 44.9 & 0.85 & 1.37 & 2.48 & 38.1 & 0.34 & 0.21 & $-4.4$ \\
\checkmark &  & \checkmark & \underline{0.850} & 80.7 & \underline{67.2} & \underline{83.6} & \textbf{46.6} & \textbf{0.43} & \textbf{1.17} & \underline{2.12} & \textbf{42.9} & \textbf{0.32} & \underline{0.19} & $-4.5$ \\
\rowcolor{gray!12}
\checkmark & \checkmark & \checkmark & \textbf{0.854} & \textbf{82.6} & \textbf{72.0} & \textbf{84.9} & \textbf{46.6} & \underline{0.49} & \underline{1.19} & \textbf{2.06} & \underline{42.5} & \underline{0.33} & \textbf{0.17} & $\mathbf{-3.8}$ \\
\midrule
\midrule
\multicolumn{3}{@{}l}{w/o distillation} & 0.825 & 78.5 & 53.4 & 83.4 & 44.5 & 0.82 & 1.36 & 2.39 & 36.4 & \textbf{0.33} & 0.25 & $-3.9$ \\
\multicolumn{3}{@{}l}{w/o perception questions} & 0.106 & \underline{82.4} & \textbf{73.0} & \underline{84.0} & 45.5 & 0.60 & \underline{1.18} & \textbf{2.00} & 38.8 & \textbf{0.33} & \underline{0.18} & $-4.1$ \\
\multicolumn{3}{@{}l}{Teacher tokens} & \underline{0.843} & 82.1 & 70.7 & 83.8 & \underline{46.0} & \textbf{0.48} & \textbf{1.17} & 2.16 & \underline{39.7} & 0.34 & 0.25 & $\mathbf{-3.7}$ \\
\rowcolor{gray!12}
\multicolumn{3}{@{}l}{\method} & \textbf{0.854} & \textbf{82.6} & \underline{72.0} & \textbf{84.9} & \textbf{46.6} & \underline{0.49} & 1.19 & \underline{2.06} & \textbf{42.5} & \textbf{0.33} & \textbf{0.17} & \underline{$-3.8$} \\
\bottomrule
\end{tabular}
\end{table*}

\subsection{General VQA}
\label{sec:exp:general}

\Cref{sec:supp:results} reports general ability on seven benchmarks~\cite{vlmevalkit}. Training on driving costs \method 3.8 points on average, with the largest drops on RealWorldQA and HallusionBench. Qwen3-VL-SFT loses 4.2, and the model without distillation 3.9 points. Our visual token distillation costs no general ability beyond that of regular language fine-tuning.

\subsection{Planning}
\label{sec:exp:planning}

\Cref{tab:planning} reports open-loop planning on nuScenes, where \method writes the trajectory as text. On collisions, where we expect the most benefit from geometric and motion scene understanding, \method achieves the lowest collision rate of all compared methods, 0.10\,\%, below the larger 7B GeoCoTDrive. \Cref{sec:exp:ablations} traces this gain to the distillation. On L2, the differences are small, as open-loop L2 is dominated by the ego status in the prompt~\cite{li2024bevplanner}.
\Cref{sec:supp:results} reports planning without ego status and on NAVSIM.

\begin{table}[t]
\centering
\caption{\textbf{Open-loop planning on nuScenes} using the protocol and scorer of OmniDrive~\cite{wang2024omnidrive,li2024bevplanner}, with ego status. $^\ddagger$Contemporaneous.}
\label{tab:planning}
\resizebox{\linewidth}{!}{%
\begin{tabular}{@{}lc cccc cccc@{}}
\toprule
& & \multicolumn{4}{c}{L2 (m) $\downarrow$} & \multicolumn{4}{c}{Collision (\%) $\downarrow$} \\
\cmidrule(lr){3-6}\cmidrule(lr){7-10}
Method & Size & 1\,s & 2\,s & 3\,s & Avg. & 1\,s & 2\,s & 3\,s & Avg. \\
\midrule
BEV-Planner++~\cite{li2024bevplanner} & -- & 0.16 & 0.32 & 0.57 & 0.35 & \textbf{0.00} & 0.29 & 0.73 & 0.34 \\
OmniDrive~\cite{wang2024omnidrive} & 7B & 0.14 & 0.29 & 0.55 & 0.33 & \textbf{0.00} & 0.13 & 0.78 & 0.30 \\
ORION~\cite{orion2025} & 7B & 0.17 & 0.31 & 0.55 & 0.34 & 0.05 & 0.25 & 0.80 & 0.37 \\
SpaceDrive+~\cite{li2026spacedrive} & 7B & 0.15 & 0.29 & 0.51 & 0.32 & 0.04 & 0.18 & 0.49 & 0.23 \\
VGGDrive~\cite{wang2026vggdrive} & 7B & 0.14 & 0.28 & 0.51 & \underline{0.31} & \underline{0.02} & 0.10 & 0.55 & 0.22 \\
LECDrive$^\ddagger$~\cite{lecdrive2026} & 7B & 0.14 & 0.30 & 0.53 & 0.32 & \underline{0.02} & 0.12 & 0.50 & 0.21 \\
GeoCoTDrive$^\ddagger$~\cite{gui2026geocotdrive} & 7B & 0.14 & 0.29 & 0.53 & 0.32 & \textbf{0.00} & \underline{0.07} & \textbf{0.27} & \underline{0.11} \\
OneDrive~\cite{onedrive2026} & 1B & \underline{0.13} & \textbf{0.25} & \underline{0.46} & \textbf{0.28} & \textbf{0.00} & 0.12 & 0.43 & 0.18 \\
\quad trajectory as text & 1B & 0.15 & 0.29 & 0.51 & 0.32 & -- & -- & -- & -- \\
OmniSpace~\cite{omnispace2026} & 4B & \textbf{0.12} & \underline{0.26} & \textbf{0.45} & \textbf{0.28} & \underline{0.02} & 0.14 & \underline{0.42} & 0.19 \\
\midrule
Qwen3-VL-SFT & 4B & 0.16 & 0.33 & 0.62 & 0.37 & \textbf{0.00} & 0.20 & 0.84 & 0.35 \\
\rowcolor{gray!12}
\method & 4B & 0.15 & 0.30 & 0.54 & 0.33 & \textbf{0.00} & \textbf{0.04} & \textbf{0.27} & \textbf{0.10} \\
\bottomrule
\end{tabular}}
\end{table}

\subsection{Ablations}
\label{sec:exp:ablations}

\Cref{tab:ablations-main} ablates \method after training stage two, each variant trained once with the same recipe. \Cref{sec:supp:results} reports every model of~\cref{tab:ablations-main} on all metrics of each benchmark.

\paragraph{Teachers.} The geometry teacher carries the largest single gain, raising SURDS from 73.4 for Qwen3-VL-SFT to 81.2 and NuInstruct from 39.0 to 45.4. Added to geometry, the flow teacher lowers the errors of all three motion questions of NuInstruct, most of all for the ego motion (0.78 to 0.43) (end-point errors in~\cref{sec:supp:results}). The semantic teacher adds most on top of the other two, raising SURDS from 80.7 to 82.6 and the yaw questions from 67.2 to 72.0. Yaw and the collision rate in planning improve with every teacher added, from 42.9 to 72.0 and from 0.30\,\% to 0.17\,\%, and with all three the loss of general ability is the smallest ($-3.8$). With the perception questions alone, without dense distillation, the model reaches 78.5 on SURDS, 44.5 on NuInstruct and a text depth $\delta_1$ of 0.825 against 0.854, and its collision rate stays at 0.25\,\%, so the questions do not replace the dense targets. Two further epochs on the distillation targets alone, which contain no trajectory, lower the collision rate of \method to 0.10\,\% (\cref{tab:planning}) without any loss in L2. Balancing the teachers with PHI-S, so that none dominates the shared tokens, improves SURDS, the collision rate and general ability over training without it (\cref{sec:supp:results}).

\paragraph{Teacher refinement.} Without refinement, text $\delta_1$ falls from 0.854 to 0.798, the raw teacher's level. SURDS and NuInstruct change by at most 0.4, so the gain is in depth.

\paragraph{Perception questions.} The perception questions let the model state the distilled priors in language, and it also answers the normal, motion and similarity questions (\cref{sec:supp:results}). Without them, its text $\delta_1$ falls to 0.106. Its decoded depth is nearly unchanged (0.843 against 0.852,~\cref{sec:supp:results}), so the priors are in the patch tokens either way. The questions' effect on the downstream benchmarks is small, at 0.2 points on SURDS and 1.1 on NuInstruct, and without them the collision rate is 0.18\,\%, so the planning gain comes from distillation.

\paragraph{Teacher tokens.} Distilling each teacher into eight dedicated tokens per view (similar to~\cite{lecdrive2026}), instead of the patch tokens, brings no consistent gain. It scores 82.1 on SURDS against 82.6 and 46.0 on NuInstruct against 46.6, and its collision rate is higher (0.25\,\% against 0.17\,\%).

\section{Conclusion}
\label{sec:conclusion}
We presented \method, a driving VLM that is rich at training and plain at inference. Geometry, semantics and scene flow are distilled from frozen teachers into the patch tokens the VLM already has, with geometry targets refined toward LiDAR, and perception questions teach the model to state the teachers' quantities in language. \method states depth more accurately than dedicated depth VLMs, surpasses larger models on spatial question answering, and has the lowest open-loop collision rate among compared methods, while losing no more general ability than standard fine-tuning. Richer physical supervision thus improves driving within a standard VLM. \textbf{Limitations and future work.} While we presented refined targets for geometry, we also found our flow teacher to underestimate the speed of moving objects. Refining flow as well, and supervising planning with a driving teacher rather than only the recorded trajectory, are natural next steps.

\section*{Acknowledgments}
This work was partially supported by the Wallenberg AI, Autonomous Systems and Software Program (WASP) funded by the Knut and Alice Wallenberg Foundation. This work has been performed with support from Sweden’s Innovation Agency (VINNOVA) through the Strategic Vehicle Research and Innovation Programme (FFI), grant no. 2024-03640, and from TRATON AB. Computational resources were provided on the Berzelius system funded by the Knut and Alice Wallenberg Foundation and operated by NAISS, and on Arrhenius by the National Academic Infrastructure for Supercomputing in Sweden (NAISS), funded by the Swedish Research Council.

{
    \small
    \bibliographystyle{ieeenat_fullname}
    \bibliography{main}

\begin{thebibliography}{128}
\providecommand{\natexlab}[1]{#1}
\providecommand{\url}[1]{\texttt{#1}}
\expandafter\ifx\csname urlstyle\endcsname\relax
  \providecommand{\doi}[1]{doi: #1}\else
  \providecommand{\doi}{doi: \begingroup \urlstyle{rm}\Url}\fi

\bibitem[Assran et~al.(2025)Assran, Bardes, Fan, Garrido, Howes, Komeili,
  Muckley, Rizvi, Roberts, Sinha, et~al.]{jepa}
Mido Assran, Adrien Bardes, David Fan, Quentin Garrido, Russell Howes, Mojtaba
  Komeili, Matthew Muckley, Ammar Rizvi, Claire Roberts, Koustuv Sinha, et~al.
\newblock {V-JEPA 2: Self-Supervised Video Models Enable Understanding,
  Prediction and Planning}.
\newblock \emph{arXiv preprint arXiv:2506.09985}, 2025.

\bibitem[Azevedo et~al.(2027)Azevedo, Sabatini, Hornauer, and
  Moutarde]{azevedo2026bevforcing}
Caio Azevedo, Stefano Sabatini, Sascha Hornauer, and Fabien Moutarde.
\newblock {Towards Zero-Shot Transfer Across Embodiments For Driving VLAs}.
\newblock In \emph{WACV}, 2027.

\bibitem[Bai et~al.(2025)Bai, Cai, Chen, Chen, Chen, Cheng, Deng, Ding, Gao,
  Ge, et~al.]{qwen2025qwen3vl}
Shuai Bai, Yuxuan Cai, Ruizhe Chen, Keqin Chen, Xionghui Chen, Zesen Cheng,
  Lianghao Deng, Wei Ding, Chang Gao, Chunjiang Ge, et~al.
\newblock {Qwen3-VL Technical Report}.
\newblock \emph{arXiv preprint arXiv:2511.21631}, 2025.

\bibitem[Barron and Poole(2016)]{barron2016bilateral}
Jonathan~T. Barron and Ben Poole.
\newblock {The Fast Bilateral Solver}.
\newblock In \emph{ECCV}, pages 617--632, 2016.

\bibitem[Bochkovskiy et~al.(2025)Bochkovskiy, Delaunoy, Germain, Santos, Zhou,
  Richter, and Koltun]{depthpro2025}
Alexey Bochkovskiy, Ama{\"e}l Delaunoy, Hugo Germain, Marcel Santos, Yichao
  Zhou, Stephan Richter, and Vladlen Koltun.
\newblock {Depth Pro: Sharp Monocular Metric Depth in Less Than a Second}.
\newblock In \emph{ICLR}, 2025.

\bibitem[Caesar et~al.(2020)Caesar, Bankiti, Lang, Vora, Liong, Xu, Krishnan,
  Pan, Baldan, and Beijbom]{nuscenes2020}
Holger Caesar, Varun Bankiti, Alex~H. Lang, Sourabh Vora, Venice~Erin Liong,
  Qiang Xu, Anush Krishnan, Yu Pan, Giancarlo Baldan, and Oscar Beijbom.
\newblock {nuScenes: A Multimodal Dataset for Autonomous Driving}.
\newblock In \emph{CVPR}, pages 11621--11631, 2020.

\bibitem[Cai et~al.(2026{\natexlab{a}})Cai, Liu, Xiong, Liu, Chandra, and
  Shi]{cai2026vlm3}
Zhipeng Cai, Zhuang Liu, Yunyang Xiong, Zechun Liu, Vikas Chandra, and Yangyang
  Shi.
\newblock {VLM$^3$: Vision Language Models Are Native 3D Learners}.
\newblock In \emph{NeurIPS}, 2026{\natexlab{a}}.

\bibitem[Cai et~al.(2026{\natexlab{b}})Cai, Yeh, Xu, Liu, Meyer, Lei, Zhao, Li,
  Chandra, and Shi]{depthlm2025}
Zhipeng Cai, Ching-Feng Yeh, Hu Xu, Zhuang Liu, Gregory~P. Meyer, Xinjie Lei,
  Changsheng Zhao, Shang-Wen Li, Vikas Chandra, and Yangyang Shi.
\newblock {DepthLM: Metric Depth from Vision Language Models}.
\newblock In \emph{ICLR}, 2026{\natexlab{b}}.

\bibitem[Cao et~al.(2025)Cao, Hallgarten, Li, Dauner, Gu, Wang, Miron, Aiello,
  Li, Gilitschenski, Ivanovic, Pavone, Geiger, and Chitta]{cao2025pseudosim}
Wei Cao, Marcel Hallgarten, Tianyu Li, Daniel Dauner, Xunjiang Gu, Caojun Wang,
  Yakov Miron, Marco Aiello, Hongyang Li, Igor Gilitschenski, Boris Ivanovic,
  Marco Pavone, Andreas Geiger, and Kashyap Chitta.
\newblock {Pseudo-Simulation for Autonomous Driving}.
\newblock In \emph{CoRL}, 2025.

\bibitem[Carion et~al.(2026)Carion, Gustafson, Hu, Debnath, Hu, Suris, Ryali,
  Alwala, Khedr, Huang, et~al.]{sam3}
Nicolas Carion, Laura Gustafson, Yuan-Ting Hu, Shoubhik Debnath, Ronghang Hu,
  Didac Suris, Chaitanya Ryali, Kalyan~Vasudev Alwala, Haitham Khedr, Andrew
  Huang, et~al.
\newblock {SAM 3: Segment Anything with Concepts}.
\newblock In \emph{ICLR}, 2026.

\bibitem[Chen et~al.(2024{\natexlab{a}})Chen, Xu, Kirmani, Ichter, Sadigh,
  Guibas, and Xia]{chen2024spatialvlm}
Boyuan Chen, Zhuo Xu, Sean Kirmani, Brian Ichter, Dorsa Sadigh, Leonidas
  Guibas, and Fei Xia.
\newblock {SpatialVLM: Endowing Vision-Language Models with Spatial Reasoning
  Capabilities}.
\newblock In \emph{CVPR}, pages 14455--14465, 2024{\natexlab{a}}.

\bibitem[Chen et~al.(2024{\natexlab{b}})Chen, Li, Dong, Zhang, Zang, Chen,
  Duan, Wang, Qiao, Lin, and Zhao]{chen2024mmstar}
Lin Chen, Jinsong Li, Xiaoyi Dong, Pan Zhang, Yuhang Zang, Zehui Chen, Haodong
  Duan, Jiaqi Wang, Yu Qiao, Dahua Lin, and Feng Zhao.
\newblock {Are We on the Right Way for Evaluating Large Vision-Language
  Models?}
\newblock In \emph{Advances in Neural Information Processing Systems},
  2024{\natexlab{b}}.

\bibitem[Chen et~al.(2026)Chen, He, Liang, Li, Chen, Shi, Zhao, Meng, Chen,
  Zhu, Jin, Wang, Wang, Liang, Li, and Xue]{carvla2026}
Xiaolei Chen, Zhuolin He, Yuxuan Liang, Xu Li, Haotian Chen, Fan Shi, Mengyang
  Zhao, Wenjuan Meng, Zisheng Chen, Zhihao Zhu, Zhounan Jin, Hengli Wang,
  Qingfan Wang, Jiamei Liang, Bin Li, and Xiangyang Xue.
\newblock {CAR-VLA: Complexity-Aware and Risk-Adaptive Reasoning for Autonomous
  Driving}.
\newblock \emph{arXiv preprint arXiv:2609.34387}, 2026.

\bibitem[Cheng et~al.(2024)Cheng, Yin, Fu, Guo, Yang, Kautz, Wang, and
  Liu]{cheng2024spatialrgpt}
An-Chieh Cheng, Hongxu Yin, Yang Fu, Qiushan Guo, Ruihan Yang, Jan Kautz,
  Xiaolong Wang, and Sifei Liu.
\newblock {SpatialRGPT: Grounded Spatial Reasoning in Vision-Language Models}.
\newblock In \emph{NeurIPS}, pages 135062--135093, 2024.

\bibitem[Cheng et~al.(2018)Cheng, Wang, and Yang]{cheng2018cspn}
Xinjing Cheng, Peng Wang, and Ruigang Yang.
\newblock {Depth Estimation via Affinity Learned with Convolutional Spatial
  Propagation Network}.
\newblock In \emph{ECCV}, pages 108--125, 2018.

\bibitem[Cheng et~al.(2026)Cheng, Wang, Yang, Prakash, Rus, Ang, and
  Li]{cheng2026perception}
Yanchun Cheng, Rundong Wang, Xulei Yang, Alok Prakash, Daniela Rus, Marcelo~H
  Ang, Jr, and ShiJie Li.
\newblock {Perception-Aware Multimodal Spatial Reasoning from Monocular
  Images}.
\newblock \emph{arXiv preprint arXiv:2603.06985}, 2026.

\bibitem[Chitta et~al.(2023)Chitta, Prakash, Jaeger, Yu, Renz, and
  Geiger]{transfuser2023}
Kashyap Chitta, Aditya Prakash, Bernhard Jaeger, Zehao Yu, Katrin Renz, and
  Andreas Geiger.
\newblock {TransFuser: Imitation With Transformer-Based Sensor Fusion for
  Autonomous Driving}.
\newblock \emph{IEEE TPAMI}, 45\penalty0 (11):\penalty0 12878--12895, 2023.

\bibitem[Chodosh et~al.(2024)Chodosh, Ramanan, and
  Lucey]{chodosh2024reevaluating}
Nathaniel Chodosh, Deva Ramanan, and Simon Lucey.
\newblock {Re-Evaluating LiDAR Scene Flow}.
\newblock In \emph{WACV}, pages 6005--6015, 2024.

\bibitem[Dauner et~al.(2024)Dauner, Hallgarten, Li, Weng, Huang, Yang, Li,
  Gilitschenski, Ivanovic, Pavone, Geiger, and Chitta]{navsim2024}
Daniel Dauner, Marcel Hallgarten, Tianyu Li, Xinshuo Weng, Zhiyu Huang, Zetong
  Yang, Hongyang Li, Igor Gilitschenski, Boris Ivanovic, Marco Pavone, Andreas
  Geiger, and Kashyap Chitta.
\newblock {NAVSIM: Data-Driven Non-Reactive Autonomous Vehicle Simulation and
  Benchmarking}.
\newblock In \emph{NeurIPS}, pages 28706--28719, 2024.

\bibitem[de~Lutio et~al.(2022)de~Lutio, Becker, D'Aronco, Russo, Wegner, and
  Schindler]{delutio2022graph}
Riccardo de Lutio, Alexander Becker, Stefano D'Aronco, Stefania Russo, Jan~D.
  Wegner, and Konrad Schindler.
\newblock {Learning Graph Regularisation for Guided Super-Resolution}.
\newblock In \emph{CVPR}, pages 1979--1988, 2022.

\bibitem[Deng et~al.(2026)Deng, Chen, Wu, Chen, Zhu, Dai, Yang, and
  Wang]{gaussiandwmpp2026}
Tianchen Deng, Xuefeng Chen, Shuang Wu, Qu Chen, Jiajun Zhu, Bo Dai, Jianfei
  Yang, and Hesheng Wang.
\newblock {GaussianDWM++: Language-Grounded 3D Gaussian Driving World Model for
  Unified Scene Understanding, Editing, and Multi-Modal Generation}.
\newblock \emph{arXiv preprint arXiv:2608.16234}, 2026.

\bibitem[Ding et~al.(2024)Ding, Han, Xu, Liang, Zhang, and Li]{nuinstruct2024}
Xinpeng Ding, Jianhua Han, Hang Xu, Xiaodan Liang, Wei Zhang, and Xiaomeng Li.
\newblock {Holistic Autonomous Driving Understanding by Bird's-Eye-View
  Injected Multi-Modal Large Models}.
\newblock In \emph{CVPR}, pages 13668--13677, 2024.

\bibitem[Dosovitskiy et~al.(2021)Dosovitskiy, Beyer, Kolesnikov, Weissenborn,
  Zhai, Unterthiner, Dehghani, Minderer, Heigold, Gelly, Uszkoreit, and
  Houlsby]{vit}
Alexey Dosovitskiy, Lucas Beyer, Alexander Kolesnikov, Dirk Weissenborn,
  Xiaohua Zhai, Thomas Unterthiner, Mostafa Dehghani, Matthias Minderer, Georg
  Heigold, Sylvain Gelly, Jakob Uszkoreit, and Neil Houlsby.
\newblock {An Image is Worth 16x16 Words: Transformers for Image Recognition at
  Scale}.
\newblock In \emph{ICLR}, 2021.

\bibitem[Duan et~al.(2024)Duan, Yang, Qiao, Fang, Chen, Liu, Dong, Zang, Zhang,
  Wang, Lin, and Chen]{vlmevalkit}
Haodong Duan, Junming Yang, Yuxuan Qiao, Xinyu Fang, Lin Chen, Yuan Liu, Xiaoyi
  Dong, Yuhang Zang, Pan Zhang, Jiaqi Wang, Dahua Lin, and Kai Chen.
\newblock {VLMEvalKit: An Open-Source ToolKit for Evaluating Large
  Multi-Modality Models}.
\newblock In \emph{ACM MM}, pages 11198--11201, 2024.

\bibitem[Fan et~al.(2026)Fan, Zhang, Li, Zhang, Chen, Hu, Wang, Wang, Qu, Zhou,
  et~al.]{fan2025vlm3r}
Zhiwen Fan, Jian Zhang, Renjie Li, Junge Zhang, Runjin Chen, Hezhen Hu, Kevin
  Wang, Peihao Wang, Huaizhi Qu, Shijie Zhou, et~al.
\newblock {VLM-3R: Vision-Language Models Augmented with Instruction-Aligned 3D
  Reconstruction}.
\newblock In \emph{CVPR}, pages 31054--31065, 2026.

\bibitem[Fu et~al.(2025)Fu, Zhang, Zhao, Cui, Liang, Zhang, Zhang, Xie, Wang,
  and Bai]{orion2025}
Haoyu Fu, Diankun Zhang, Zongchuang Zhao, Jianfeng Cui, Dingkang Liang, Chong
  Zhang, Dingyuan Zhang, Hongwei Xie, Bing Wang, and Xiang Bai.
\newblock {ORION: A Holistic End-to-End Autonomous Driving Framework by
  Vision-Language Instructed Action Generation}.
\newblock In \emph{ICCV}, pages 24823--24834, 2025.

\bibitem[Gholami et~al.(2026)Gholami, Rezaei, Weimin, Mao, Zhou, Zhang, and
  Akbari]{ego3dbench2026}
Mohsen Gholami, Ahmad Rezaei, Zhou Weimin, Sitong Mao, Shunbo Zhou, Yong Zhang,
  and Mohammad Akbari.
\newblock {Spatial Reasoning with Vision-Language Models in Ego-Centric
  Multi-View Scenes}.
\newblock In \emph{ICLR}, 2026.

\bibitem[Guan et~al.(2024)Guan, Liu, Wu, Xian, Li, Liu, Wang, Chen, Huang,
  Yacoob, Manocha, and Zhou]{guan2024hallusionbench}
Tianrui Guan, Fuxiao Liu, Xiyang Wu, Ruiqi Xian, Zongxia Li, Xiaoyu Liu, Xijun
  Wang, Lichang Chen, Furong Huang, Yaser Yacoob, Dinesh Manocha, and Tianyi
  Zhou.
\newblock {HallusionBench: An Advanced Diagnostic Suite for Entangled Language
  Hallucination and Visual Illusion in Large Vision-Language Models}.
\newblock In \emph{CVPR}, 2024.

\bibitem[Gui et~al.(2026)Gui, Zhou, Guo, Gong, Tan, and
  Shen]{gui2026geocotdrive}
Xingtai Gui, Yucheng Zhou, Dongqian Guo, Jiahao Gong, Feiyang Tan, and Jianbing
  Shen.
\newblock {Explicit Geometric Chain-of-Thought for Vision-Language-Action in
  Autonomous Driving}.
\newblock In \emph{NeurIPS}, 2026.

\bibitem[Guo et~al.(2025)Guo, Zhang, Duan, He, Nie, Huang, Zhang, Liu, Zhao,
  and Chen]{surds2025}
Xianda Guo, Ruijun Zhang, Yiqun Duan, Yuhang He, Dujun Nie, Wenke Huang,
  Chenming Zhang, Shuai Liu, Hao Zhao, and Long Chen.
\newblock {SURDS: Benchmarking Spatial Understanding and Reasoning in Driving
  Scenarios with Vision Language Models}.
\newblock In \emph{NeurIPS}, 2025.

\bibitem[Halperin and M{\"a}hlisch(2026)]{founref2026}
Dan Halperin and Mirko M{\"a}hlisch.
\newblock {FounRef: Robust, Structure-Preserving, and Fast Metric Refinement of
  Frozen Monocular Foundation Priors with Sparse Anchors}.
\newblock \emph{arXiv preprint arXiv:2609.29224}, 2026.

\bibitem[He et~al.(2026)He, Hu, Su, Zhang, Liu, Li, Tian, Shen, Li, Li,
  et~al.]{drivezero2026}
Hao He, Chengcheng Hu, Zirun Su, Heng Zhang, Haisong Liu, Jinke Li, Haochen
  Tian, Zhenwei Shen, Hongyang Li, Zhichao Li, et~al.
\newblock {DriveZero: End-to-End Driving Beyond Human Demonstrations}.
\newblock \emph{arXiv preprint arXiv:2609.06055}, 2026.

\bibitem[Heinrich et~al.(2025)Heinrich, Ranzinger, Yin, Lu, Kautz, Tao,
  Catanzaro, and Molchanov]{heinrich2025radiov25}
Greg Heinrich, Mike Ranzinger, Hongxu Yin, Yao Lu, Jan Kautz, Andrew Tao, Bryan
  Catanzaro, and Pavlo Molchanov.
\newblock {RADIOv2.5: Improved Baselines for Agglomerative Vision Foundation
  Models}.
\newblock In \emph{CVPR}, pages 22487--22497, 2025.

\bibitem[Hu et~al.(2022)Hu, Shen, Wallis, Allen-Zhu, Li, Wang, Wang, and
  Chen]{hu2022lora}
Edward Hu, Yelong Shen, Phillip Wallis, Zeyuan Allen-Zhu, Yuanzhi Li, Shean
  Wang, Lu Wang, and Weizhu Chen.
\newblock {LoRA: Low-Rank Adaptation of Large Language Models}.
\newblock In \emph{ICLR}, 2022.

\bibitem[Hu et~al.(2024)Hu, Yin, Zhang, Cai, Long, Chen, Wang, Yu, Shen, and
  Shen]{metric3dv2}
Mu Hu, Wei Yin, Chi Zhang, Zhipeng Cai, Xiaoxiao Long, Hao Chen, Kaixuan Wang,
  Gang Yu, Chunhua Shen, and Shaojie Shen.
\newblock {Metric3D v2: A Versatile Monocular Geometric Foundation Model for
  Zero-Shot Metric Depth and Surface Normal Estimation}.
\newblock \emph{IEEE TPAMI}, 46\penalty0 (12):\penalty0 10579--10596, 2024.

\bibitem[Hu et~al.(2023)Hu, Yang, Chen, Li, Sima, Zhu, Chai, Du, Lin, Wang,
  et~al.]{hu2023uniad}
Yihan Hu, Jiazhi Yang, Li Chen, Keyu Li, Chonghao Sima, Xizhou Zhu, Siqi Chai,
  Senyao Du, Tianwei Lin, Wenhai Wang, et~al.
\newblock {Planning-Oriented Autonomous Driving}.
\newblock In \emph{CVPR}, pages 17853--17862, 2023.

\bibitem[Huang et~al.(2026{\natexlab{a}})Huang, Zhang, Yin, Wang, Li, Wang,
  Sun, and Wang]{drivingdepth2026}
Chi Huang, Wenhao Zhang, Hang Yin, YuAn Wang, Hao Li, Bosheng Wang, Xun Sun,
  and Liang Wang.
\newblock {DrivingDepth: Sparse-Prompted Pixel-wise Scale Correction for
  Driving Depth Estimation}.
\newblock \emph{arXiv preprint arXiv:2606.31488}, 2026{\natexlab{a}}.

\bibitem[Huang et~al.(2026{\natexlab{b}})Huang, Xiang, Liang, Huang, Wang, Xu,
  Tan, Zhou, Yang, and Chen]{coworldvla2026}
Minqing Huang, Yujiao Xiang, Zihan Liang, Jiajie Huang, Jingqi Wang, Zhi Xu,
  Feiyang Tan, Hangning Zhou, Mu Yang, and Gong Chen.
\newblock {CoWorld-VLA: Thinking in a Multi-Expert World Model for Autonomous
  Driving}.
\newblock In \emph{NeurIPS}, 2026{\natexlab{b}}.

\bibitem[Huang et~al.(2025{\natexlab{a}})Huang, Wu, Xie, and
  Han]{huang2025threedrs}
Xiaohu Huang, Jingjing Wu, Qunyi Xie, and Kai Han.
\newblock {3DRS: MLLMs Need 3D-Aware Representation Supervision for Scene
  Understanding}.
\newblock In \emph{NeurIPS}, pages 67961--67988, 2025{\natexlab{a}}.

\bibitem[Huang et~al.(2026{\natexlab{c}})Huang, Zhu, Lu, Huang, Zhang, Chen,
  Dai, Xie, and Li]{huang2026mindvla}
Yuzhou Huang, Benjin Zhu, Hengtong Lu, Victor Shea-Jay Huang, Haiming Zhang,
  Wei Chen, Jifeng Dai, Yan Xie, and Hongsheng Li.
\newblock {MindVLA-U1: VLA Beats VA with Unified Streaming Architecture for
  Autonomous Driving}.
\newblock \emph{arXiv preprint arXiv:2605.12624}, 2026{\natexlab{c}}.

\bibitem[Huang et~al.(2025{\natexlab{b}})Huang, Feng, Yan, Xiao, Jie, Zhong,
  Liang, and Ma]{drivemm2024}
Zhijian Huang, Chengjian Feng, Feng Yan, Baihui Xiao, Zequn Jie, Yujie Zhong,
  Xiaodan Liang, and Lin Ma.
\newblock {RoboTron-Drive: All-in-One Large Multimodal Model for Autonomous
  Driving}.
\newblock In \emph{ICCV}, pages 8011--8021, 2025{\natexlab{b}}.

\bibitem[Hwang et~al.(2025)Hwang, Xu, Lin, Hung, Ji, Choi, Huang, He,
  Covington, Sapp, Zhou, Guo, Anguelov, and Tan]{hwang2024emma}
Jyh-Jing Hwang, Runsheng Xu, Hubert Lin, Wei-Chih Hung, Jingwei Ji, Kristy
  Choi, Di Huang, Tong He, Paul Covington, Benjamin Sapp, Yin Zhou, James Guo,
  Dragomir Anguelov, and Mingxing Tan.
\newblock {EMMA: End-to-End Multimodal Model for Autonomous Driving}.
\newblock \emph{TMLR}, 2025.

\bibitem[Jiang et~al.(2023)Jiang, Chen, Xu, Liao, Chen, Zhou, Zhang, Liu,
  Huang, and Wang]{jiang2023vad}
Bo Jiang, Shaoyu Chen, Qing Xu, Bencheng Liao, Jiajie Chen, Helong Zhou, Qian
  Zhang, Wenyu Liu, Chang Huang, and Xinggang Wang.
\newblock {VAD: Vectorized Scene Representation for Efficient Autonomous
  Driving}.
\newblock In \emph{ICCV}, pages 8340--8350, 2023.

\bibitem[Jiang et~al.(2026)Jiang, Chen, Liao, Zhang, Yin, Zhang, Huang, Liu,
  and Wang]{jiang2024senna}
Bo Jiang, Shaoyu Chen, Bencheng Liao, Xingyu Zhang, Wei Yin, Qian Zhang, Chang
  Huang, Wenyu Liu, and Xinggang Wang.
\newblock {Senna: Bridging Large Vision-Language Models and End-to-End
  Autonomous Driving}.
\newblock \emph{IJCV}, 134\penalty0 (9):\penalty0 407, 2026.

\bibitem[Karhade et~al.(2026)Karhade, Keetha, Zhang, Gupta, Sharma, Scherer,
  and Ramanan]{any4d2025}
Jay Karhade, Nikhil Keetha, Yuchen Zhang, Tanisha Gupta, Akash Sharma,
  Sebastian Scherer, and Deva Ramanan.
\newblock {Any4D: Unified Feed-Forward Metric 4D Reconstruction}.
\newblock In \emph{CVPR}, pages 14578--14589, 2026.

\bibitem[Keetha et~al.(2026)Keetha, M{\"u}ller, Sch{\"o}nberger, Porzi, Zhang,
  Fischer, Knapitsch, Zauss, Weber, Antunes, Luiten, Lopez-Antequera,
  Rota~Bul{\`o}, Richardt, Ramanan, Scherer, and Kontschieder]{mapanything2026}
Nikhil Keetha, Norman M{\"u}ller, Johannes Sch{\"o}nberger, Lorenzo Porzi,
  Yuchen Zhang, Tobias Fischer, Arno Knapitsch, Duncan Zauss, Ethan Weber,
  Nelson Antunes, Jonathon Luiten, Manuel Lopez-Antequera, Samuel
  Rota~Bul{\`o}, Christian Richardt, Deva Ramanan, Sebastian Scherer, and Peter
  Kontschieder.
\newblock {MapAnything: Universal Feed-Forward Metric 3D Reconstruction}.
\newblock In \emph{3DV}, 2026.

\bibitem[Kembhavi et~al.(2016)Kembhavi, Salvato, Kolve, Seo, Hajishirzi, and
  Farhadi]{kembhavi2016ai2d}
Aniruddha Kembhavi, Mike Salvato, Eric Kolve, Minjoon Seo, Hannaneh Hajishirzi,
  and Ali Farhadi.
\newblock {A Diagram Is Worth A Dozen Images}.
\newblock In \emph{ECCV}, 2016.

\bibitem[Li et~al.(2023{\natexlab{a}})Li, Wang, Wang, Ge, Ge, and
  Shan]{li2023seedbench}
Bohao Li, Rui Wang, Guangzhi Wang, Yuying Ge, Yixiao Ge, and Ying Shan.
\newblock {SEED-Bench: Benchmarking Multimodal LLMs with Generative
  Comprehension}.
\newblock \emph{arXiv preprint arXiv:2307.16125}, 2023{\natexlab{a}}.

\bibitem[Li et~al.(2026{\natexlab{a}})Li, Song, Zhao, Wang, Ding, Wang, Zeng,
  and Li]{spatialforcing2026}
Fuhao Li, Wenxuan Song, Han Zhao, Jingbo Wang, Pengxiang Ding, Donglin Wang,
  Long Zeng, and Haoang Li.
\newblock {Spatial Forcing: Implicit Spatial Representation Alignment for
  Vision-language-action Model}.
\newblock In \emph{ICLR}, 2026{\natexlab{a}}.

\bibitem[Li et~al.(2026{\natexlab{b}})Li, Wu, Hu, Huang, Sun, Hao, Lang, Zhu,
  and Zhang]{sgdrive2026}
Jingyu Li, Junjie Wu, Dongnan Hu, Xiangkai Huang, Bin Sun, Zhihui Hao, Xianpeng
  Lang, Xiatian Zhu, and Li Zhang.
\newblock {SGDrive: Scene-to-Goal Hierarchical World Cognition for Autonomous
  Driving}.
\newblock In \emph{CVPR}, pages 4032--4042, 2026{\natexlab{b}}.

\bibitem[Li et~al.(2026{\natexlab{c}})Li, Zhang, Jin, Deng, Zhu, and
  Zhang]{imagidrive2025}
Jingyu Li, Bozhou Zhang, Xin Jin, Jiankang Deng, Xiatian Zhu, and Li Zhang.
\newblock {ImagiDrive: A Unified Imagination-and-Planning Framework for
  Autonomous Driving}.
\newblock In \emph{ICRA}, pages 14537--14544, 2026{\natexlab{c}}.

\bibitem[Li et~al.(2025{\natexlab{a}})Li, Li, Lan, Xie, Zhang, Liu, Wu, Yu, and
  Alvarez]{hydramdppp2025}
Kailin Li, Zhenxin Li, Shiyi Lan, Yuan Xie, Zhizhong Zhang, Jiayi Liu, Zuxuan
  Wu, Zhiding Yu, and Jose~M. Alvarez.
\newblock {Hydra-MDP++: Advancing End-to-End Driving via Expert-Guided
  Hydra-Distillation}.
\newblock \emph{arXiv preprint arXiv:2503.12820}, 2025{\natexlab{a}}.

\bibitem[Li et~al.(2026{\natexlab{d}})Li, Zhang, Holtz, Yu, Yang, Lai, Song,
  Geiger, and Zell]{li2026spacedrive}
Peizheng Li, Zhenghao Zhang, David Holtz, Hang Yu, Yutong Yang, Yuzhi Lai, Rui
  Song, Andreas Geiger, and Andreas Zell.
\newblock {SpaceDrive: Infusing Spatial Awareness into VLM-based Autonomous
  Driving}.
\newblock In \emph{CVPR}, pages 40096--40107, 2026{\natexlab{d}}.

\bibitem[Li et~al.(2023{\natexlab{b}})Li, Du, Zhou, Wang, Zhao, and
  Wen]{li2023pope}
Yifan Li, Yifan Du, Kun Zhou, Jinpeng Wang, Wayne~Xin Zhao, and Ji-Rong Wen.
\newblock {Evaluating Object Hallucination in Large Vision-Language Models}.
\newblock In \emph{EMNLP}, 2023{\natexlab{b}}.

\bibitem[Li et~al.(2025{\natexlab{b}})Li, Wang, Liu, He, Fan, and
  Zhang]{wote2025}
Yingyan Li, Yuqi Wang, Yang Liu, Jiawei He, Lue Fan, and Zhaoxiang Zhang.
\newblock {End-to-End Driving with Online Trajectory Evaluation via BEV World
  Model}.
\newblock In \emph{ICCV}, pages 27137--27146, 2025{\natexlab{b}}.

\bibitem[Li et~al.(2026{\natexlab{e}})Li, Shang, Liu, Zhan, Wang, Wang, Chen,
  Wang, An, Tang, Hou, Fan, and Zhang]{drivevlaw02026}
Yingyan Li, Shuyao Shang, Weisong Liu, Bing Zhan, Haochen Wang, Yuqi Wang,
  Yuntao Chen, Xiaoman Wang, Yasong An, Chufeng Tang, Lu Hou, Lue Fan, and
  Zhaoxiang Zhang.
\newblock {DriveVLA-W0: World Models Amplify Data Scaling Law in Autonomous
  Driving}.
\newblock In \emph{ICLR}, 2026{\natexlab{e}}.

\bibitem[Li et~al.(2026{\natexlab{f}})Li, Xiong, Guo, Li, Yan, Xu, Zhou, Chen,
  Sun, Wang, Ma, Chen, Ye, Liu, and Wang]{recogdrive2025}
Yongkang Li, Kaixin Xiong, Xiangyu Guo, Fang Li, Sixu Yan, Gangwei Xu, Lijun
  Zhou, Long Chen, Haiyang Sun, Bing Wang, Kun Ma, Guang Chen, Hangjun Ye,
  Wenyu Liu, and Xinggang Wang.
\newblock {ReCogDrive: A Reinforced Cognitive Framework for End-to-End
  Autonomous Driving}.
\newblock In \emph{ICLR}, 2026{\natexlab{f}}.

\bibitem[Li et~al.(2026{\natexlab{g}})Li, Zhou, Yan, Liao, Yan, Xiong, Chen,
  Xie, Wang, Chen, Ye, Liu, Sun, and Wang]{unidrivevla2026}
Yongkang Li, Lijun Zhou, Sixu Yan, Bencheng Liao, Tianyi Yan, Kaixin Xiong,
  Long Chen, Hongwei Xie, Bing Wang, Guang Chen, Hangjun Ye, Wenyu Liu, Haiyang
  Sun, and Xinggang Wang.
\newblock {UniDriveVLA: Unifying Understanding, Perception, and Action Planning
  for Autonomous Driving}.
\newblock \emph{arXiv preprint arXiv:2604.02190}, 2026{\natexlab{g}}.

\bibitem[Li et~al.(2024{\natexlab{a}})Li, Li, Wang, Lan, Yu, Ji, Li, Zhu,
  Kautz, Wu, Jiang, and Alvarez]{hydramdp2024}
Zhenxin Li, Kailin Li, Shihao Wang, Shiyi Lan, Zhiding Yu, Yishen Ji, Zhiqi Li,
  Ziyue Zhu, Jan Kautz, Zuxuan Wu, Yu-Gang Jiang, and Jose~M. Alvarez.
\newblock {Hydra-MDP: End-to-end Multimodal Planning with Multi-target
  Hydra-Distillation}.
\newblock \emph{arXiv preprint arXiv:2406.06978}, 2024{\natexlab{a}}.

\bibitem[Li et~al.(2024{\natexlab{b}})Li, Yu, Lan, Li, Kautz, Lu, and
  Alvarez]{li2024bevplanner}
Zhiqi Li, Zhiding Yu, Shiyi Lan, Jiahan Li, Jan Kautz, Tong Lu, and Jose~M.
  Alvarez.
\newblock {Is Ego Status All You Need for Open-Loop End-to-End Autonomous
  Driving?}
\newblock In \emph{CVPR}, pages 14864--14873, 2024{\natexlab{b}}.

\bibitem[Li et~al.(2025{\natexlab{c}})Li, Wang, Lan, Yu, Wu, and
  Alvarez]{hydranext2025}
Zhenxin Li, Shihao Wang, Shiyi Lan, Zhiding Yu, Zuxuan Wu, and Jose~M. Alvarez.
\newblock {Hydra-NeXt: Robust Closed-Loop Driving with Open-Loop Training}.
\newblock In \emph{ICCV}, pages 27305--27314, 2025{\natexlab{c}}.

\bibitem[Lian et~al.(2026)Lian, Tang, Li, Gao, Wang, Wang, Meng, Ru, Cui, Zhu,
  Cao, Kang, Chen, Wang, and Zhang]{drivekd2026}
Weitong Lian, Zecong Tang, Haoran Li, Tianjian Gao, Yifei Wang, Zixu Wang,
  Lingyi Meng, Tengju Ru, Zhejun Cui, Yichen Zhu, Hangshuo Cao, Qi Kang,
  Tianxing Chen, Kaixuan Wang, and Yu Zhang.
\newblock {Drive-KD: Multi-Teacher Distillation for VLMs in Autonomous
  Driving}.
\newblock \emph{arXiv preprint arXiv:2601.21288}, 2026.

\bibitem[Liao et~al.(2025)Liao, Chen, Yin, Jiang, Wang, Yan, Zhang, Li, Zhang,
  Zhang, and Wang]{diffusiondrive2025}
Bencheng Liao, Shaoyu Chen, Haoran Yin, Bo Jiang, Cheng Wang, Sixu Yan, Xinbang
  Zhang, Xiangyu Li, Ying Zhang, Qian Zhang, and Xinggang Wang.
\newblock {DiffusionDrive: Truncated Diffusion Model for End-to-End Autonomous
  Driving}.
\newblock In \emph{CVPR}, pages 12037--12047, 2025.

\bibitem[Lin et~al.(2025)Lin, Peng, Chen, Peng, Sun, Liu, Bao, Feng, Zhou, and
  Kang]{promptda2024}
Haotong Lin, Sida Peng, Jingxiao Chen, Songyou Peng, Jiaming Sun, Minghuan Liu,
  Hujun Bao, Jiashi Feng, Xiaowei Zhou, and Bingyi Kang.
\newblock {Prompting Depth Anything for 4K Resolution Accurate Metric Depth
  Estimation}.
\newblock In \emph{CVPR}, pages 17070--17080, 2025.

\bibitem[Lin et~al.(2026)Lin, Chen, Liew, Chen, Li, Zhao, Peng, Guo, Zhou, Shi,
  Feng, and Kang]{lin2025depthanything3}
Haotong Lin, Sili Chen, Jun~Hao Liew, Donny~Y. Chen, Zhenyu Li, Yang Zhao, Sida
  Peng, Hengkai Guo, Xiaowei Zhou, Guang Shi, Jiashi Feng, and Bingyi Kang.
\newblock {Depth Anything 3: Recovering the Visual Space from Any Views}.
\newblock In \emph{ICLR}, 2026.

\bibitem[Liu et~al.(2023)Liu, Li, Wu, and Lee]{liu2023llava}
Haotian Liu, Chunyuan Li, Qingyang Wu, and Yong~Jae Lee.
\newblock {Visual Instruction Tuning}.
\newblock In \emph{NeurIPS}, pages 34892--34916, 2023.

\bibitem[Liu et~al.(2024)Liu, Duan, Zhang, Li, Zhang, Zhao, Yuan, Wang, He,
  Liu, Chen, and Lin]{liu2024mmbench}
Yuan Liu, Haodong Duan, Yuanhan Zhang, Bo Li, Songyang Zhang, Wangbo Zhao, Yike
  Yuan, Jiaqi Wang, Conghui He, Ziwei Liu, Kai Chen, and Dahua Lin.
\newblock {MMBench: Is Your Multi-modal Model an All-Around Player?}
\newblock In \emph{ECCV}, pages 216--233, 2024.

\bibitem[Liu et~al.(2026)Liu, Huang, Yang, Yan, Wang, Hou, Lin, Bai, and
  Zhao]{drivepi2026}
Zhe Liu, Runhui Huang, Rui Yang, Siming Yan, Zining Wang, Lu Hou, Di Lin, Xiang
  Bai, and Hengshuang Zhao.
\newblock {DrivePI: Spatial-aware 4D MLLM for Unified Autonomous Driving
  Understanding, Perception, Prediction and Planning}.
\newblock In \emph{CVPR}, pages 3688--3698, 2026.

\bibitem[Ljungbergh et~al.(2026)Ljungbergh, Lilja, Tonderski, Ling,
  Lindstr{\"o}m, Verbeke, Fu, Petersson, Hammarstrand, and Felsberg]{gasp2025}
William Ljungbergh, Adam Lilja, Adam Tonderski, Arvid~Laveno Ling, Carl
  Lindstr{\"o}m, Willem Verbeke, Junsheng Fu, Christoffer Petersson, Lars
  Hammarstrand, and Michael Felsberg.
\newblock {GASP: Unifying Geometric and Semantic Self-Supervised Pre-training
  for Autonomous Driving}.
\newblock In \emph{WACV}, 2026.

\bibitem[Luo et~al.(2026{\natexlab{a}})Luo, Li, Xu, Ji, Zhang, Wang, Shen, Cui,
  Chen, Chen, Ye, Yang, and Wen]{lastvla2026}
Yuechen Luo, Fang Li, Shaoqing Xu, Yang Ji, Zehan Zhang, Bing Wang, Yuannan
  Shen, Jianwei Cui, Long Chen, Guang Chen, Hangjun Ye, Zhi-Xin Yang, and Fuxi
  Wen.
\newblock {LaST-VLA: Thinking in Latent Spatio-Temporal Space for
  Vision-Language-Action in Autonomous Driving}.
\newblock In \emph{NeurIPS}, 2026{\natexlab{a}}.

\bibitem[Luo et~al.(2026{\natexlab{b}})Luo, Li, Xu, Lai, Yang, Chen, Luo, Xie,
  Jiang, Liu, Chen, Wang, and Yang]{adathinkdrive2025}
Yuechen Luo, Fang Li, Shaoqing Xu, Zhiyi Lai, Lei Yang, Qimao Chen, Ziang Luo,
  Zixun Xie, Shengyin Jiang, Jiaxin Liu, Long Chen, Bing Wang, and Zhi-Xin
  Yang.
\newblock {AdaThinkDrive: Adaptive Thinking via Reinforcement Learning for
  Autonomous Driving}.
\newblock In \emph{ICRA}, pages 14489--14496, 2026{\natexlab{b}}.

\bibitem[Ma et~al.(2026)Ma, Cao, Ding, Zhang, Wang, Ivanovic, Jiang, Pavone,
  and Xiao]{ma2025dvlmad}
Yingzi Ma, Yulong Cao, Wenhao Ding, Shuibai Zhang, Yan Wang, Boris Ivanovic,
  Ming Jiang, Marco Pavone, and Chaowei Xiao.
\newblock {dVLM-AD: Enhance Diffusion Vision-Language-Model for Driving via
  Controllable Reasoning}.
\newblock In \emph{CVPR Findings}, 2026.

\bibitem[Marcu et~al.(2024)Marcu, Chen, H{\"u}nermann, Karnsund, Hanotte,
  Chidananda, Nair, Badrinarayanan, Kendall, Shotton, Arani, and
  Sinavski]{marcu2024lingoqa}
Ana-Maria Marcu, Long Chen, Jan H{\"u}nermann, Alice Karnsund, Benoit Hanotte,
  Prajwal Chidananda, Saurabh Nair, Vijay Badrinarayanan, Alex Kendall, Jamie
  Shotton, Elahe Arani, and Oleg Sinavski.
\newblock {LingoQA: Visual Question Answering for Autonomous Driving}.
\newblock In \emph{ECCV}, pages 252--269, 2024.

\bibitem[{NAVSIM contributors}(2025)]{navsimfix2025}
{NAVSIM contributors}.
\newblock {Fix human filter bug (Issue \#151)}.
\newblock GitHub, autonomousvision/navsim, commit 359c7f7, 2025.
\newblock NAVSIM devkit.

\bibitem[{NVIDIA} et~al.(2025){NVIDIA}, Agarwal, Ali, Bala, Balaji, Barker,
  Cai, Chattopadhyay, Chen, Cui, et~al.]{cosmos}
{NVIDIA}, Niket Agarwal, Arslan Ali, Maciej Bala, Yogesh Balaji, Erik Barker,
  Tiffany Cai, Prithvijit Chattopadhyay, Yongxin Chen, Yin Cui, et~al.
\newblock {Cosmos World Foundation Model Platform for Physical AI}.
\newblock \emph{arXiv preprint arXiv:2501.03575}, 2025.

\bibitem[Papineni et~al.(2002)Papineni, Roukos, Ward, and
  Zhu]{papineni2002bleu}
Kishore Papineni, Salim Roukos, Todd Ward, and Wei-Jing Zhu.
\newblock {BLEU: a Method for Automatic Evaluation of Machine Translation}.
\newblock In \emph{ACL}, pages 311--318, 2002.

\bibitem[Piccinelli et~al.(2026)Piccinelli, Sakaridis, Yang, Segu, Li,
  Abbeloos, and Van~Gool]{unidepthv2}
Luigi Piccinelli, Christos Sakaridis, Yung-Hsu Yang, Mattia Segu, Siyuan Li,
  Wim Abbeloos, and Luc Van~Gool.
\newblock {UniDepthV2: Universal Monocular Metric Depth Estimation Made
  Simpler}.
\newblock \emph{IEEE TPAMI}, 48\penalty0 (3):\penalty0 2354--2367, 2026.

\bibitem[Qian et~al.(2026)Qian, Zhang, Wu, and Cremers]{flow4r2026}
Shenhan Qian, Ganlin Zhang, Shangzhe Wu, and Daniel Cremers.
\newblock {Flow4R: Unifying 4D Reconstruction and Tracking with Scene Flow}.
\newblock In \emph{ECCV}, pages 57--75, 2026.

\bibitem[Qian et~al.(2024)Qian, Chen, Zhuo, Jiao, and
  Jiang]{qian2024nuscenesqa}
Tianwen Qian, Jingjing Chen, Linhai Zhuo, Yang Jiao, and Yu-Gang Jiang.
\newblock {NuScenes-QA: A Multi-Modal Visual Question Answering Benchmark for
  Autonomous Driving Scenario}.
\newblock In \emph{AAAI}, pages 4542--4550, 2024.

\bibitem[Qin et~al.(2025)Qin, Wei, Ge, Kallidromitis, Fu, Darrell, and
  Wang]{qin2025covt}
Yiming Qin, Bomin Wei, Jiaxin Ge, Konstantinos Kallidromitis, Stephanie Fu,
  Trevor Darrell, and XuDong Wang.
\newblock {Chain-of-Visual-Thought: Teaching VLMs to See and Think Better with
  Continuous Visual Tokens}.
\newblock \emph{arXiv preprint arXiv:2511.19418}, 2025.

\bibitem[Radford et~al.(2021)Radford, Kim, Hallacy, Ramesh, Goh, Agarwal,
  Sastry, Askell, Mishkin, Clark, Krueger, and Sutskever]{radford2021clip}
Alec Radford, Jong~Wook Kim, Chris Hallacy, Aditya Ramesh, Gabriel Goh,
  Sandhini Agarwal, Girish Sastry, Amanda Askell, Pamela Mishkin, Jack Clark,
  Gretchen Krueger, and Ilya Sutskever.
\newblock {Learning Transferable Visual Models From Natural Language
  Supervision}.
\newblock In \emph{ICML}, pages 8748--8763, 2021.

\bibitem[Ranftl et~al.(2021)Ranftl, Bochkovskiy, and Koltun]{ranftl2021dpt}
Ren{\'e} Ranftl, Alexey Bochkovskiy, and Vladlen Koltun.
\newblock {Vision Transformers for Dense Prediction}.
\newblock In \emph{ICCV}, pages 12179--12188, 2021.

\bibitem[Ranzinger et~al.(2024{\natexlab{a}})Ranzinger, Barker, Heinrich,
  Molchanov, Catanzaro, and Tao]{ranzinger2024phis}
Mike Ranzinger, Jon Barker, Greg Heinrich, Pavlo Molchanov, Bryan Catanzaro,
  and Andrew Tao.
\newblock {PHI-S: Distribution Balancing for Label-Free Multi-Teacher
  Distillation}.
\newblock \emph{arXiv preprint arXiv:2410.01680}, 2024{\natexlab{a}}.

\bibitem[Ranzinger et~al.(2024{\natexlab{b}})Ranzinger, Heinrich, Kautz, and
  Molchanov]{amradio}
Mike Ranzinger, Greg Heinrich, Jan Kautz, and Pavlo Molchanov.
\newblock {AM-RADIO: Agglomerative Vision Foundation Model Reduce All Domains
  Into One}.
\newblock In \emph{CVPR}, pages 12490--12500, 2024{\natexlab{b}}.

\bibitem[Ronneberger et~al.(2015)Ronneberger, Fischer, and Brox]{unet}
Olaf Ronneberger, Philipp Fischer, and Thomas Brox.
\newblock {U-Net: Convolutional Networks for Biomedical Image Segmentation}.
\newblock In \emph{MICCAI}, pages 234--241, 2015.

\bibitem[Rowe et~al.(2025)Rowe, de~Schaetzen, Girgis, Pal, and
  Paull]{rowe2025poutine}
Luke Rowe, Rodrigue de Schaetzen, Roger Girgis, Christopher Pal, and Liam
  Paull.
\newblock {Poutine: Vision-Language-Trajectory Pre-Training and Reinforcement
  Learning Post-Training Enable Robust End-to-End Autonomous Driving}.
\newblock \emph{arXiv preprint arXiv:2506.11234}, 2025.

\bibitem[Shang et~al.(2024)Shang, Schmeckpeper, May, Minniti, Kelestemur,
  Watkins, and Herlant]{theia2024}
Jinghuan Shang, Karl Schmeckpeper, Brandon~B. May, Maria~Vittoria Minniti,
  Tarik Kelestemur, David Watkins, and Laura Herlant.
\newblock {Theia: Distilling Diverse Vision Foundation Models for Robot
  Learning}.
\newblock In \emph{CoRL}, pages 724--748, 2024.

\bibitem[Shi et~al.(2026)Shi, Zhang, Zhu, Li, Zhu, and Yuan]{shi20263dthinkvla}
Jiaxin Shi, Xidong Zhang, Fucai Zhu, Zhe Li, Siyu Zhu, and Weihao Yuan.
\newblock {3DThinkVLA: Endowing Vision-Language-Action Models with Latent 3D
  Priors via 3D-Thinking-Guided Co-training}.
\newblock \emph{arXiv preprint arXiv:2606.04436}, 2026.

\bibitem[Sima et~al.(2024)Sima, Renz, Chitta, Chen, Zhang, Xie, Bei{\ss}wenger,
  Luo, Geiger, and Li]{drivelm2024}
Chonghao Sima, Katrin Renz, Kashyap Chitta, Li Chen, Hanxue Zhang, Chengen Xie,
  Jens Bei{\ss}wenger, Ping Luo, Andreas Geiger, and Hongyang Li.
\newblock {DriveLM: Driving with Graph Visual Question Answering}.
\newblock In \emph{ECCV}, pages 256--274, 2024.

\bibitem[Sim{\'e}oni et~al.(2026)Sim{\'e}oni, Vo, Seitzer, Baldassarre, Oquab,
  Jose, Khalidov, Szafraniec, Yi, Ramamonjisoa, et~al.]{simeoni2025dinov3}
Oriane Sim{\'e}oni, Huy~V. Vo, Maximilian Seitzer, Federico Baldassarre, Maxime
  Oquab, Cijo Jose, Vasil Khalidov, Marc Szafraniec, Seungeun Yi, Micha{\"e}l
  Ramamonjisoa, et~al.
\newblock {DINOv3}.
\newblock \emph{TMLR}, 2026.

\bibitem[Sucar et~al.(2026)Sucar, Insafutdinov, Lai, and
  Vedaldi]{sucar2026vdpm}
Edgar Sucar, Eldar Insafutdinov, Zihang Lai, and Andrea Vedaldi.
\newblock {V-DPM: 4D Video Reconstruction with Dynamic Point Maps}.
\newblock In \emph{CVPR}, pages 14502--14511, 2026.

\bibitem[Tan et~al.(2026)Tan, Chitta, Chen, Tian, You, Wang, Luo, Cao,
  Kr{\"a}henb{\"u}hl, Pavone, and Ivanovic]{tan2026lcdrive}
Shuhan Tan, Kashyap Chitta, Yuxiao Chen, Ran Tian, Yurong You, Yan Wang, Wenjie
  Luo, Yulong Cao, Philipp Kr{\"a}henb{\"u}hl, Marco Pavone, and Boris
  Ivanovic.
\newblock {Latent Chain-of-Thought World Modeling for End-to-End Autonomous
  Driving}.
\newblock In \emph{CVPR}, pages 39724--39733, 2026.

\bibitem[Tian et~al.(2024)Tian, Gu, Li, Liu, Wang, Zhao, Zhan, Jia, Lang, and
  Zhao]{tian2024drivevlm}
Xiaoyu Tian, Junru Gu, Bailin Li, Yicheng Liu, Yang Wang, Zhiyong Zhao, Kun
  Zhan, Peng Jia, XianPeng Lang, and Hang Zhao.
\newblock {DriveVLM: The Convergence of Autonomous Driving and Large
  Vision-Language Models}.
\newblock In \emph{CoRL}, pages 4698--4726, 2024.

\bibitem[Viola et~al.(2025)Viola, Qu, Metzger, Ke, Becker, Schindler, and
  Obukhov]{marigolddc2024}
Massimiliano Viola, Kevin Qu, Nando Metzger, Bingxin Ke, Alexander Becker,
  Konrad Schindler, and Anton Obukhov.
\newblock {Marigold-DC: Zero-Shot Monocular Depth Completion with Guided
  Diffusion}.
\newblock In \emph{ICCV}, pages 5359--5370, 2025.

\bibitem[Vo et~al.(2026)Vo, Nguyen, Vo, Tran, Nguyen, Ngo, Bui, Nguyen, Nguyen,
  and Le]{omnispace2026}
Hao Vo, Phu~Loc Nguyen, Khoa Vo, Sieu Tran, Duc~Minh Nguyen, Xuan~Cuong Ngo,
  Nghi D.~Q. Bui, Anh Nguyen, Duy Minh~Ho Nguyen, and Ngan Le.
\newblock {OmniSpace: Efficient Geometry Awareness for Autonomous Vehicles
  MLLMs}.
\newblock In \emph{NeurIPS}, 2026.

\bibitem[Wang et~al.(2025{\natexlab{a}})Wang, Song, He, Chen, Pan, Deng, and
  Gu]{wang2025hmvlm}
Daming Wang, Yuhao Song, Zijian He, Kangliang Chen, Xing Pan, Lu Deng, and
  Weihao Gu.
\newblock {HMVLM: Multistage Reasoning-Enhanced Vision-Language Model for
  Long-Tailed Driving Scenarios}.
\newblock \emph{arXiv preprint arXiv:2506.05883}, 2025{\natexlab{a}}.

\bibitem[Wang et~al.(2025{\natexlab{b}})Wang, Chen, Karaev, Vedaldi, Rupprecht,
  and Novotny]{wang2025vggt}
Jianyuan Wang, Minghao Chen, Nikita Karaev, Andrea Vedaldi, Christian
  Rupprecht, and David Novotny.
\newblock {VGGT: Visual Geometry Grounded Transformer}.
\newblock In \emph{CVPR}, pages 5294--5306, 2025{\natexlab{b}}.

\bibitem[Wang et~al.(2026{\natexlab{a}})Wang, Li, Huang, Dang, Ye, Han, and
  Chen]{wang2026vggdrive}
Jie Wang, Guang Li, Zhijian Huang, Chenxu Dang, Hangjun Ye, Yahong Han, and
  Long Chen.
\newblock {VGGDrive: Empowering Vision-Language Models with Cross-View
  Geometric Grounding for Autonomous Driving}.
\newblock In \emph{CVPR}, pages 10954--10964, 2026{\natexlab{a}}.

\bibitem[Wang et~al.(2026{\natexlab{b}})Wang, Li, Huang, Li, Dang, Ye, Han, and
  Chen]{lecdrive2026}
Jie Wang, Guang Li, Zhijian Huang, Jinlong Li, Chenxu Dang, Hangjun Ye, Yahong
  Han, and Long Chen.
\newblock {Think Densely, Act Sparsely: Latent Expert Cognitive Chains for
  Vision-Language-Action Autonomous Driving}.
\newblock In \emph{NeurIPS}, 2026{\natexlab{b}}.

\bibitem[Wang et~al.(2024)Wang, Kim, Yang, Yu, Ivanovic, Waslander, Wang,
  Fidler, Pavone, and Karkus]{wang2024distillnerf}
Letian Wang, Seung~Wook Kim, Jiawei Yang, Cunjun Yu, Boris Ivanovic, Steven~L.
  Waslander, Yue Wang, Sanja Fidler, Marco Pavone, and Peter Karkus.
\newblock {DistillNeRF: Perceiving 3D Scenes from Single-Glance Images by
  Distilling Neural Fields and Foundation Model Features}.
\newblock In \emph{Advances in Neural Information Processing Systems}, 2024.

\bibitem[Wang et~al.(2025{\natexlab{c}})Wang, Xu, Dong, Deng, Xiang, Lv, Sun,
  Tong, and Yang]{moge2_2025}
Ruicheng Wang, Sicheng Xu, Yue Dong, Yu Deng, Jianfeng Xiang, Zelong Lv,
  Guangzhong Sun, Xin Tong, and Jiaolong Yang.
\newblock {MoGe-2: Accurate Monocular Geometry with Metric Scale and Sharp
  Details}.
\newblock In \emph{NeurIPS}, 2025{\natexlab{c}}.

\bibitem[Wang et~al.(2025{\natexlab{d}})Wang, Yu, Jiang, Lan, Shi, Chang,
  Kautz, Li, and Alvarez]{wang2024omnidrive}
Shihao Wang, Zhiding Yu, Xiaohui Jiang, Shiyi Lan, Min Shi, Nadine Chang, Jan
  Kautz, Ying Li, and Jose~M. Alvarez.
\newblock {OmniDrive: A Holistic Vision-Language Dataset for Autonomous Driving
  with Counterfactual Reasoning}.
\newblock In \emph{CVPR}, pages 22442--22452, 2025{\natexlab{d}}.

\bibitem[Wang et~al.(2026{\natexlab{c}})Wang, Chen, Yang, Wang, Zhang, Zhao,
  and Zhao]{priorda2025}
Zehan Wang, Siyu Chen, Lihe Yang, Jialei Wang, Ziang Zhang, Hengshuang Zhao,
  and Zhou Zhao.
\newblock {Depth Anything with Any Prior}.
\newblock In \emph{ICLR}, 2026{\natexlab{c}}.

\bibitem[Wei et~al.(2026{\natexlab{a}})Wei, Yao, Cui, Li, Zhong, Bai, and
  Yang]{depthevidence2026}
Jiangning Wei, Yuan Yao, Miaomiao Cui, Mingsheng Li, Humen Zhong, Shuai Bai,
  and Zhibo Yang.
\newblock {DepthEvidence: Unifying Metric Depth Prediction and Geometric
  Reasoning in Multimodal Language Models}.
\newblock \emph{arXiv preprint arXiv:2609.31103}, 2026{\natexlab{a}}.

\bibitem[Wei et~al.(2026{\natexlab{b}})Wei, Li, Kan, Jiang, Long, Liu, Shen,
  Liu, Tan, Lin, et~al.]{youtuvl2026}
Zhixiang Wei, Yi Li, Zhehan Kan, Xinghua Jiang, Zuwei Long, Shifeng Liu, Hongze
  Shen, Wei Liu, Xiaoyu Tan, Haojia Lin, et~al.
\newblock {Youtu-VL: Unleashing Visual Potential via Unified Vision-Language
  Supervision}.
\newblock \emph{arXiv preprint arXiv:2601.19798}, 2026{\natexlab{b}}.

\bibitem[Weng et~al.(2024)Weng, Ivanovic, Wang, Wang, and
  Pavone]{paradrive2024}
Xinshuo Weng, Boris Ivanovic, Yan Wang, Yue Wang, and Marco Pavone.
\newblock {PARA-Drive: Parallelized Architecture for Real-time Autonomous
  Driving}.
\newblock In \emph{CVPR}, pages 15449--15458, 2024.

\bibitem[Wiedmann et~al.(2026)Wiedmann, Zohar, Mahla, Wang, Li, Frere, von
  Werra, Gosthipaty, and Marafioti]{finevision2025}
Luis Wiedmann, Orr Zohar, Amir Mahla, Xiaohan Wang, Rui Li, Thibaud Frere,
  Leandro von Werra, Aritra~Roy Gosthipaty, and Andr{\'e}s Marafioti.
\newblock {FineVision: Open Data Is All You Need}.
\newblock In \emph{NeurIPS}, 2026.

\bibitem[Wozniak et~al.(2026)Wozniak, Ericsson, Govindarajan, Nyberg,
  Gustafsson, Jensfelt, and Andersson]{wozniak2026hilda}
Maciej Wozniak, Jesper Ericsson, Hariprasath Govindarajan, Truls Nyberg, Thomas
  Gustafsson, Patric Jensfelt, and Olov Andersson.
\newblock {HilDA: Hierarchical Distillation with Diffusion for Advancing
  Self-supervised LiDAR Pre-training}.
\newblock In \emph{ECCV}, pages 294--314, 2026.

\bibitem[Wu et~al.(2025)Wu, Liu, Hung, and Duan]{wu2025spatialmllm}
Diankun Wu, Fangfu Liu, Yi-Hsin Hung, and Yueqi Duan.
\newblock {Spatial-MLLM: Boosting MLLM Capabilities in Visual-based Spatial
  Intelligence}.
\newblock In \emph{NeurIPS}, pages 13569--13597, 2025.

\bibitem[Wu et~al.(2026)Wu, Wu, Guan, Chen, Lu, Ye, Gao, and
  Chen]{spatiolm2026}
Jing Wu, Jianhua Wu, Jiayi Guan, Jiahong Chen, Jinghui Lu, Hangjun Ye, Bingzhao
  Gao, and Long Chen.
\newblock {SpatioLM: Towards General Physical Spatial Intelligence in
  Vision-Language Models}.
\newblock In \emph{ICML}, pages 137085--137111, 2026.

\bibitem[Xie et~al.(2026)Xie, Sima, Li, Sun, Wu, Hao, and Li]{flare2026}
Chengen Xie, Chonghao Sima, Tianyu Li, Bin Sun, Junjie Wu, Zhihui Hao, and
  Hongyang Li.
\newblock {FLARE: Learning Future-Aware Latent Representations from
  Vision-Language Models for Autonomous Driving}.
\newblock \emph{arXiv preprint arXiv:2601.05611}, 2026.

\bibitem[Xu et~al.(2026)Xu, Lin, Jeon, Feng, Zou, Sun, Gorman, Tolstaya, Tang,
  White, Sapp, Tan, Hwang, and Anguelov]{xu2026wode2e}
Runsheng Xu, Hubert Lin, Wonseok Jeon, Hao Feng, Yuliang Zou, Liting Sun, John
  Gorman, Kate Tolstaya, Sarah Tang, Brandyn White, Ben Sapp, Mingxing Tan,
  Jyh-Jing Hwang, and Dragomir Anguelov.
\newblock {WOD-E2E: Waymo Open Dataset for End-to-End Driving in Challenging
  Long-tail Scenarios}.
\newblock In \emph{CVPR}, 2026.

\bibitem[Yang et~al.(2025)Yang, Yang, Gupta, Han, Fei-Fei, and
  Xie]{yang2025vsibench}
Jihan Yang, Shusheng Yang, Anjali~W. Gupta, Rilyn Han, Li Fei-Fei, and Saining
  Xie.
\newblock {Thinking in Space: How Multimodal Large Language Models See,
  Remember, and Recall Spaces}.
\newblock In \emph{CVPR}, pages 10632--10643, 2025.

\bibitem[Yao et~al.(2026{\natexlab{a}})Yao, Kurra, Lampo, Cheng, Guo, and
  Yaman]{vlga2026}
Jin Yao, Dhruva~Dixith Kurra, Tom Lampo, Zezhou Cheng, Danhua Guo, and Burhan
  Yaman.
\newblock {VLGA: Vision-Language-Geometry-Action Models for Autonomous
  Driving}.
\newblock \emph{arXiv preprint arXiv:2606.12396}, 2026{\natexlab{a}}.

\bibitem[Yao et~al.(2026{\natexlab{b}})Yao, Li, Lan, Wang, Sun, Alvarez, and
  Wu]{drivesuprim2025}
Wenhao Yao, Zhenxin Li, Shiyi Lan, Zi Wang, Xinglong Sun, Jose~M. Alvarez, and
  Zuxuan Wu.
\newblock {DriveSuprim: Towards Precise Trajectory Selection for End-to-End
  Planning}.
\newblock In \emph{AAAI}, pages 11910--11918, 2026{\natexlab{b}}.

\bibitem[Yoon et~al.(2025)Yoon, Jung, Kim, Choi, Shin, Lim, An, Kim, Han, Kim,
  Eom, Hong, and Kim]{viral2025}
Heeji Yoon, Jaewoo Jung, Junwan Kim, Hyungyu Choi, Heeseong Shin, Sangbeom Lim,
  Honggyu An, Chaehyun Kim, Jisang Han, Donghyun Kim, Chanho Eom, Sunghwan
  Hong, and Seungryong Kim.
\newblock {Visual Representation Alignment for Multimodal Large Language
  Models}.
\newblock \emph{arXiv preprint arXiv:2509.07979}, 2025.

\bibitem[Yu et~al.(2026)Yu, Qu, Wang, Zhu, and Ke]{depthvlm2026}
Hanxun Yu, Xuan Qu, Yuxin Wang, Jianke Zhu, and Lei Ke.
\newblock {Unlocking Dense Metric Depth Estimation in VLMs}.
\newblock \emph{arXiv preprint arXiv:2605.15876}, 2026.

\bibitem[Yuan et~al.(2024)Yuan, Zhang, Sun, Sun, Huang, Lee, Li, Han, Wong,
  Tee, and Ang~Jr]{drama2024}
Chengran Yuan, Zhanqi Zhang, Jiawei Sun, Shuo Sun, Zefan Huang, Christina
  Dao~Wen Lee, Dongen Li, Yuhang Han, Anthony Wong, Keng~Peng Tee, and
  Marcelo~H. Ang~Jr.
\newblock {DRAMA: An Efficient End-to-end Motion Planner for Autonomous Driving
  with Mamba}.
\newblock In \emph{ISRR}, 2024.

\bibitem[Zeng et~al.(2025)Zeng, Chang, Xie, Liu, Bai, Pan, Xu, and
  Wei]{fsdrive2025}
Shuang Zeng, Xinyuan Chang, Mengwei Xie, Xinran Liu, Yifan Bai, Zheng Pan, Mu
  Xu, and Xing Wei.
\newblock {FutureSightDrive: Thinking Visually with Spatio-Temporal CoT for
  Autonomous Driving}.
\newblock In \emph{NeurIPS}, pages 67299--67318, 2025.

\bibitem[Zhang et~al.(2026{\natexlab{a}})Zhang, Le~Moing, Koppula, Rocco,
  Momeni, Xie, Sun, Sukthankar, Barral, Hadsell, Ghahramani, Zisserman, Zhang,
  and Sajjadi]{zhang2026d4rt}
Chuhan Zhang, Guillaume Le~Moing, Skanda Koppula, Ignacio Rocco, Liliane
  Momeni, Junyu Xie, Shuyang Sun, Rahul Sukthankar, Jo{\"e}lle~K. Barral, Raia
  Hadsell, Zoubin Ghahramani, Andrew Zisserman, Junlin Zhang, and Mehdi S.~M.
  Sajjadi.
\newblock {Efficiently Reconstructing Dynamic Scenes One D4RT at a Time}.
\newblock In \emph{CVPR}, pages 7382--7392, 2026{\natexlab{a}}.

\bibitem[Zhang et~al.(2026{\natexlab{b}})Zhang, Wang, Gao, Wu, Cao, Han,
  Ivanovic, Liu, Pavone, Han, Zhou, and Xie]{zhang2026fastddrive}
Kewei Zhang, Jin Wang, Sensen Gao, Chengyue Wu, Yulong Cao, Songyang Han, Boris
  Ivanovic, Langechuan Liu, Marco Pavone, Song Han, Daquan Zhou, and Enze Xie.
\newblock {Fast-dDrive: Efficient Block-Diffusion VLM for Autonomous Driving}.
\newblock \emph{arXiv preprint arXiv:2605.23163}, 2026{\natexlab{b}}.

\bibitem[Zhang et~al.(2026{\natexlab{c}})Zhang, Chen, Gao, Wang, Ge, Hu, Shi,
  and Zhang]{onedrive2026}
Yiwei Zhang, Xuesong Chen, Jin Gao, Hanshi Wang, Fudong Ge, Weiming Hu,
  Shaoshuai Shi, and Zhipeng Zhang.
\newblock {OneDrive: Unified Multi-Paradigm Driving with Vision-Language-Action
  Models}.
\newblock \emph{arXiv preprint arXiv:2604.17915}, 2026{\natexlab{c}}.

\bibitem[Zheng et~al.(2026)Zheng, Huang, Sun, Li, and Zhao]{zheng2026drivema}
Weicheng Zheng, Yixin Huang, Qiao Sun, Derun Li, and Hang Zhao.
\newblock {DriveMA: Driving Vision-Language-Action Models with verifiable
  Meta-Actions}.
\newblock In \emph{CoRL}, 2026.

\bibitem[Zhou et~al.(2026)Zhou, Zhao, Yang, Li, Zhong, Bai, Chu, Chen, Li,
  Tang, et~al.]{qwendrive2026}
Xin Zhou, Zongchuang Zhao, Zhibo Yang, Mingsheng Li, Humen Zhong, Shuai Bai, Du
  Chu, Ruizhe Chen, Zhaohai Li, Jun Tang, et~al.
\newblock {Qwen-Drive-1.0: An Initial Step towards a Vision-Language Foundation
  Model for Autonomous Driving}.
\newblock \emph{arXiv preprint arXiv:2609.00111}, 2026.

\bibitem[Zhou et~al.(2025)Zhou, Cai, Zhao, Zhang, Huang, Zhou, and
  Ma]{zhou2025autovla}
Zewei Zhou, Tianhui Cai, Seth~Z. Zhao, Yun Zhang, Zhiyu Huang, Bolei Zhou, and
  Jiaqi Ma.
\newblock {AutoVLA: A Vision-Language-Action Model for End-to-End Autonomous
  Driving with Adaptive Reasoning and Reinforcement Fine-Tuning}.
\newblock In \emph{NeurIPS}, pages 27920--27956, 2025.

\bibitem[Zhuo et~al.(2026)Zhuo, Zheng, Zuo, Yan, Hou, Zhou, and
  Lu]{drivetok2026}
Dong Zhuo, Wenzhao Zheng, Sicheng Zuo, Siming Yan, Lu Hou, Jie Zhou, and Jiwen
  Lu.
\newblock {DriveTok: 3D Driving Scene Tokenization for Unified Multi-View
  Reconstruction and Understanding}.
\newblock \emph{arXiv preprint arXiv:2603.19219}, 2026.

\bibitem[Zuo et~al.(2026{\natexlab{a}})Zuo, Xie, Zheng, Xu, Li, Jiang, Chen,
  Yang, and Lu]{dvgt2025}
Sicheng Zuo, Zixun Xie, Wenzhao Zheng, Shaoqing Xu, Fang Li, Shengyin Jiang,
  Long Chen, Zhi-Xin Yang, and Jiwen Lu.
\newblock {DVGT: Driving Visual Geometry Transformer}.
\newblock In \emph{CVPR}, pages 14658--14668, 2026{\natexlab{a}}.

\bibitem[Zuo et~al.(2026{\natexlab{b}})Zuo, Xie, Zheng, Xu, Li, Li, Chen, Yang,
  and Lu]{dvgt2v2026}
Sicheng Zuo, Zixun Xie, Wenzhao Zheng, Shaoqing Xu, Fang Li, Hanbing Li, Long
  Chen, Zhi-Xin Yang, and Jiwen Lu.
\newblock {DVGT-2: Vision-Geometry-Action Model for Autonomous Driving at
  Scale}.
\newblock \emph{arXiv preprint arXiv:2604.00813}, 2026{\natexlab{b}}.

\end{thebibliography}
}

\clearpage
\appendix
\setcounter{dbltopnumber}{9}
\maketitlesupplementary
\paragraph{Overview.} This supplementary material gives the implementation details of \method (\cref{sec:supp:implementation}) and further results (\cref{sec:supp:results}). Beyond the main paper, it evaluates \method on two more planning benchmarks, NAVSIM and WOD-E2E (\cref{sec:supp:planning}), where it writes the trajectory as text, without a planning head or reinforcement learning. On NAVSIM, the PDMS rises from 87.0 for Qwen3-VL-SFT to 88.3 (\cref{tab:navsim}), and the EPDMS of 88.7 is above every prior method (\cref{tab:navsim-v2}). On the harder navhard split, \method scores 5.6 points above the strongest prior method (\cref{tab:navhard}). On the test split of WOD-E2E, its RFS of 7.84 is within 0.07 of the best VLM without reinforcement learning, and above the fine-tuned Qwen3-VL-SFT on all 11 scenario types (\cref{tab:wod-test-sft}). On nuScenes without ego status, it has the lowest L2 among the VLMs and half the collision rate of the second-best VLM (\cref{tab:supp:noego}). It further ablates PHI-S, the adapter placement, the aligned layer and the model size (\cref{sec:supp:ablations}), and shows that the patch tokens decode sharper depth, normals and flow than dedicated teacher tokens (\cref{fig:supp:teacher-tokens-depth,fig:supp:teacher-tokens-dino,fig:supp:teacher-tokens-normal,fig:supp:teacher-tokens-flow}).

\addtocontents{toc}{\protect\setcounter{tocdepth}{2}}
\begingroup
\makeatletter\renewcommand*\l@subsection{\@dottedtocline{2}{1.5em}{2.45em}}\def\numberline#1\hskip -1em.~{\hb@xt@\@tempdima{#1.\hfil}}\@starttoc{toc}\makeatother
\endgroup
\section{Implementation Details}
\label{sec:supplementary}
\label{sec:supp:implementation}
\subsection{Data, Model and Training}
\label{sec:supp:setup}
\label{sec:supp:training}

\begin{table*}[t]
\centering
\caption{\textbf{Settings of \method.} The 2B variant uses the same settings.}
\label{tab:supp:settings}
\footnotesize
\setlength{\tabcolsep}{4pt}
\renewcommand{\arraystretch}{1.12}
\newcommand{\sched}[5]{\begin{tabular}[t]{@{}p{0.9cm}p{1.6cm}p{1.2cm}p{1.0cm}p{8.2cm}@{}}#1&#2&#3&#4&#5\end{tabular}}
\begin{tabular}{@{}>{\raggedright\arraybackslash}p{0.15\textwidth}>{\raggedright\arraybackslash}p{0.81\textwidth}@{}}
\toprule
\multicolumn{2}{@{}l}{\emph{Model}} \\
Base model & Qwen3-VL-4B-Instruct~\cite{qwen2025qwen3vl}, 4.4\,B parameters, language model width 2,560 (2,048 at 2B) \\
Input & Six cameras at $896\times512$, each a clip of two keyframes 0.5\,s apart, $16\times28$ patch tokens \\
Adapters & LoRA~\cite{hu2022lora}, rank 16, scale 32, on the attention and feed-forward projections of the language model and the blocks and mergers of the vision encoder \\
Heads & Feature heads as two-layer MLPs of the language model's width, scale heads as two-layer MLPs with 256 hidden units (\cref{sec:supp:scale}) \\
Trained parameters & 70.5\,M at 4B, 40.3\,M in the adapters, 28.9\,M in the feature heads and 1.3\,M in the scale heads \\
\midrule
\multicolumn{2}{@{}l}{\emph{Teachers}} \\
Geometry & DepthAnythingv3~\cite{lin2025depthanything3}, metric, ViT-L~\cite{vit}, with its DPT head~\cite{ranftl2021dpt} as the frozen depth decoder \\
Semantics & DINOv3~\cite{simeoni2025dinov3}, ViT-B/16 \\
Flow & V-DPM~\cite{sucar2026vdpm} on the frames from the previous to the current keyframe, current frame first, with its point head as the frozen flow decoder \\
Feature grid & $32\times56$ per view, $2\times2$ teacher tokens per patch token, cached as PCA codes (\cref{sec:supp:caching}) \\
\midrule
\multicolumn{2}{@{}l}{\emph{Training}} \\
 & \sched{\textit{Epochs}}{\textit{Learning rate}}{\textit{Warm-up}}{\textit{Decay}}{\textit{Trained, notes}} \\
Stage one & \sched{2}{$10^{-3}$}{200}{--}{Heads with the VLM frozen, all loss weights 1} \\
Stage two & \sched{6}{$2\times10^{-4}$}{500}{cosine}{Adapters and heads, with the loss weights below} \\
Benchmark fine-tuning & \sched{2}{$5\times10^{-5}$}{500}{cosine}{One task, 7,033 updates, fresh optimizer. NAVSIM (25,822 updates on navtrain) and WOD-E2E (20,878 updates on its training split) at a peak learning rate of $2\times10^{-4}$} \\
Optimizer & AdamW, weight decay $10^{-4}$, 8 frames per step, bf16 \\
Compute & 8 NVIDIA RTX PRO 6000 Blackwell GPUs, one frame each \\
\midrule
\multicolumn{2}{@{}l}{\emph{Loss weights in stage two}} \\
 & \begin{tabular}[t]{@{}*{11}{c}@{}}
\multicolumn{7}{c}{} & \multicolumn{4}{c}{$\mathcal{L}_{\mathrm{CE}}$} \\
\cmidrule(lr){8-11}
$\lambda^{\mathrm{geo}}_{\mathrm{feat}}$ & $\lambda^{\mathrm{sem}}_{\mathrm{feat}}$ & $\lambda^{\mathrm{now}}_{\mathrm{feat}}$ & $\lambda^{\Delta}_{\mathrm{feat}}$ & $\lambda_{\mathrm{depth}}$ & $\lambda_{\mathrm{flow}}$ & Flow scale & Trajectory & Driving VQA & General VQA & Perception \\
1 & 2 & 1 & 0.3 & 1 & 0.35 & 0.5 & 3.5 & 0.75 & 1 & 1 \\
\end{tabular} \\
Perception questions & \begin{tabular}[t]{@{}*{7}{c}@{}}
Depth & Normal & Motion & Similarity & Position & Distance & Closer point \\
1 & 0.8 & 0.8 & 0.8 & 0.4 & 0.4 & 0.3 \\
\end{tabular} \\
 & $\lambda_{\mathrm{depth}}$ weights each of the three terms of~\cref{eq:depth}, and the flow scale term is that of~\cref{sec:supp:scale} \\
\midrule
\multicolumn{2}{@{}l}{\emph{Data}} \\
Frames & nuScenes~\cite{nuscenes2020} training split, 28,130 keyframes in 700 scenes, with the keyframe's LiDAR sweep. Evaluation splits as in~\cref{sec:supp:metrics} \\
Driving VQA & \begin{tabular}[t]{@{}lrcc@{}}
\textit{Dataset} & \textit{Questions} & \textit{Sampling weight} & \textit{Loss weight} \\
SURDS~\cite{surds2025} & 41,080 & 1 & 0.25 \\
NuScenes-QA~\cite{qian2024nuscenesqa} & 376,604 & 0.5 & 0.125 \\
NuInstruct~\cite{nuinstruct2024} & 61,449 & 1 & 0.25 \\
OmniDrive~\cite{wang2024omnidrive} & 430,277 & 1 & 0.25 \\
DriveLM~\cite{drivelm2024} & 278,498 & 0.5 & 0.125 \\
\end{tabular} \\
 & About five conversations per frame \\
General VQA & 57,497 single-image conversations from 24 FineVision~\cite{finevision2025} subsets, one on every fourth frame \\
Planning & \begin{tabular}[t]{@{}lll@{}}
\textit{Dataset} & \textit{Training frames} & \textit{Target} \\
nuScenes~\cite{nuscenes2020} & 23,423 keyframes with a 3\,s future & Six positions over 3\,s \\
NAVSIM~\cite{navsim2024} & 103,288 navtrain scenes & Eight positions over 4\,s \\
WOD-E2E~\cite{xu2026wode2e} & 83,508 training frames & Twenty positions over 5\,s \\
\end{tabular} \\
\midrule
\multicolumn{2}{@{}l}{\emph{Benchmark fine-tuning from stage two}} \\
 & \begin{tabular}[t]{@{}ll>{\raggedright\arraybackslash}p{6.0cm}l@{}}
\textit{Benchmark} & \textit{Fine-tuned on} & \textit{Evaluation input} & \textit{Results} \\
SURDS & SURDS questions & The question's single image & \cref{tab:surds} \\
NuInstruct & NuInstruct questions & Six cameras at two frames & \cref{tab:nuinstruct} \\
nuScenes planning & Distillation losses & Six cameras at two frames, ego state, command & \cref{tab:planning} \\
NAVSIM & navtrain & Three front cameras at two frames, ego state, three past positions, command & \cref{tab:navsim,tab:navsim-v2,tab:navhard} \\
WOD-E2E & Its training split & Six cameras at two frames, ego state, past positions, route command & \cref{tab:wod-test-sft} \\
\end{tabular} \\
 & Depth (\cref{tab:depth}), the ablations (\cref{tab:ablations-main}) and general VQA (\cref{sec:exp:general}) are evaluated at stage two \\
\bottomrule
\end{tabular}
\end{table*}
\paragraph{Data.} \method is trained on the nuScenes training split~\cite{nuscenes2020}, 28,130 keyframes in 700 scenes, with six cameras at two keyframes each. The keyframe's LiDAR sweep provides the anchors and held-out points of the refinement (\cref{sec:supp:targets}) and the reference for the metric scale (\cref{sec:supp:losses}), and the box annotations are used to evaluate flow. The planning prompt gives the ego velocity, acceleration, yaw rate and steering angle from the CAN bus and one of three navigation commands (turn right, turn left, go straight). The targets are the logged positions, six waypoints in meters, one every 0.5\,s. The driving VQA are the questions of SURDS~\cite{surds2025}, NuScenes-QA~\cite{qian2024nuscenesqa}, NuInstruct~\cite{nuinstruct2024}, OmniDrive~\cite{wang2024omnidrive} and DriveLM~\cite{drivelm2024} on the nuScenes training keyframes, and the general VQA come from FineVision~\cite{finevision2025}. The perception questions are answered from the teachers' targets and need no labels. \Cref{tab:supp:settings} lists the sizes and sampling weights. The benchmark fine-tuning trains on the SURDS and NuInstruct questions on nuScenes training keyframes and on the training splits of NAVSIM~\cite{navsim2024} and WOD-E2E~\cite{xu2026wode2e}. Each benchmark is evaluated on its own split (\cref{sec:supp:metrics}), the nuScenes validation split for planning and SURDS, the nuScenes test split for DepthVLM-Bench, and the test splits of NuInstruct, NAVSIM and WOD-E2E.

\paragraph{Model.} \Cref{tab:supp:settings} lists the settings of \method, built on Qwen3-VL-4B-Instruct~\cite{qwen2025qwen3vl}. Its 2B variant uses the same settings. The geometry, semantic and flow teachers are DepthAnythingv3~\cite{lin2025depthanything3}, DINOv3~\cite{simeoni2025dinov3} and V-DPM~\cite{sucar2026vdpm}. Each camera's two keyframes enter the video path as one clip, and the teacher features are cached on a $32\times56$ grid, twice as fine as the $16\times28$ grid of patch tokens per camera. \method answers in text, including the trajectory. Its feature heads also map the last-layer patch-token states to the teachers' features, from which the frozen teacher heads decode depth and flow at metric scale (\cref{sec:supp:losses}). The model does not need these dense paths at inference, as it answers the perception questions, the benchmarks and the planning in text, and with the adapters merged it has no more parameters than the base model. The dense readouts add 95\,M parameters, including the frozen decoders.

\paragraph{Training.} Training follows the two stages of~\cref{sec:method:training}. Stage one trains the heads with the VLM frozen for two epochs at a learning rate of $10^{-3}$ with 200 warm-up steps. Stage two trains the adapters and heads for six epochs at a peak learning rate of $2\times10^{-4}$, with 500 warm-up steps and cosine decay. Both stages use AdamW with a weight decay of $10^{-4}$, eight frames per step and bf16, on eight NVIDIA RTX PRO 6000 Blackwell GPUs with one frame each. \Cref{tab:supp:settings} lists the loss weights, and~\cref{sec:supp:losses} details the metric scale, the flow loss and the perception questions.

\paragraph{Benchmark fine-tuning.} For the comparisons with published methods, the stage-two checkpoints are trained for two epochs on each task (\cref{sec:supp:protocol}). \Cref{tab:supp:settings} lists the fine-tuned models with their evaluation input and the tables that report them.

\subsection{Benchmarks and Metrics}
\label{sec:supp:metrics}

The benchmarks below test metric depth, spatial and driving VQA, and planning, the abilities that the distilled perception should support. The general VQA benchmarks measure how much of the base model's general ability remains after training on driving data.

\medskip
\noindent\textit{Depth.} DepthVLM-Bench~\cite{depthvlm2026} evaluates metric depth at given pixels. Its nuScenes split holds 10 LiDAR points in each of 1,000 images from the nuScenes test split. We report $\delta_1$, the fraction of points whose predicted depth $\hat{d}$ satisfies $\max(\hat{d}/d,\, d/\hat{d}) < 1.25$ for the LiDAR depth $d$, and the absolute relative error AbsRel, the mean of $|\hat{d}-d|/d$, with the scale predicted by each model. Results are in~\cref{tab:depth,tab:supp:complete-depth}.

\medskip
\noindent\textit{Spatial VQA.} SURDS~\cite{surds2025} evaluates spatial understanding with questions about one camera image of a nuScenes keyframe, where the distilled geometry should help most. Its six tasks are an object's facing direction (yaw), its pixel position, its depth range, and which of two objects is closer, further left or right, or further in front. We use the official scorer and report each task's score and their mean. On the depth task the correct range is always the widest option, which is a shortcut methods can learn to exploit. We therefore also report the mean without it. Results are in~\cref{tab:surds,tab:supp:complete-surds}.

\medskip
\noindent\textit{Driving VQA.} NuInstruct~\cite{nuinstruct2024} evaluates driving understanding on multi-view clips of nuScenes, covering perception (distances, speeds, counts, the closest object and object status), prediction (the motion of the ego vehicle and of other objects), risk (objects approaching, crossing, changing lanes or oncoming) and reasoning (the next ego action and why). It tests whether the distilled geometry and motion reach the language answers. We use the scorer of LECDrive~\cite{lecdrive2026}, with the mean absolute error (MAE) for numeric answers, accuracy for categorical ones, the mean average precision (mAP) of the boxes named in risk answers and BLEU-4~\cite{papineni2002bleu} for reasoning. The Avg$^\ast$ of VGGDrive~\cite{wang2026vggdrive} summarizes them as
\begin{equation}
\text{Avg}^\ast = \max\Big(\frac{\text{Acc}+\text{mAP}+\text{BLEU-4}-\text{MAE}}{4},\, 0\Big).
\label{eq:supp:avg}
\end{equation}
Results are in~\cref{tab:nuinstruct,tab:supp:complete-nuinstruct}.

\medskip
\noindent\textit{General VQA.} Fine-tuning on driving data can erode the general ability of the base model, so we measure it with VLMEvalKit~\cite{vlmevalkit} on seven public benchmarks, MMBench~\cite{liu2024mmbench}, MMStar~\cite{chen2024mmstar}, RealWorldQA, AI2D~\cite{kembhavi2016ai2d}, SEED-Bench~\cite{li2023seedbench}, POPE~\cite{li2023pope} and HallusionBench~\cite{guan2024hallusionbench}. Each uses its default metric with exact matching, and we report the mean change from Qwen3-VL-4B-Instruct. Results are in~\cref{tab:supp:complete-general}.

\medskip
\noindent\textit{Planning on nuScenes.} Open-loop planning on nuScenes is the planning benchmark that most driving VLMs report. We follow the protocol and scorer of OmniDrive~\cite{wang2024omnidrive,li2024bevplanner} on the 5,119 validation keyframes with a full 3\,s future. L2 is the distance between the planned and the recorded positions, averaged over the steps up to each horizon, and the collision rate is the percentage of frames in which the planned ego box overlaps an annotated object box up to that horizon. Since open-loop L2 depends largely on the ego status in the prompt~\cite{li2024bevplanner}, we also evaluate without it. Results are in~\cref{tab:planning,tab:supp:noego}.

\medskip
\noindent\textit{NAVSIM.} NAVSIM~\cite{navsim2024} simulates the planned trajectory for 4\,s among non-reactive agents in recorded scenes. Its PDM score multiplies the no-collision (NC) and drivable-area (DAC) terms with a weighted mean of time to collision (TTC), comfort (C) and ego progress (EP),
\begin{equation}
\text{PDMS}=\text{NC}\cdot\text{DAC}\cdot\frac{5\,\text{TTC}+2\,\text{C}+5\,\text{EP}}{12},
\label{eq:supp:pdms}
\end{equation}
averaged over the 12,146 navtest scenes. NAVSIM v2~\cite{cao2025pseudosim} extends it to EPDMS with driving-direction (DDC) and traffic-light (TLC) penalties and lane-keeping (LK), history-comfort (HC) and extended-comfort (EC) terms,
\begin{equation}
\begin{split}
&\text{EPDMS}=\text{NC}\cdot\text{DAC}\cdot\text{DDC}\cdot\text{TLC}\\
&\quad\cdot\frac{5\,\text{EP}+5\,\text{TTC}+2\,\text{LK}+2\,\text{HC}+2\,\text{EC}}{16},
\end{split}
\label{eq:supp:epdms}
\end{equation}
in which a term is not counted against the planner when the recorded human trajectory also violates it~\cite{navsimfix2025}. We use the official scorer. Its navhard split scores 450 difficult scenes in two stages, first on the recorded frames and then on 5,462 views rendered around perturbed ego positions, and multiplies the first score with a distance-weighted mean of the second. Results are in~\cref{tab:navsim,tab:navsim-v2,tab:navhard}.

\medskip
\noindent\textit{WOD-E2E.} WOD-E2E~\cite{xu2026wode2e} contains 4,021 driving segments of 20\,s from rare long-tail scenarios, split into 2,037 for training, 479 for validation and 1,505 for testing, each tagged with one of 11 scenario types. Each segment is evaluated at one frame, for which human raters scored three trajectories from 0 to 10. Its rater feedback score (RFS) compares a plan with the three rated trajectories at 3 and 5\,s. A plan inside the trust region around a rated trajectory receives that trajectory's score, and a plan outside it a score that decays exponentially with the distance. It takes the best of the three, averages over the two horizons and floors the result at 4. RFS is averaged per scenario type and then over the types, and the test split is scored by the official server. We also report the ADE at 3 and 5\,s. Results are in~\cref{tab:wod-test-sft}.

\medskip
\noindent\textit{Diagnostics.} Flow is scored by its end-point error, the mean distance between the predicted and the reference 3D displacements, against the flow teacher and against box tracks (\cref{sec:supp:flow}). The perception questions are scored by their agreement with the teachers' targets on all 6,019 nuScenes validation keyframes (\cref{tab:supp:complete-perception}).

\subsection{Teacher Targets}
\label{sec:supp:targets}

\paragraph{Caching.}
\label{sec:supp:caching}
Running the three teachers on all six cameras in every training step would add their forward passes to each of the six epochs, so we compute their targets once before training. This also lets the refinement and refit run once per view. The full features are too large to store for every keyframe, however, so we cache their projections onto the leading principal components, which we call PCA codes, similar to~\cite{gasp2025,wang2024distillnerf}. The student feature heads of~\cref{sec:method:alignment} align to these codes, and every decode in~\cref{sec:method} passes through the PCA reconstruction below before the frozen head. For teacher $k$, let $\mathbf{f}^k_{v,i}\in\mathbb{R}^{D_k}$ be the feature of teacher token $i$ of camera $v$, the $i$-th row of $\mathbf{F}^k_v$. We fit the mean $\boldsymbol{\mu}_k$ and the top $d_k$ principal directions $\mathbf{P}_k\in\mathbb{R}^{D_k\times d_k}$ of these features on a set of training keyframes, store the code
\begin{equation}
\mathbf{c}^k_{v,i} = \mathbf{P}_k^{\top}(\mathbf{f}^k_{v,i}-\boldsymbol{\mu}_k)\in\mathbb{R}^{d_k},
\end{equation}
and decode with $\mathbf{f}^k_{v,i}\approx\mathbf{P}_k\mathbf{c}^k_{v,i}+\boldsymbol{\mu}_k$. Subtracting the mean keeps the leading components for what differs between teacher tokens, and the cosine term of the feature loss then compares those differences rather than the shared offset.

\medskip
\noindent\textit{Per teacher.} The geometry teacher's features are its four backbone layers feeding its DPT head, 1,024-d each. They are concatenated, producing a 4,096-d feature vector. From these, our PCA codes keep 256 components. On the test points of~\cref{tab:depth}, the teacher's $\delta_1$ is 0.797 from the codes against 0.802 from the full features (\cref{tab:supp:complete-depth}). The semantic teacher's 768-d last-layer tokens keep 256 components. The codes keep a cosine of 0.970 per patch to the raw features, and the similarity targets of the perception questions computed from them differ from those of the raw features by 0.015 on average, close to the 0.01 rounding of the answers. The flow teacher's four decoder features, 2,048-d each, are reduced separately, to 256 components for the current features $\mathbf{F}^{\mathrm{now}}_v$ and to 128 for their change to the previous keyframe $\mathbf{F}^{\Delta}_v$. Flow decoded from these codes is as accurate as flow decoded from the full features (\cref{tab:supp:complete-flow}).

\medskip
\noindent\textit{Balancing.} We balance each code group with PHI-S~\cite{ranzinger2024phis}, which gives all its channels the same variance, and undo it before any frozen decoder.

\begin{figure*}[t]
\centering
\includegraphics[width=\textwidth]{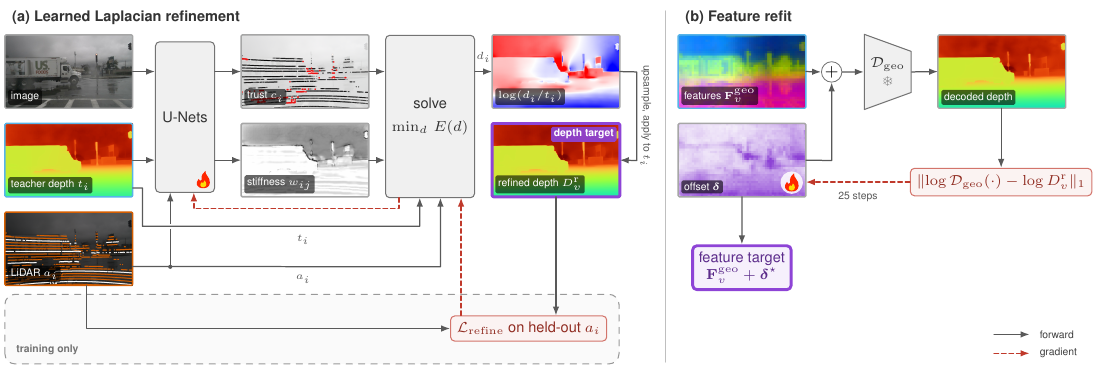}
\caption{\textbf{Refining the geometry teacher.} (a) Learned Laplacian refinement (\cref{eq:laplacian}). Two U-Nets read the image, the teacher's depth $t_i$ and the LiDAR returns $a_i$, and predict the trust $c_i$ of each return and the stiffness $w_{ij}$ of each link. One solve gives the refined depth $d_i$, and its correction $\log(d_i/t_i)$, upsampled and applied to the teacher's full-resolution depth, gives $D^{\mathrm{r}}_v$. (b) Feature refit (\cref{eq:refit}). An offset $\boldsymbol{\delta}$ on the teacher's features is optimized so that the frozen depth head $\mathcal{D}_{\mathrm{geo}}$ decodes the refined depth $D^{\mathrm{r}}_v$, and the refitted features become the feature target. The two outputs in purple, $D^{\mathrm{r}}_v$ and $\mathbf{F}^{\mathrm{geo}}_v+\boldsymbol{\delta}^{\star}$, are the targets of~\cref{eq:depth} and of the feature distillation.}
\label{fig:supp:refinement}
\end{figure*}

\paragraph{Learned Laplacian refinement.}
\label{sec:supp:correction}
\Cref{fig:supp:refinement}a shows the refinement on one training view. For efficiency,~\cref{eq:laplacian} is solved on cells of $4\times4$ pixels rather than on single pixels. The teacher depth, scaled to meters by the median LiDAR ratio of the view (\cref{sec:method:targets}), is averaged over each cell, each cell keeps the ray through its center, and a cell's LiDAR depth is that of the returns falling in it. This gives about 29k unknowns per view at $896\times512$. Links join each cell to its four neighbors. The stiffness $w_{ij}$ of a link is the product of the learned multiplier of the weight networks and a fixed factor $\exp(-|\log t_i - \log t_j|/0.04)$, which weakens links where the teacher's depth jumps between the two cells, as at object boundaries. The anchor weight is $\lambda=0.3$. We solve for $d$ in~\cref{eq:laplacian} with preconditioned conjugate gradient, similar to~\cite{barron2016bilateral}, starting from the teacher's depth $t_i$. After 1,600 iterations, about 45\,ms per view, the refined depth of every cell differs by less than 0.1\,\% from that of a 16 times longer run.

\medskip
\noindent\textit{Weight networks.} The weight networks are U-Nets of 1.2\,M parameters each, with 32, 64, 128 and 128 channels, GroupNorm and GELU. Per cell they read the mean color, the teacher's log depth, the mean log ratio of LiDAR to teacher depth and the number of returns, which tells the networks how much LiDAR evidence a cell has. They output the trust of each cell and the stiffness of its links. One network weighs every held-out return alike, so near returns dominate its loss, and one weighs them by depth, which favors accuracy at range. Each cell takes the output of the near network below 15\,m and of the far network above 26\,m, and between the two a combination whose weights are linear in log depth. Both are trained with AdamW for 1,500 steps on 400 training keyframes, with one LiDAR ring group in four held out from the energy, on the loss
\begin{equation}
\begin{gathered}
\mathcal{L}_{\mathrm{refine}} = \frac{\sum_{i\in\mathcal{H}} \gamma_i\, |\hat{d}_i - a_i|/a_i}{\sum_{i\in\mathcal{H}} \gamma_i} + 0.15\, C, \\
C = \frac{1}{|\mathcal{N}|}\sum_{(i,j)\in\mathcal{N}} \big|\theta_{ij}(d) - \theta_{ij}(t)\big|,
\end{gathered}
\label{eq:supp:weightloss}
\end{equation}
where $\mathcal{H}$ is the set of held-out returns, $\hat{d}_i$ the refined depth at return $i$, $\gamma_i = 1$ for the near network and $\gamma_i = a_i$ for the far network, $\theta_{ij}(\cdot) = \lVert \mathbf{n}_i(\cdot) - \mathbf{n}_j(\cdot) \rVert$ the turning between the surface normals of neighboring cells $i$ and $j$ in the refined depth $d$ or the teacher depth $t$, and $\mathcal{N}$ the pairs of neighboring cells. The term $C$ thus measures how much the refinement changes the teacher's curvature. The relative error $|\hat{d}_i-a_i|/a_i$ counts an error in proportion to the depth, as~\cref{eq:laplacian} does. As an L1 error, it also keeps the few wrong returns, such as those seen past an object's edge, from dominating the loss.

\medskip
\noindent\textit{Full resolution.} The per-cell log ratio of refined to teacher depth is upsampled bilinearly and applied to the full-resolution teacher depth. \Cref{tab:refinement} compares the refinement with DrivingDepth~\cite{drivingdepth2026} and other depth models on the nuScenes test split.

\paragraph{Relation to existing energies.} The energy of~\cref{eq:laplacian} has the form of edge-aware solvers such as the fast bilateral solver~\cite{barron2016bilateral}, and of the \emph{contemporaneous} FounRef~\cite{founref2026}, which refines a frozen foundation model's depth toward LiDAR at inference and is training-free. Our refinement differs in two ways. The stiffness and the trust are predicted by networks trained through the solve on held-out LiDAR, and the result serves as a distillation target rather than as an output. The stiffness resembles the learned affinities of~\cite{delutio2022graph,cheng2018cspn}. Compared with fixed weights, the learned ones place 58.4 instead of 54.2\,\% of the pixels within 0.2\,m and raise the edge alignment from 4.529 to 4.644 (\cref{tab:refinement}).

\paragraph{Refit.}
\label{sec:supp:refit}
The refit of~\cref{sec:method:targets} (\cref{fig:supp:refinement}b) optimizes an offset on the view's geometry codes with Adam at a learning rate of 0.01 for 25 steps. Without the refit, the feature loss would pull the student's features toward codes that decode to the teacher's raw depth, while the depth loss of~\cref{eq:depth} asks the same features to decode to the refined depth. Since the fit aims at the depth decoded from the teacher's uncompressed features, it also restores detail lost in caching them. In~\cref{tab:refinement}, the decoded depth of the refit reaches an edge alignment (ECR) of 4.879, above that of the PCA codes alone (4.835) and of the refined depth it fits (4.644).

\medskip
\noindent\textit{Refit assumptions.} Since the student learns the refitted codes, the refit should change only the depth they encode and keep the rest of what the teacher learned. Its loss constrains only the decoded depth, so we keep the change small, starting the offset at zero and stopping after 25 steps. This still keeps most of the refinement's gain, with an AbsRel of 9.45\,\% against 8.79\,\% for the refined depth and 15.91\,\% for the raw teacher (\cref{tab:refinement}). Only the geometry codes are refitted, as the semantic teacher has no decoder to fit against, and we leave the refinement of the flow targets to future work.

\medskip
\noindent\textit{Effect on the student.} The student shows whether the edit costs anything beyond depth. Against distilling the raw codes (\cref{tab:supp:complete-depth}, no teacher refinement), the edited codes raise the decoded depth $\delta_1$ from 0.803 to 0.852. They keep the driving VQA within 0.4 points and the L2 of planning at 0.33\,m, with a slightly lower collision rate (0.17 against 0.20\,\%) and general ability 0.9 points higher. The edit thus costs nothing measurable, and we claim only that it makes the geometry more accurate.

\subsection{Losses and Readouts}
\label{sec:supp:losses}

\paragraph{Metric scale of the decoded depth and flow.}
\label{sec:supp:scale}
The per-camera scale of~\cref{eq:decoded} is $s_v = \kappa f_v\, e^{\sigma(\bar{\mathbf{h}}_v)}$. DepthAnythingv3~\cite{lin2025depthanything3} converts its output to meters with the factor $f_v/300$, where $f_v$ is the focal length in pixels, so that cameras with different lenses share one scale. For our nuScenes views and cached codes, we re-calibrate the constant as $\kappa = \operatorname{median}_v\, s^{\star}_v / f_v$ over the training views, with $s^{\star}_v$ the LiDAR scale of~\cref{eq:depth}. The scale head $\sigma$, a two-layer MLP on the mean patch-token state $\bar{\mathbf{h}}_v$, starts from this calibration and predicts a correction in log space, which keeps the scale positive and weighs a relative error the same at every scale, matching ratio-based depth metrics such as $\delta_1$ and AbsRel. The decoded flow is made metric the same way, with a second head trained against the cached scale of the flow target (\cref{sec:method:flow}).

\paragraph{Flow loss.} The flow loss of~\cref{sec:method:flow} averages moving and static pixels separately. A pixel counts as moving when its target flow exceeds 0.2\,m plus one percent of its depth, because the flow teacher's error on static surfaces grows with distance and distant static pixels should not count as moving. The flow loss is an end-point error in meters, which is larger in magnitude than the log-depth terms. We therefore weight it with $\lambda_{\mathrm{flow}}=0.35$ against $\lambda_{\mathrm{depth}}=1$, so that the flow teacher does not dominate the gradient of the adapters.
\label{sec:supp:flowtarget}

\paragraph{Pixel-level perception questions.}
\label{sec:supp:perception}
\Cref{tab:supp:questions} lists the seven perception questions of~\cref{sec:method:language}, each with an example answer. Normals are given on the camera's axes while positions and motion on the ego vehicle's.

\medskip
\noindent\textit{Question types.} The geometry teacher provides the depth $D^{\star}_v$ at the pixel, the surface normal $\mathbf{n}(D^{\mathrm{r}}_v)$ there, and the position of the pixel's 3D point relative to the ego vehicle. The flow teacher provides the motion $\mathbf{U}^{\star}_v$ at the pixel as a velocity on the ego vehicle's axes, answered ``Static'' below the moving threshold (\cref{sec:supp:flowtarget}). The semantic teacher has no decoder, so its question concerns the cosine similarity of its balanced features at two pixels. Two further questions relate a pair of pixels through the geometry. One tests which of the two is closer to the ego vehicle in bird's-eye view, answered as approximately equal within 1.6\,m, and the other tests for the distance between their 3D points. The calibration is needed only to build the answers.

\medskip
\noindent\textit{Sampling.} In every training frame, each camera receives one question per type. A pixel is written as point\_2d $[x, y]$, the position of its center on a 0 to 1000 grid over the image, and is drawn at random among the pixels whose depth target lies within 80\,m. The depth, normal, position and motion questions evaluate one to six pixels at a time and are answered in the order asked. For motion, 65\,\% of the pixels are drawn from the moving pixels and the rest from the static ones. For similarity, the second pixel is drawn so that the cosine falls in one of the range groups 0.25, 0.5 and 0.75, which balances low and high answers. Values are rounded to one decimal and the similarity to two.

\medskip
\noindent\textit{Loss.} We average the cross-entropy of~\cref{eq:text} over the answer tokens of each quantity separately, so that the longer answers do not outweigh the shorter. $\mathcal{L}_{\mathrm{perc}}$ is the weighted sum of these averages, with weights of 1 for depth, 0.8 for normal, motion and similarity, 0.4 for position and distance, and 0.3 for the closer point. \Cref{tab:supp:complete-perception} shows \method's performance on these perception questions.

\begin{table*}[t]
\centering
\caption{\textbf{The pixel-level perception questions.} Seven questions spanning geometry, motion and semantics.}
\label{tab:supp:questions}
\footnotesize
\setlength{\tabcolsep}{3pt}
\begin{tabular}{@{}>{\raggedright\arraybackslash}p{0.10\textwidth}>{\raggedright\arraybackslash}p{0.06\textwidth}>{\raggedright\arraybackslash}p{0.80\textwidth}@{}}
\toprule
\multicolumn{3}{@{}l}{\emph{Geometry teacher}} \\
Depth & \textbf{Prompt} & What is the depth in CAM\_FRONT at point\_2d \textcolor{keyqry}{\textbf{[512, 640]}} and \textcolor{keyqry}{\textbf{[233, 571]}}? \\
 & \textbf{Answer} & \textcolor{keyqry}{14.2 m and 6.8 m.} \\
\addlinespace[2pt]
Surface normal & \textbf{Prompt} & What is the surface normal (right, down, forward) in CAM\_BACK at point\_2d \textcolor{keyqry}{\textbf{[498, 871]}}? \\
 & \textbf{Answer} & \textcolor{keyqry}{(0.0, $-$1.0, $-$0.1).} \\
\addlinespace[2pt]
Position & \textbf{Prompt} & Where is point\_2d \textcolor{keyqry}{\textbf{[571, 547]}} in CAM\_FRONT relative to the ego car (forward, left)? \\
 & \textbf{Answer} & \textcolor{keyqry}{(65.0, $-$5.8) m.} \\
\midrule
\multicolumn{3}{@{}l}{\emph{Geometry teacher, pairs of pixels}} \\
Closer point & \textbf{Prompt} & Which is closer to the ego car: point\_2d \textcolor{keyqry}{\textbf{[402, 615]}} in CAM\_FRONT or point\_2d \textcolor{keyqry}{\textbf{[660, 580]}} in CAM\_FRONT\_RIGHT? \\
 & \textbf{Answer} & \textcolor{keyqry}{The first.} \\
\addlinespace[2pt]
Distance & \textbf{Prompt} & What is the distance between point\_2d \textcolor{keyqry}{\textbf{[402, 615]}} in CAM\_FRONT and \textcolor{keyqry}{\textbf{[660, 580]}} in CAM\_FRONT\_RIGHT? \\
 & \textbf{Answer} & \textcolor{keyqry}{13.7 m.} \\
\midrule
\multicolumn{3}{@{}l}{\emph{Flow teacher}} \\
Motion & \textbf{Prompt} & What is the motion (forward, left) of point\_2d \textcolor{keyqry}{\textbf{[431, 602]}} and \textcolor{keyqry}{\textbf{[118, 655]}} in CAM\_FRONT\_LEFT? \\
 & \textbf{Answer} & \textcolor{keyqry}{Moving, (1.6, $-$0.8) m/s and Static.} \\
\midrule
\multicolumn{3}{@{}l}{\emph{Semantic teacher}} \\
Similarity & \textbf{Prompt} & What is the semantic similarity between point\_2d \textcolor{keyqry}{\textbf{[305, 688]}} in CAM\_FRONT and \textcolor{keyqry}{\textbf{[742, 701]}} in CAM\_BACK? \\
 & \textbf{Answer} & \textcolor{keyqry}{0.83.} \\
\bottomrule
\end{tabular}
\end{table*}

\subsection{Ablation Variants}
\label{sec:supp:ablation-variants}

\paragraph{Teacher token variant.} The teacher-token variant of~\cref{tab:ablations-main} is an ablation and not part of \method. Instead of distilling into the patch tokens, it adds 24 learned tokens per camera, eight per teacher (similar to~\cite{lecdrive2026}), with 0.06\,M parameters in total, and aligns their last-layer states to the teachers' features. It has its own stage one and otherwise follows the recipe of \method. The tokens are placed after each camera's patch tokens in the prompt, eight each for the semantic, flow and geometry teachers. A learned readout head arranges a teacher's eight last-layer states on a $2\times4$ grid with a linear layer, upsamples them with two pixel-shuffle stages and a bilinear resize to the $16\times28$ patch grid, and projects each cell with convolutions to four teacher features, which gives the teacher's $32\times56$ grid. These features enter the feature loss and the frozen decoders as in \method. \Cref{tab:ablations-main} and the complete tables of~\cref{sec:supp:results} report its results, and~\cref{sec:supp:teacher-tokens} compares its decoded depth, semantic features, normals and flow with those of \method.

\paragraph{Aligned layer.} \method aligns the last-layer states of the patch tokens. The readout heads and frozen decoders read the dense outputs from these states, so the distillation losses pass through every layer of the language model, including the patch-token states below the last layer that the text answers attend to. Prior work ablates this choice. 3DRS~\cite{huang2025threedrs} aligns the last layer and finds it better than earlier ones, and OmniSpace~\cite{omnispace2026} likewise distills at the output of the backbone. VIRAL~\cite{viral2025} and Spatial Forcing~\cite{spatialforcing2026} use intermediate layers, LECDrive~\cite{lecdrive2026} reads four layers from shallow to deep, and VGGDrive~\cite{wang2026vggdrive} injects its geometry features into every layer. We therefore ablate the choice with two variants, each trained from its own stage one with the recipe of \method. With layer 18, the feature, decoder and scale readouts read the 19th of the 36 language blocks, while the text supervision still comes from the last layer. With all layers, every block has its own feature readout and alignment. The feature losses of the 35 earlier layers are averaged and weighted like the feature loss of the final layer, and the depth, flow and scale losses stay on the final layer. Neither variant improves on aligning the last layer alone (\cref{sec:supp:layers}), which is the setting of \method.
\label{sec:supp:layer}

\section{Additional Results}
\label{sec:supp:results}
\label{sec:supp:complete}
This section reports further results for the models presented in~\cref{tab:ablations-main}, together with an ablation without PHI-S and, for depth, the model without teacher refinement, which the main paper discusses in its text. Unless a table states otherwise, the results in this section are from the stage-two 4B models of~\cref{tab:ablations-main}, with six cameras at two frames as input (the training conditions for our model). They therefore match~\cref{tab:ablations-main}. The main paper trains each variant once, as is common for ablations at this cost.%

\subsection{Depth}

\paragraph{DepthVLM-Bench.} \Cref{tab:supp:complete-depth} shows text and decoded depth for every model of~\cref{tab:ablations-main}, on the nuScenes test points~\cite{depthvlm2026}. DepthVLM trains on nuScenes and other datasets, predicting depth through a dedicated head. On these test points, however, the 4B \method expresses depth purely in text with no added parameters, outperforming the 8B DepthVLM (0.854 against 0.831).

\medskip
\noindent\textit{Text and decoded depth.} Text and decoded depth agree within 0.005 in $\delta_1$ for every model that has both, except for teacher tokens (0.843 against 0.819) and the model without perception questions, which does not state depth (0.106) although its tokens can produce it from the dense path (0.843). This motivates the perception question supervision path, allowing the model to express its depth in language.

\medskip
\noindent\textit{Input of the compared methods.} All rows see the six cameras at two frames, while the compared methods in~\cref{tab:depth} see the single image of each test point. The single-image rows of~\cref{tab:supp:complete-depth} therefore give \method only that image, placed in all six camera slots, so that the input keeps the format of training without adding information. On this input, \method reaches 0.853, nearly unchanged from 0.854, and the model without distillation reaches 0.829.

\medskip
\noindent\textit{Raw teacher.} The teacher row of~\cref{tab:depth} (0.802) is the metric DepthAnythingv3 model as released. It converts its output to meters with the focal length of each camera, so no scale is fitted to the test LiDAR. The per-view LiDAR median of~\cref{sec:method:targets} scales only the training targets, before refinement, and is never applied at test time.

\medskip
\noindent\textit{AbsRel.} Five of the 10,000 test points of DepthVLM-Bench have reference depths below 0.1\,m,\footnote{In the $1600\times900$ CAM\_BACK images of DepthVLM-Bench, at pixels (401, 431) and (1275, 401) of scene-1034, (1410, 380) of scene-0266, (1462, 491) of scene-1029 and (1544, 714) of scene-1037.} while the nearest returns of the keyframe's LiDAR lie 4 to 43\,m away. They change $\delta_1$ by at most 0.0005, but make up 58\,\% of the decoded AbsRel of \method. Without them, its text and decoded AbsRel are 0.135 and 0.142, against 0.174 and 0.176 without refinement, in line with $\delta_1$.

\begin{table}[t]
\centering
\caption{\textbf{Depth on DepthVLM-Bench.} With the scale predicted by each model. Text is the depth stated in the answer, and decoded is read from the patch tokens through the MLP head and the teacher's frozen depth head. The row without teachers is Qwen3-VL-SFT.}
\label{tab:supp:complete-depth}
\footnotesize
\setlength{\tabcolsep}{2.6pt}
\begin{tabular}{@{}*{3}{>{\centering\arraybackslash}p{0.6cm}} cccc@{}}
\toprule
\multicolumn{3}{c}{Teachers} & \multicolumn{2}{c}{Text} & \multicolumn{2}{c}{Decoded} \\
\cmidrule(lr){1-3}\cmidrule(lr){4-5}\cmidrule(lr){6-7}
Geo. & Sem. & Flow & $\delta_1\uparrow$ & AbsRel$\downarrow$ & $\delta_1\uparrow$ & AbsRel$\downarrow$ \\
\midrule
 &  &  & 0.120 & 0.771 & -- & -- \\
\checkmark &  &  & 0.848 & \underline{0.296} & \underline{0.848} & \textbf{0.325} \\
\checkmark & \checkmark &  & \textbf{0.854} & 0.298 & \textbf{0.852} & 0.337 \\
\checkmark &  & \checkmark & \underline{0.850} & 0.302 & \underline{0.848} & 0.343 \\
\rowcolor{gray!12}
\checkmark & \checkmark & \checkmark & \textbf{0.854} & \textbf{0.281} & \textbf{0.852} & \underline{0.335} \\
\midrule
\midrule
\multicolumn{3}{@{}l}{w/o distillation} & 0.825 & 0.306 & -- & -- \\
\multicolumn{3}{@{}l}{w/o perception questions} & 0.106 & 0.766 & 0.843 & 0.343 \\
\multicolumn{3}{@{}l}{w/o teacher refinement} & 0.798 & 0.307 & 0.803 & \textbf{0.323} \\
\multicolumn{3}{@{}l}{w/o PHI-S} & \textbf{0.857} & \underline{0.293} & \textbf{0.856} & \underline{0.329} \\
\multicolumn{3}{@{}l}{Teacher tokens} & 0.843 & 0.294 & 0.819 & 0.331 \\
\rowcolor{gray!12}
\multicolumn{3}{@{}l}{\method} & \underline{0.854} & \textbf{0.281} & \underline{0.852} & 0.335 \\
\midrule
\multicolumn{3}{@{}l}{\method, single image} & 0.853 & 0.294 & -- & -- \\
\multicolumn{3}{@{}l}{w/o distillation, single image} & 0.829 & 0.338 & -- & -- \\
\midrule
\multicolumn{3}{@{}l}{Teacher, full features} & -- & -- & 0.802 & 0.360 \\
\multicolumn{3}{@{}l}{Teacher, PCA codes} & -- & -- & 0.797 & 0.355 \\
\bottomrule
\end{tabular}
\end{table}

\paragraph{Teacher refinement against DrivingDepth.}
\label{sec:supp:refinement}

From a single frame, our refinement lowers the AbsRel of its teacher from 15.91 to 8.79\,\%, below DrivingDepth~\cite{drivingdepth2026} (11.19\,\%) and MapAnything (11.99\,\%), which see four frames from six cameras (\cref{tab:refinement}). Only PriorDA reaches a lower AbsRel (8.25\,\%), at about half our edge alignment (ECR 2.524 against 4.644). The main paper reports these results as changes from the model each method refines, since DrivingDepth refines a larger variant of the same teacher, while~\cref{tab:refinement} gives the absolute values. All rows use the evaluation protocol of DrivingDepth, on the nuScenes test split at $504\times280$ against the projected LiDAR. Since our refined depth serves as a dense target, it should also be accurate away from the LiDAR returns it is given. We therefore also score it on the points of DepthVLM-Bench, giving the refinement the LiDAR of each test frame except the ring of the scored point, which is also left out of the median LiDAR ratio that scales the view. Scaled this way, the raw teacher reaches a $\delta_1$ of 0.830 and the refined target 0.901, so the refinement also improves the depth away from the returns it is given.

\begin{table}[t]
\centering
\caption{\textbf{Refining the depth teacher.} Teachers only. DepthAnythingv3-L is our teacher (results measured by us). Scale is aligned per image for single-frame models (Mono) and per clip of 4 frames from 6 cameras (4F$\times$6V). AbsRel, $\delta_1$ and $\delta_{.5}$ are in percent, In02 is the share of pixels within 0.2\,m, and EdgeCR (ECR) and RevEdgeCR (RECR) measure depth and image edge alignment. Other rows are as reported by DrivingDepth.}
\label{tab:refinement}
\scriptsize
\setlength{\tabcolsep}{1.4pt}
\resizebox{\columnwidth}{!}{%
\begin{tabular}{@{}llcccccccc@{}}
\toprule
Method & Input & LiDAR & AbsRel$\downarrow$ & $\delta_1\uparrow$ & $\delta_{.5}\uparrow$ & In02$\uparrow$ & ECR$\uparrow$ & RECR$\uparrow$ \\
\midrule
Depth Pro~\cite{depthpro2025} & Mono & -- & 16.86 & 76.47 & 62.90 & 29.93 & 5.404 & 2.381 \\
MoGe-2~\cite{moge2_2025} & Mono & -- & 13.78 & 83.64 & 72.25 & 37.97 & 5.226 & \underline{2.393} \\
PromptDA~\cite{promptda2024} & Mono & \checkmark & 45.55 & 29.56 & 15.78 & 4.56 & 1.531 & 1.385 \\
PriorDA~\cite{priorda2025} & Mono & \checkmark & \textbf{8.25} & 90.87 & 77.88 & 30.62 & 2.524 & 2.069 \\
DepthAnythingv3-G~\cite{lin2025depthanything3} & 4F$\times$6V & -- & 15.88 & 84.48 & 72.22 & 30.68 & \textbf{7.745} & \textbf{2.597} \\
MapAnything~\cite{mapanything2026} & 4F$\times$6V & \checkmark & 11.99 & \textbf{92.10} & \textbf{86.88} & 50.43 & 1.914 & 1.561 \\
DrivingDepth~\cite{drivingdepth2026} & 4F$\times$6V & \checkmark & 11.19 & 89.96 & 85.22 & \textbf{61.14} & \underline{5.741} & 2.273 \\
\midrule
DepthAnythingv3-L~\cite{lin2025depthanything3} & Mono & -- & 15.91 & 79.62 & 65.93 & 30.19 & 5.061 & 2.309 \\
\quad + PCA & Mono & -- & 16.96 & 76.36 & 61.26 & 26.83 & 4.835 & 2.218 \\
\quad + fixed weights & Mono & \checkmark & 8.98 & 90.67 & 83.91 & 54.21 & 4.529 & 2.244 \\
\rowcolor{gray!12}
\quad + refinement & Mono & \checkmark & \underline{8.79} & \underline{91.23} & \underline{86.30} & \underline{58.42} & 4.644 & 2.234 \\
\quad + refit & Mono & \checkmark & 9.45 & 90.60 & 85.00 & 54.90 & 4.879 & 2.181 \\
\bottomrule
\end{tabular}}
\end{table}

\subsection{Scene Flow}

\paragraph{Decoded flow.} \Cref{tab:supp:complete-flow} scores the flow that every model of~\cref{tab:ablations-main} decodes. The flow is defined as the 3D displacement since the previous keyframe. It is measured against the flow teacher on moving and static pixels, and against box tracks at the LiDAR returns seen by a camera. Following the box-based scene flow labels of~\cite{chodosh2024reevaluating}, a return inside an annotated box moves rigidly with its track and every other return is static. Returns that move at least 0.25\,m, or 0.5\,m/s, count as dynamic, and those below 0.05\,m as static. Every model with the flow teacher lowers the dynamic error from 2.67\,m for zero flow to 1.43 to 1.53\,m, but predicts moving objects at about half their speed (ratio 0.51 to 0.57). Their direction is mostly right, with a median angle of 8.4 to 9.2$^\circ$, so most of the remaining error is in the speed.

\begin{table}[t]
\centering
\caption{\textbf{Decoded flow.} End-point errors in meters on the 5,869 nuScenes validation keyframes with a previous keyframe. The speed ratio divides the predicted by the true speed on the dynamic points, and the angle is the median angle in degrees between the predicted and the true motion there. Zero flow predicts no motion.}
\label{tab:supp:complete-flow}
\footnotesize
\setlength{\tabcolsep}{2.5pt}
\resizebox{\columnwidth}{!}{%
\begin{tabular}{@{}*{3}{>{\centering\arraybackslash}p{0.6cm}} cccccc@{}}
\toprule
\multicolumn{3}{c}{Teachers} & \multicolumn{2}{c}{vs.\ teacher} & \multicolumn{4}{c}{vs.\ box tracks} \\
\cmidrule(lr){1-3}\cmidrule(lr){4-5}\cmidrule(lr){6-9}
Geo. & Sem. & Flow & Moving$\downarrow$ & Static$\downarrow$ & Dynamic$\downarrow$ & Static$\downarrow$ & Speed ratio & Angle$\downarrow$ \\
\midrule
\checkmark &  & \checkmark & \textbf{1.234} & \underline{0.114} & \textbf{1.433} & \underline{0.060} & \textbf{0.57} & 8.4 \\
\rowcolor{gray!12}
\checkmark & \checkmark & \checkmark & \underline{1.248} & \textbf{0.113} & \underline{1.465} & \textbf{0.059} & \underline{0.55} & 8.4 \\
\midrule
\midrule
\multicolumn{3}{@{}l}{w/o perception questions} & \textbf{1.240} & \textbf{0.113} & \textbf{1.444} & \textbf{0.059} & \textbf{0.57} & \textbf{8.4} \\
\multicolumn{3}{@{}l}{w/o PHI-S} & 1.279 & \underline{0.114} & 1.530 & \underline{0.062} & 0.52 & 9.2 \\
\multicolumn{3}{@{}l}{w/o ego status} & \underline{1.242} & \underline{0.114} & \underline{1.452} & \textbf{0.059} & \underline{0.55} & \textbf{8.4} \\
\multicolumn{3}{@{}l}{Teacher tokens} & 1.286 & 0.122 & 1.487 & 0.066 & 0.51 & \underline{8.7} \\
\rowcolor{gray!12}
\multicolumn{3}{@{}l}{\method} & 1.248 & \textbf{0.113} & 1.465 & \textbf{0.059} & \underline{0.55} & \textbf{8.4} \\
\midrule
\multicolumn{3}{@{}l}{\method-2B} & 1.251 & 0.114 & 1.453 & 0.059 & 0.55 & 8.6 \\
\multicolumn{3}{@{}l}{Zero flow} & -- & -- & 2.666 & -- & 0.00 & -- \\
\midrule
\multicolumn{3}{@{}l}{Teacher, full features} & -- & -- & 1.103 & 0.064 & 0.73 & 7.3 \\
\multicolumn{3}{@{}l}{Teacher, PCA codes} & -- & -- & 1.104 & 0.062 & 0.74 & 7.3 \\
\bottomrule
\end{tabular}}
\end{table}

\paragraph{Flow teacher.} The last rows of~\cref{tab:supp:complete-flow} decode the flow teacher from its raw features and from the PCA codes. The PCA codes lose nothing (1.104 against 1.103\,m on the dynamic points). The teacher's own error on the dynamic points (1.10\,m) accounts for most of the error of \method (1.47\,m), while on the static points both stay near 0.06\,m. The teacher's direction is mostly right as well, with a median angle of 7.3$^\circ$, and it recovers 0.73 of the true speed of moving objects, against 0.55 for \method, the underestimation noted as a limitation in the main paper. \method is also slightly more accurate than the teacher-token variant (1.49\,m). A better flow teacher would therefore likely raise the student's accuracy most directly.

\label{sec:supp:flow}

\subsection{Perception through Text}

\paragraph{Perception questions.} Distillation improves the answers to every question type over the model trained on the questions alone (\cref{tab:supp:complete-perception}). A question type is answered only by the models trained with its teacher. The teachers do not interfere with one another. The geometry answers change by at most 0.4$^\circ$ in normal angle and 0.03\,m in position when teachers are added, and the motion and similarity answers barely change (1.36 against 1.37\,m/s and 0.077 against 0.078). Without PHI-S, the geometry answers improve slightly while the similarity answers degrade, consistent with the geometry teacher dominating the shared tokens (\cref{sec:supp:phis}). The teacher-token variant answers every question type less accurately than \method.

\begin{table*}[t]
\centering
\caption{\textbf{Perception questions answered as text.} The same 36,114 questions per type for every model, on the 6,019 nuScenes validation keyframes (35,214 for motion, which needs a previous keyframe), scored against the teachers' targets. Angles are in degrees, positions and distances in meters, and motion in m/s in the ego frame. Errors cover the parsed answers, and a dash marks a question type parsed for fewer than 1\,\% of the questions. Accuracies count unparsed answers as wrong, and motion errors score them as zero velocity. Models not trained on a question type are not ranked. The row without teachers is Qwen3-VL-SFT.}
\label{tab:supp:complete-perception}
\footnotesize
\begin{tabular}{@{}*{3}{>{\centering\arraybackslash}p{0.6cm}} cccccccccc@{}}
\toprule
\multicolumn{3}{c}{Teachers} & Normal & \multicolumn{3}{c}{Motion} & \multicolumn{2}{c}{Similarity} & Ego pos. & Closer & \multicolumn{2}{c}{Point distance} \\
\cmidrule(lr){1-3}\cmidrule(lr){4-4}\cmidrule(lr){5-7}\cmidrule(lr){8-9}\cmidrule(lr){10-10}\cmidrule(lr){11-11}\cmidrule(lr){12-13}
Geo. & Sem. & Flow & Angle$\downarrow$ & Label acc.$\uparrow$ & EPE$\downarrow$ & EPE, mov.$\downarrow$ & MAE$\downarrow$ & Pearson$\uparrow$ & Error$\downarrow$ & Acc.$\uparrow$ & Error$\downarrow$ & AbsRel$\downarrow$ \\
\midrule
 &  &  & -- & 0.0 & 1.53 & 3.04 & -- & -- & 16.98 & 52.1 & 16.43 & 1.268 \\
\checkmark &  &  & \textbf{37.1} & 0.0 & 19.15 & 23.10 & 0.414 & $-0.29$ & \underline{2.90} & \textbf{90.0} & 4.25 & \textbf{0.166} \\
\checkmark & \checkmark &  & \underline{37.3} & 0.0 & 7.49 & 9.40 & \textbf{0.077} & \textbf{0.92} & 2.91 & \textbf{90.0} & \underline{4.22} & \underline{0.167} \\
\checkmark &  & \checkmark & \underline{37.3} & \textbf{79.6} & \textbf{1.36} & \textbf{2.39} & -- & -- & 2.92 & \textbf{90.0} & 4.24 & 0.168 \\
\rowcolor{gray!12}
\checkmark & \checkmark & \checkmark & 37.5 & \underline{79.5} & \underline{1.37} & \textbf{2.39} & \underline{0.078} & \textbf{0.92} & \textbf{2.89} & \underline{89.9} & \textbf{4.19} & 0.171 \\
\midrule
\midrule
\multicolumn{3}{@{}l}{w/o distillation} & 38.8 & 77.6 & 1.45 & 2.53 & 0.093 & 0.88 & 3.46 & 88.1 & 5.00 & 0.201 \\
\multicolumn{3}{@{}l}{w/o perception questions} & 97.7 & 0.0 & 1.55 & 3.04 & -- & -- & 16.46 & 50.9 & 15.82 & 1.256 \\
\multicolumn{3}{@{}l}{w/o PHI-S} & \textbf{37.2} & \textbf{80.2} & \textbf{1.37} & \underline{2.41} & \underline{0.081} & \underline{0.91} & \textbf{2.80} & \textbf{90.2} & \textbf{4.08} & \textbf{0.168} \\
\multicolumn{3}{@{}l}{Teacher tokens} & 37.9 & 78.7 & \underline{1.39} & 2.42 & 0.086 & 0.90 & 3.11 & 89.3 & 4.50 & 0.178 \\
\rowcolor{gray!12}
\multicolumn{3}{@{}l}{\method} & \underline{37.5} & \underline{79.5} & \textbf{1.37} & \textbf{2.39} & \textbf{0.078} & \textbf{0.92} & \underline{2.89} & \underline{89.9} & \underline{4.19} & \underline{0.171} \\
\bottomrule
\end{tabular}
\end{table*}

\label{sec:supp:measure}

\subsection{Driving and Spatial VQA}

\paragraph{SURDS.} \method improves on Qwen3-VL-SFT in all five tasks other than depth, where both score 100, most of all in yaw (\cref{tab:supp:complete-surds}). The table uses the official scorer~\cite{surds2025} on our six two-frame views. Yaw rises with every teacher added (42.9 to 72.0), and the gain comes from the distillation rather than the questions (53.4 without distillation). The pixel position improves with either the questions or the distillation alone (69.7 and 69.5 against 60.7).

\begin{table}[t]
\centering
\caption{\textbf{SURDS.} The row without teachers is Qwen3-VL-SFT.}
\label{tab:supp:complete-surds}
\footnotesize
\setlength{\tabcolsep}{2pt}
\resizebox{\columnwidth}{!}{%
\begin{tabular}{@{}*{3}{>{\centering\arraybackslash}p{0.6cm}} cccccccc@{}}
\toprule
\multicolumn{3}{c}{Teachers} & \multicolumn{6}{c}{Task accuracy} & \multicolumn{2}{c}{Mean} \\
\cmidrule(lr){1-3}\cmidrule(lr){4-9}\cmidrule(lr){10-11}
Geo. & Sem. & Flow & Yaw & Pixel & Depth & Dist. & L/R & F/B & Score & w/o depth \\
\midrule
 &  &  & 42.9 & 60.7 & 100.0 & 78.9 & 76.5 & 81.3 & 73.4 & 68.1 \\
\checkmark &  &  & 63.7 & \textbf{70.4} & 100.0 & 82.7 & \textbf{84.6} & \underline{85.5} & 81.2 & 77.4 \\
\checkmark & \checkmark &  & 65.8 & 69.4 & 100.0 & 83.0 & 83.5 & \textbf{86.1} & \underline{81.3} & \underline{77.5} \\
\checkmark &  & \checkmark & \underline{67.2} & 68.8 & 100.0 & \underline{83.6} & 81.8 & 83.0 & 80.7 & 76.9 \\
\rowcolor{gray!12}
\checkmark & \checkmark & \checkmark & \textbf{72.0} & \underline{69.8} & 100.0 & \textbf{84.9} & \underline{84.2} & 85.0 & \textbf{82.6} & \textbf{79.2} \\
\midrule
\midrule
\multicolumn{3}{@{}l}{w/o distillation} & 53.4 & 69.7 & 100.0 & 83.4 & 82.2 & 82.3 & 78.5 & 74.2 \\
\multicolumn{3}{@{}l}{w/o perception questions} & \textbf{73.0} & 69.5 & 100.0 & 84.0 & 82.2 & \textbf{85.5} & \underline{82.4} & \underline{78.8} \\
\multicolumn{3}{@{}l}{w/o PHI-S} & 66.7 & 68.3 & 100.0 & \underline{84.2} & 82.9 & 83.9 & 81.0 & 77.2 \\
\multicolumn{3}{@{}l}{Teacher tokens} & 70.7 & \textbf{71.2} & 100.0 & 83.8 & \underline{83.0} & 84.2 & 82.1 & 78.6 \\
\rowcolor{gray!12}
\multicolumn{3}{@{}l}{\method} & \underline{72.0} & \underline{69.8} & 100.0 & \textbf{84.9} & \textbf{84.2} & \underline{85.0} & \textbf{82.6} & \textbf{79.2} \\
\bottomrule
\end{tabular}}
\end{table}

\label{sec:supp:surds}

\paragraph{NuInstruct.} Distillation helps most on the risk and motion questions (\cref{tab:supp:complete-nuinstruct}). Against Qwen3-VL-SFT, \method raises the risk-object mAP from 18.7 to 42.5 and lowers the ego-motion error from 1.25 to 0.49. Most of the gain comes with the geometry teacher (39.0 to 45.4), and adding the flow teacher lowers the ego-motion error further (0.78 to 0.43). The flow target is zero on static surfaces, although they move in the image as the ego vehicle drives, so predicting it separates the ego motion from that of other objects.

\medskip
\noindent\textit{Training split.} NuInstruct divides the nuScenes scenes into its own training and test split, which differs from the official split. Its test questions are not used in training, but as a further check we restrict training to its 593 training scenes, which gives about 15\,\% fewer updates. \method then leads Qwen3-VL-SFT with an Avg$^\ast$ of 44.4 against 37.2 at stage two, and of 46.4 against 39.4 after two further epochs on NuInstruct (\cref{tab:supp:nuinstruct-exp}). On the test questions from nuScenes validation keyframes, which no part of training sees, its lead at stage two is 8.8 points, larger than the 7.4 on the training keyframes.

\begin{table*}[t]
\centering
\caption{\textbf{NuInstruct.} Metrics and Avg$^\ast$ as in~\cref{sec:supp:metrics}. The row without teachers is Qwen3-VL-SFT.}
\label{tab:supp:complete-nuinstruct}
\footnotesize
\setlength{\tabcolsep}{3.5pt}
\resizebox{\textwidth}{!}{%
\begin{tabular}{@{}*{3}{>{\centering\arraybackslash}p{0.6cm}} cccccccccccccccc@{}}
\toprule
\multicolumn{3}{c}{Teachers} & \multicolumn{5}{c}{MAE$\downarrow$} & \multicolumn{5}{c}{Accuracy$\uparrow$} & \multicolumn{4}{c}{Risk AP$\uparrow$} & Reason.$\uparrow$ & $\uparrow$ \\
\cmidrule(lr){1-3}\cmidrule(lr){4-8}\cmidrule(lr){9-13}\cmidrule(lr){14-17}\cmidrule(lr){18-18}\cmidrule(lr){19-19}
Geo. & Sem. & Flow & Dist. & Speed & Count & Ego & Other & Closest & Status & Same road & St.\ ego & St.\ others & Appr. & Lane ch. & Oncom. & Cross. & BLEU-4 & Avg$^\ast$ \\
\midrule
 &  &  & \underline{2.07} & 2.59 & 1.79 & 1.25 & 1.44 & 64.9 & 53.5 & 65.8 & 86.7 & \underline{31.0} & 14.1 & 15.9 & 22.1 & 22.7 & 78.9 & 39.0 \\
\checkmark &  &  & 2.16 & 2.45 & \underline{1.68} & 0.78 & 1.33 & 73.4 & \textbf{62.5} & \underline{67.9} & \textbf{88.1} & 21.1 & 32.7 & \underline{34.8} & 46.4 & 45.5 & 80.9 & \underline{45.4} \\
\checkmark & \checkmark &  & 2.08 & 2.48 & \underline{1.68} & 0.85 & 1.37 & \underline{74.4} & 58.4 & 67.8 & 86.6 & 24.6 & 32.9 & 22.2 & \underline{53.2} & 43.9 & 80.8 & 44.9 \\
\checkmark &  & \checkmark & 2.19 & \underline{2.12} & \textbf{1.66} & \textbf{0.43} & \textbf{1.17} & \textbf{75.0} & \underline{61.3} & \underline{67.9} & \underline{87.2} & 26.6 & \underline{35.2} & \textbf{38.3} & 51.8 & \underline{46.4} & \underline{81.5} & \textbf{46.6} \\
\rowcolor{gray!12}
\checkmark & \checkmark & \checkmark & \textbf{2.02} & \textbf{2.06} & 1.71 & \underline{0.49} & \underline{1.19} & 73.3 & 52.3 & \textbf{69.0} & \textbf{88.1} & \textbf{35.8} & \textbf{38.4} & 29.5 & \textbf{53.6} & \textbf{48.5} & \textbf{81.7} & \textbf{46.6} \\
\midrule
\midrule
\multicolumn{3}{@{}l}{w/o distillation} & 2.09 & 2.39 & 1.81 & 0.82 & 1.36 & 69.7 & \textbf{57.2} & \textbf{71.3} & 88.2 & 25.1 & 33.3 & 27.5 & 43.9 & 40.6 & 81.1 & 44.5 \\
\multicolumn{3}{@{}l}{w/o perception questions} & 2.42 & \textbf{2.00} & \textbf{1.69} & 0.60 & \underline{1.18} & \textbf{73.5} & \underline{55.9} & 66.8 & 88.2 & 29.7 & 36.6 & \underline{29.3} & 48.9 & 40.3 & \underline{82.0} & 45.5 \\
\multicolumn{3}{@{}l}{w/o PHI-S} & \textbf{1.89} & 2.07 & 1.74 & \textbf{0.40} & 1.26 & 73.2 & 51.1 & 68.1 & \textbf{88.9} & 34.2 & 36.5 & 26.0 & \textbf{57.9} & \textbf{53.3} & 81.8 & \textbf{46.7} \\
\multicolumn{3}{@{}l}{Teacher tokens} & 2.05 & 2.16 & 1.77 & \underline{0.48} & \textbf{1.17} & 72.4 & 52.0 & 68.4 & \underline{88.3} & \underline{35.2} & \underline{37.6} & 27.1 & 50.4 & 43.9 & \textbf{82.4} & 46.0 \\
\rowcolor{gray!12}
\multicolumn{3}{@{}l}{\method} & \underline{2.02} & \underline{2.06} & \underline{1.71} & 0.49 & 1.19 & \underline{73.3} & 52.3 & \underline{69.0} & 88.1 & \textbf{35.8} & \textbf{38.4} & \textbf{29.5} & \underline{53.6} & \underline{48.5} & 81.7 & \underline{46.6} \\
\bottomrule
\end{tabular}}
\end{table*}

\begin{table}[t]
\centering
\caption{\textbf{NuInstruct Avg$^\ast$ by training split.} Train and val frames are the NuInstruct test questions on keyframes of the nuScenes train and val splits.}
\label{tab:supp:nuinstruct-exp}
\footnotesize
\setlength{\tabcolsep}{4pt}
\begin{tabular}{@{}lccc@{}}
\toprule
& \multicolumn{3}{c}{Avg$^\ast\uparrow$} \\
\cmidrule(lr){2-4}
Model & All & Train frames & Val frames \\
\midrule
\multicolumn{4}{@{}l}{\textit{nuScenes train split}} \\
Qwen3-VL-SFT & 39.0 & 38.6 & 39.2 \\
\method & 46.6 & 46.0 & 48.0 \\
Qwen3-VL-SFT, + NuInstruct & 39.7 & 38.9 & 43.6 \\
\method, + NuInstruct & 47.4 & 46.8 & 48.6 \\
\midrule
\multicolumn{4}{@{}l}{\textit{NuInstruct train split}} \\
Qwen3-VL-SFT & 37.2 & -- & -- \\
\method & 44.4 & -- & -- \\
Qwen3-VL-SFT, + NuInstruct & 39.4 & -- & -- \\
\method, + NuInstruct & 46.4 & -- & -- \\
\bottomrule
\end{tabular}
\end{table}

\subsection{General VQA}

\paragraph{Seven benchmarks.} At 4B, distillation costs no general ability beyond what the driving fine-tuning incurs (\cref{tab:supp:complete-general}). Every model loses 3.7 to 4.8 points against the base model, and \method loses less than Qwen3-VL-SFT (3.8 against 4.2). The general conversations in training preserve most of this ability. Without them, \method loses 15.9 points instead of 3.8, with a lower score on each benchmark.

\begin{table*}[t]
\centering
\caption{\textbf{General VQA.} POPE is scored as F1 and HallusionBench as aAcc, and Change is as in~\cref{sec:supp:metrics}. The row without teachers is Qwen3-VL-SFT.}
\label{tab:supp:complete-general}
\footnotesize
\setlength{\tabcolsep}{3.5pt}
\begin{tabular}{@{}*{3}{>{\centering\arraybackslash}p{0.6cm}} ccccccccc@{}}
\toprule
\multicolumn{3}{c}{Teachers} & \multicolumn{7}{c}{Benchmark} & \multicolumn{2}{c}{Mean} \\
\cmidrule(lr){1-3}\cmidrule(lr){4-10}\cmidrule(lr){11-12}
Geo. & Sem. & Flow & MMB & MMStar & RWQA & AI2D & SEED & POPE & Hallu. & Score & Change \\
\midrule
 &  &  & 78.0 & 57.2 & \textbf{69.0} & 79.1 & \textbf{75.0} & 87.9 & 60.8 & \underline{72.4} & \underline{$-4.2$} \\
\checkmark &  &  & 76.5 & 57.4 & 65.2 & 78.8 & \textbf{75.0} & 87.9 & 62.4 & 71.9 & $-4.7$ \\
\checkmark & \checkmark &  & \underline{78.1} & \underline{57.9} & 62.4 & \textbf{80.9} & \underline{74.8} & \underline{88.5} & \underline{63.2} & 72.2 & $-4.4$ \\
\checkmark &  & \checkmark & 77.9 & \textbf{58.1} & \underline{65.5} & 79.8 & 74.7 & 87.0 & 61.9 & 72.1 & $-4.5$ \\
\rowcolor{gray!12}
\checkmark & \checkmark & \checkmark & \textbf{78.7} & \textbf{58.1} & 65.2 & \underline{80.1} & 74.6 & \textbf{88.9} & \textbf{63.8} & \textbf{72.8} & $\mathbf{-3.8}$ \\
\midrule
\midrule
\multicolumn{3}{@{}l}{w/o distillation} & \textbf{80.3} & 57.9 & \textbf{67.8} & \underline{79.4} & \textbf{74.9} & 87.6 & 61.3 & \underline{72.8} & $-3.9$ \\
\multicolumn{3}{@{}l}{w/o perception questions} & 78.2 & \textbf{59.5} & \underline{66.5} & \textbf{80.1} & 74.2 & 87.6 & 61.3 & 72.5 & $-4.1$ \\
\multicolumn{3}{@{}l}{w/o PHI-S} & \underline{79.6} & 58.1 & 60.0 & \textbf{80.1} & 74.1 & 87.9 & 62.5 & 71.8 & $-4.8$ \\
\multicolumn{3}{@{}l}{w/o general VQA} & 61.9 & 44.3 & 53.6 & 68.7 & 66.5 & 81.7 & 48.4 & 60.7 & $-15.9$ \\
\multicolumn{3}{@{}l}{Teacher tokens} & 78.6 & \underline{58.8} & 65.5 & \textbf{80.1} & 74.1 & \underline{88.4} & \textbf{64.6} & \textbf{72.9} & $\mathbf{-3.7}$ \\
\rowcolor{gray!12}
\multicolumn{3}{@{}l}{\method} & 78.7 & 58.1 & 65.2 & \textbf{80.1} & \underline{74.6} & \textbf{88.9} & \underline{63.8} & \underline{72.8} & \underline{$-3.8$} \\
\midrule
\multicolumn{3}{@{}l}{Qwen3-VL-4B~\cite{qwen2025qwen3vl}} & 82.9 & 62.5 & 70.8 & 83.9 & 77.2 & 89.2 & 69.7 & 76.6 & -- \\
\bottomrule
\end{tabular}
\end{table*}

\label{sec:supp:general}

\subsection{Planning}
\label{sec:supp:planning}

\paragraph{nuScenes.} Each teacher added lowers the collision rate, from 0.30\,\% for Qwen3-VL-SFT to 0.17\,\% for \method, at a similar L2 (\cref{tab:supp:complete-planning}). Further fine-tuning on the distillation objectives lowers it to 0.10\,\% (\cref{sec:supp:continuations}). The lower collision rate is consistent beyond these 5,119 frames. It also falls at 2B (0.20 to 0.13\,\%, \cref{tab:supp:sizes}), and on NAVSIM and navhard \method has the highest no-collision score among the VLMs that decode the trajectory (\cref{tab:navsim,tab:navhard}).

\begin{table}[t]
\centering
\caption{\textbf{Open-loop planning on nuScenes,} with ego status, using the protocol and scorer of OmniDrive~\cite{wang2024omnidrive,li2024bevplanner}. The row without teachers is Qwen3-VL-SFT.}
\label{tab:supp:complete-planning}
\footnotesize
\setlength{\tabcolsep}{2pt}
\begin{tabular}{@{}*{3}{>{\centering\arraybackslash}p{0.6cm}} cccccccc@{}}
\toprule
\multicolumn{3}{c}{Teachers} & \multicolumn{4}{c}{L2 (m)$\downarrow$} & \multicolumn{4}{c}{Collision (\%)$\downarrow$} \\
\cmidrule(lr){1-3}\cmidrule(lr){4-7}\cmidrule(lr){8-11}
Geo. & Sem. & Flow & 1\,s & 2\,s & 3\,s & Avg. & 1\,s & 2\,s & 3\,s & Avg. \\
\midrule
 &  &  & \underline{0.16} & 0.32 & 0.60 & 0.36 & 0.00 & 0.18 & 0.72 & 0.30 \\
\checkmark &  &  & \textbf{0.15} & \underline{0.30} & \textbf{0.53} & \underline{0.33} & 0.00 & 0.18 & \underline{0.49} & 0.22 \\
\checkmark & \checkmark &  & \textbf{0.15} & 0.31 & 0.56 & 0.34 & 0.00 & 0.10 & 0.53 & 0.21 \\
\checkmark &  & \checkmark & \textbf{0.15} & \textbf{0.29} & \textbf{0.53} & \textbf{0.32} & 0.00 & \textbf{0.06} & 0.51 & \underline{0.19} \\
\rowcolor{gray!12}
\checkmark & \checkmark & \checkmark & \textbf{0.15} & \underline{0.30} & \underline{0.55} & \underline{0.33} & 0.00 & \underline{0.08} & \textbf{0.43} & \textbf{0.17} \\
\midrule
\midrule
\multicolumn{3}{@{}l}{w/o distillation} & 0.15 & \textbf{0.30} & \textbf{0.54} & \textbf{0.33} & 0.00 & 0.12 & 0.64 & 0.25 \\
\multicolumn{3}{@{}l}{w/o perception questions} & 0.15 & \textbf{0.30} & \textbf{0.54} & \textbf{0.33} & 0.00 & \underline{0.10} & \textbf{0.43} & \underline{0.18} \\
\multicolumn{3}{@{}l}{w/o PHI-S} & 0.15 & \underline{0.31} & 0.57 & \underline{0.34} & 0.00 & \underline{0.10} & \underline{0.53} & 0.21 \\
\multicolumn{3}{@{}l}{Teacher tokens} & 0.15 & \textbf{0.30} & 0.56 & \underline{0.34} & 0.00 & 0.12 & 0.63 & 0.25 \\
\rowcolor{gray!12}
\multicolumn{3}{@{}l}{\method} & 0.15 & \textbf{0.30} & \underline{0.55} & \textbf{0.33} & 0.00 & \textbf{0.08} & \textbf{0.43} & \textbf{0.17} \\
\bottomrule
\end{tabular}
\end{table}

\paragraph{nuScenes without ego status.}
\label{sec:supp:noego}

Without ego status, which dominates open-loop L2~\cite{li2024bevplanner}, \method has the lowest L2 and collision rate of the VLMs in~\cref{tab:supp:noego}. It is trained and evaluated without the ego status for this setting, and reaches an L2 of 1.09\,m against 1.80\,m for SpaceDrive, at half the collision rate of SpaceDrive (0.94 against 1.88\,\%). SpaceDrive runs a frozen UniDepthV2~\cite{unidepthv2} at inference and adds its depth to the visual tokens as 3D positional encodings, while \method uses no network or parameters beyond the VLM itself.

\begin{table}[t]
\centering
\caption{\textbf{Open-loop planning on nuScenes without ego status}, OmniDrive metrics~\cite{wang2024omnidrive,li2024bevplanner}. Above the double line, end-to-end planners without a language model, for reference, as reproduced without ego status by~\cite{li2024bevplanner}.}
\label{tab:supp:noego}
\footnotesize
\setlength{\tabcolsep}{2pt}
\begin{tabular}{@{}lc cccc cccc@{}}
\toprule
& & \multicolumn{4}{c}{L2 (m) $\downarrow$} & \multicolumn{4}{c}{Collision (\%) $\downarrow$} \\
\cmidrule(lr){3-6}\cmidrule(lr){7-10}
Method & Size & 1\,s & 2\,s & 3\,s & Avg. & 1\,s & 2\,s & 3\,s & Avg. \\
\midrule
\multicolumn{10}{@{}l}{\emph{End-to-end planners}} \\
UniAD~\cite{hu2023uniad} & -- & 0.59 & 1.01 & 1.48 & 1.03 & 0.16 & 0.51 & 1.64 & 0.77 \\
VAD-Base~\cite{jiang2023vad} & -- & 0.69 & 1.22 & 1.83 & 1.25 & 0.06 & 0.68 & 2.52 & 1.09 \\
BEV-Planner~\cite{li2024bevplanner} & -- & 0.30 & 0.52 & 0.83 & 0.55 & 0.10 & 0.37 & 1.30 & 0.59 \\
\midrule
\midrule
\multicolumn{10}{@{}l}{\emph{VLMs}} \\
OmniDrive-Q~\cite{wang2024omnidrive} & 7B & 1.15 & 1.96 & 2.84 & 1.98 & 0.80 & 3.12 & 7.46 & 3.79 \\
OmniDrive-L~\cite{wang2024omnidrive} & 7B & 1.43 & 2.34 & 3.24 & 2.34 & \underline{0.23} & 1.47 & 4.00 & 1.90 \\
SpaceDrive~\cite{li2026spacedrive} & 7B & \underline{1.06} & \underline{1.79} & \underline{2.55} & \underline{1.80} & 0.35 & \underline{1.33} & \underline{3.97} & \underline{1.88} \\
\rowcolor{gray!12}
\method & 4B & \textbf{0.63} & \textbf{1.07} & \textbf{1.55} & \textbf{1.09} & \textbf{0.04} & \textbf{0.63} & \textbf{2.17} & \textbf{0.94} \\
\bottomrule
\end{tabular}
\end{table}

\paragraph{NAVSIM v1.}
\label{sec:supp:navsim}

Fine-tuned on navtrain (\cref{tab:supp:settings}), \method shows the same advantage on NAVSIM~\cite{navsim2024} as on nuScenes (\cref{tab:planning}), in avoiding collisions (\cref{tab:navsim}), which we attribute to the geometry and motion it distills. In the ablation on nuScenes, the geometry teacher lowers the collision rate the most and the flow teacher lowers it further (\cref{tab:ablations-main}). Among the VLMs that decode the trajectory, \method has the highest no-collision score (98.9) and, apart from the \emph{contemporaneous} 7B LECDrive, the highest time-to-collision score (95.9). Of all compared methods in~\cref{tab:navsim}, only CoWorld-VLA with its added diffusion planner has a higher no-collision score. \method reaches a PDMS of 88.3, against 87.0 for Qwen3-VL-SFT, and comes within 0.5 points of VGGDrive (88.8), which runs a frozen VGGT~\cite{wang2025vggt} beside a 7B language model at inference, while \method uses its teachers only in training and has 4B parameters.

\paragraph{NAVSIM v2.} We also score the navtest scenes with the EPDMS of NAVSIM v2~\cite{cao2025pseudosim}. Without further training, \method reaches 88.7 against 87.3 for Qwen3-VL-SFT (\cref{tab:navsim-v2}), above VGGDrive (88.5) and DiffusionDrive (88.3) and below only the \emph{contemporaneous} LECDrive (89.4). It has the highest no-collision, driving-direction, lane-keeping and extended-comfort scores, while VGGDrive and LECDrive make more progress (87.9 against 86.2). As on nuScenes, we attribute the higher safety scores to the distilled geometry and motion. They are not bought with more conservative plans, as its progress matches that of Qwen3-VL-SFT (86.2 against 86.0).

\paragraph{NAVSIM v2 navhard.} Without further training, the same checkpoints score above all prior methods on the navhard two-stage split of NAVSIM v2~\cite{cao2025pseudosim}. \method reaches 31.3 EPDMS against 28.4 for Qwen3-VL-SFT (\cref{tab:navhard}) and is second among the VLMs, behind the \emph{contemporaneous} CAR-VLA~\cite{carvla2026}, which uses the same 4B language model with reasoning and reinforcement learning. It scores 5.6 points above the strongest prior method, ReCogDrive (25.7), and higher in both stages, with half its parameters and without reinforcement learning. The gain over Qwen3-VL-SFT is 2.9 points, against 1.4 on navtest, and comes mostly from the recorded frames. \method has the highest no-collision and time-to-collision scores of all learned planners in both stages, as on NAVSIM v1, so its advantage in avoiding collisions carries over to these harder scenes.

\begin{table}[t]
\centering
\caption{\textbf{NAVSIM v1.1 navtest.} End-to-end planners for reference, and VLMs trained without reinforcement learning, grouped by whether a separate head or planner produces the trajectory or the language model decodes it. Best and second best are marked within each group. (SFT) is the version without reinforcement learning of a method that also reports one. $^\dagger$Adds its diffusion planner and frozen teachers at inference. $^\ddagger$\emph{Contemporaneous} work, first publicly available after September 15, 2026.}
\label{tab:navsim}
\small
\setlength{\tabcolsep}{2.2pt}
\resizebox{\linewidth}{!}{%
\begin{tabular}{@{}llcccccc@{}}
\toprule
Method & Size & NC & DAC & TTC & Comf. & EP & PDMS \\
\midrule
Human & -- & 100 & 100 & 100 & 99.9 & 87.5 & 94.8 \\
Ego-status MLP & -- & 93.0 & 77.3 & 83.6 & 100 & 62.8 & 65.6 \\
\midrule\midrule
\multicolumn{8}{@{}l}{\emph{End-to-end planners}} \\
TransFuser~\cite{transfuser2023} & -- & 97.7 & 92.8 & 92.8 & \textbf{100} & 79.2 & 84.0 \\
PARA-Drive~\cite{paradrive2024} & -- & 97.9 & 92.4 & 93.0 & 99.8 & 79.3 & 84.0 \\
DRAMA~\cite{drama2024} & -- & 98.0 & 93.1 & \underline{94.8} & \textbf{100} & 80.1 & 85.5 \\
Hydra-MDP~\cite{hydramdp2024} & -- & \underline{98.3} & 96.0 & 94.6 & \textbf{100} & 78.7 & 86.5 \\
DiffusionDrive~\cite{diffusiondrive2025} & -- & 98.2 & 96.2 & 94.7 & \textbf{100} & \textbf{82.2} & 88.1 \\
WoTE~\cite{wote2025} & -- & \textbf{98.5} & \underline{96.8} & \textbf{94.9} & \underline{99.9} & \underline{81.9} & \underline{88.3} \\
Hydra-NeXt~\cite{hydranext2025} & -- & 98.1 & \textbf{97.7} & 94.6 & \textbf{100} & 81.8 & \textbf{88.6} \\
\midrule\midrule
\multicolumn{8}{@{}l}{\emph{VLM with a planning head}} \\
ReCogDrive (SFT)~\cite{recogdrive2025} & 8B & 98.1 & 94.7 & 94.2 & \textbf{100} & 80.9 & 86.5 \\
OneDrive~\cite{onedrive2026} & 2B & 98.4 & 95.2 & 94.9 & \textbf{100} & 81.1 & 86.8 \\
FLARE (SFT)~\cite{flare2026} & 4B & 98.2 & 95.0 & 93.9 & \textbf{100} & 81.8 & 86.9 \\
ImagiDrive~\cite{imagidrive2025} & 4B & 98.6 & 96.2 & 94.5 & \textbf{100} & 80.5 & 87.4 \\
SGDrive~\cite{sgdrive2026} & 2B & 98.6 & 95.1 & 95.4 & \textbf{100} & 81.2 & 87.4 \\
DriveVLA-W0~\cite{drivevlaw02026} & 8B & \underline{98.7} & 96.2 & \underline{95.5} & \textbf{100} & 82.2 & 88.4 \\
CoWorld-VLA~\cite{coworldvla2026} & 2B & 98.4 & \underline{96.5} & 95.3 & \textbf{100} & \underline{82.3} & \underline{88.7} \\
CoWorld-VLA$^{\dagger}$~\cite{coworldvla2026} & 2B & \textbf{99.1} & \textbf{97.0} & \textbf{96.5} & \textbf{100} & \textbf{84.0} & \textbf{90.0} \\
\midrule\midrule
\multicolumn{8}{@{}l}{\emph{VLM decoding the trajectory}} \\
AutoVLA (SFT)~\cite{zhou2025autovla} & 3B & 96.9 & 92.4 & 88.1 & \underline{99.9} & 75.8 & 80.5 \\
AdaThinkDrive (SFT)~\cite{adathinkdrive2025} & 8B & 98.5 & 94.4 & 94.9 & \textbf{100} & 79.9 & 86.2 \\
LaST-VLA (SFT)~\cite{lastvla2026} & 2B & 98.5 & 95.2 & 95.6 & \textbf{100} & 80.4 & 87.0 \\
LaST-VLA (SFT)~\cite{lastvla2026} & 8B & \underline{98.7} & 95.4 & 95.6 & \textbf{100} & 80.5 & 87.3 \\
GeoCoTDrive$^\ddagger$~\cite{gui2026geocotdrive} & 3B & 98.4 & 95.6 & 95.0 & \textbf{100} & 81.6 & 87.6 \\
VGGDrive~\cite{wang2026vggdrive} & 7B & 98.6 & \underline{96.3} & 95.6 & \textbf{100} & \underline{82.9} & \underline{88.8} \\
LECDrive$^\ddagger$~\cite{lecdrive2026} & 7B & \underline{98.7} & \textbf{97.0} & \textbf{96.4} & \textbf{100} & \textbf{83.7} & \textbf{89.8} \\
Qwen3-VL-SFT & 4B & 98.6 & 95.3 & 95.3 & \textbf{100} & 80.2 & 87.0 \\
\rowcolor{gray!12}
\method & 4B & \textbf{98.9} & 96.2 & \underline{95.9} & \textbf{100} & 81.4 & 88.3 \\
\bottomrule
\end{tabular}}
\end{table}

\begin{table}[t]
\centering
\caption{\textbf{NAVSIM v2 navtest.} EPDMS of the checkpoints of~\cref{tab:navsim} without further training, with the corrected official scorer~\cite{navsimfix2025}. The other rows are from~\cite{lecdrive2026}. The rows under \emph{Earlier scorer} use the scorer before this fix, which gives about 3 to 4 points lower EPDMS, and are not marked. $^\ast$Trained with reinforcement learning. $^\ddagger$\emph{Contemporaneous} work, first publicly available after September 15, 2026.}
\label{tab:navsim-v2}
\small
\setlength{\tabcolsep}{2.2pt}
\resizebox{\linewidth}{!}{%
\begin{tabular}{@{}llcccccccccc@{}}
\toprule
Method & Size & NC & DAC & DDC & TLC & EP & TTC & LK & HC & EC & EPDMS \\
\midrule
\multicolumn{12}{@{}l}{\emph{End-to-end planners}} \\
DiffusionDrive~\cite{diffusiondrive2025} & -- & 98.2 & 96.3 & 99.4 & 99.8 & 87.4 & 97.4 & 97.0 & 98.3 & 87.7 & 88.3 \\
\midrule\midrule
\multicolumn{12}{@{}l}{\emph{Earlier scorer}} \\
Ego-status MLP & -- & 93.1 & 77.9 & 92.7 & 99.6 & 86.0 & 91.5 & 89.4 & 98.3 & 85.4 & 64.0 \\
TransFuser~\cite{transfuser2023} & -- & 96.9 & 89.9 & 97.8 & 99.7 & 87.1 & 95.4 & 92.7 & 98.3 & 87.2 & 76.7 \\
Hydra-MDP++~\cite{hydramdppp2025} & -- & 97.2 & 97.5 & 99.4 & 99.6 & 83.1 & 96.5 & 94.4 & 98.2 & 70.9 & 81.4 \\
DriveSuprim~\cite{drivesuprim2025} & -- & 97.5 & 96.5 & 99.4 & 99.6 & 88.4 & 96.6 & 95.5 & 98.3 & 77.0 & 83.1 \\
ReCogDrive$^\ast$~\cite{recogdrive2025} & 8B & 98.3 & 95.2 & 99.5 & 99.8 & 87.1 & 97.5 & 96.6 & 98.3 & 86.5 & 83.6 \\
\midrule\midrule
\multicolumn{12}{@{}l}{\emph{VLM decoding the trajectory}} \\
VGGDrive~\cite{wang2026vggdrive} & 7B & 98.6 & \underline{96.3} & 99.4 & \textbf{99.9} & \textbf{87.9} & \underline{98.2} & \underline{97.3} & \textbf{98.3} & 83.4 & 88.5 \\
LECDrive$^\ddagger$~\cite{lecdrive2026} & 7B & \underline{98.7} & \textbf{97.0} & \underline{99.5} & \textbf{99.9} & \textbf{87.9} & \textbf{98.4} & \underline{97.3} & \textbf{98.3} & 84.5 & \textbf{89.4} \\
Qwen3-VL-SFT & 4B & 98.6 & 95.3 & 99.4 & \underline{99.8} & 86.0 & 97.8 & 97.2 & \textbf{98.3} & \underline{88.4} & 87.3 \\
\rowcolor{gray!12}
\method & 4B & \textbf{98.9} & 96.2 & \textbf{99.6} & \textbf{99.9} & \underline{86.2} & 98.1 & \textbf{97.6} & \textbf{98.3} & \textbf{88.8} & \underline{88.7} \\
\bottomrule
\end{tabular}}
\end{table}

\begin{table*}[t]
\centering
\caption{\textbf{NAVSIM v2 navhard two-stage.} Subscores and EPDMS of the checkpoints of~\cref{tab:navsim} without further training. S1 scores the recorded frames and S2 views rendered around perturbed ego positions, and the combined EPDMS aggregates both. Best and second best are marked within each group. Constant velocity, the ego-status MLP and LTF are from the official leaderboard~\cite{cao2025pseudosim}, and the VLM rows from CAR-VLA~\cite{carvla2026}. With the corrected official scorer that we use, constant velocity reaches 11.5 against the official 11.4. $^\ast$Trained with reinforcement learning. $^\ddagger$\emph{Contemporaneous} work, first publicly available after September 15, 2026.}
\label{tab:navhard}
\small
\begin{tabular}{@{}llcccccccccccc@{}}
\toprule
& & & & & & & & & & & & \multicolumn{2}{c}{EPDMS} \\
\cmidrule(l){13-14}
Method & Size & Stage & NC & DAC & DDC & TLC & EP & TTC & LK & HC & EC & Stage & Combined \\
\midrule
 & & S1 & 88.8 & 42.8 & 70.6 & 99.3 & 77.5 & 87.3 & 78.6 & 97.1 & 60.4 & -- &  \\
\multirow{-2}{*}{Constant velocity} & \multirow{-2}{*}{--} & S2 & 83.2 & 59.1 & 76.5 & 98.0 & 71.3 & 81.1 & 47.9 & 97.1 & 61.9 & -- & \multirow{-2}{*}{11.4} \\
 & & S1 & 93.2 & 55.7 & 86.6 & 99.3 & 81.2 & 92.2 & 83.5 & 97.5 & 77.7 & -- &  \\
\multirow{-2}{*}{Ego-status MLP} & \multirow{-2}{*}{--} & S2 & 77.2 & 51.9 & 74.4 & 98.2 & 77.1 & 75.0 & 40.8 & 97.8 & 79.8 & -- & \multirow{-2}{*}{14.1} \\
\midrule\midrule
\multicolumn{14}{@{}l}{\emph{End-to-end planners}} \\
 & & S1 & 96.2 & 79.5 & 99.1 & 99.5 & 84.1 & 95.1 & 94.2 & 97.5 & 79.1 & -- &  \\
\multirow{-2}{*}{LTF~\cite{transfuser2023}} & \multirow{-2}{*}{--} & S2 & 77.7 & 70.2 & 84.2 & 98.0 & 85.1 & 75.6 & 45.4 & 95.7 & 75.9 & -- & \multirow{-2}{*}{25.1} \\
\midrule\midrule
\multicolumn{14}{@{}l}{\emph{VLM with a planning head}} \\
 & & S1 & \textbf{96.8} & \underline{83.3} & \textbf{99.0} & \underline{99.6} & \textbf{84.6} & \underline{95.3} & \textbf{96.4} & \underline{97.6} & \textbf{78.2} & -- &  \\
\multirow{-2}{*}{DriveVLA-W0~\cite{drivevlaw02026}} & \multirow{-2}{*}{8B} & S2 & 76.8 & 64.3 & \underline{79.9} & 98.3 & \textbf{89.2} & 75.0 & \textbf{46.8} & 95.8 & \underline{53.1} & -- & \multirow{-2}{*}{24.4} \\
 & & S1 & 95.8 & \textbf{87.6} & 97.8 & \textbf{99.8} & \underline{84.4} & 94.7 & 92.9 & \textbf{97.8} & 28.9 & \textbf{71.1} &  \\
\multirow{-2}{*}{SGDrive~\cite{sgdrive2026}} & \multirow{-2}{*}{2B} & S2 & \underline{79.4} & \textbf{65.4} & 79.1 & \textbf{98.9} & \underline{88.9} & \underline{75.3} & 42.7 & \underline{96.4} & 29.6 & \underline{35.2} & \multirow{-2}{*}{\underline{25.5}} \\
 & & S1 & \underline{96.4} & 78.9 & \underline{98.7} & \textbf{99.8} & 82.6 & \textbf{95.6} & \underline{94.4} & \underline{97.6} & \underline{74.2} & \underline{67.7} &  \\
\multirow{-2}{*}{ReCogDrive$^\ast$~\cite{recogdrive2025}} & \multirow{-2}{*}{8B} & S2 & \textbf{80.2} & \underline{65.0} & \textbf{82.4} & \underline{98.7} & 85.2 & \textbf{76.9} & \underline{43.8} & \textbf{96.6} & \textbf{71.8} & \textbf{37.6} & \multirow{-2}{*}{\textbf{25.7}} \\
\midrule\midrule
\multicolumn{14}{@{}l}{\emph{VLM decoding the trajectory}} \\
 & & S1 & 96.0 & \textbf{92.2} & 98.8 & \textbf{99.6} & \textbf{86.5} & 94.9 & \textbf{94.7} & \textbf{97.6} & 73.8 & \textbf{79.3} &  \\
\multirow{-2}{*}{CAR-VLA$^{\ast\ddagger}$~\cite{carvla2026}} & \multirow{-2}{*}{4B} & S2 & 79.0 & \textbf{77.9} & \textbf{85.3} & 97.7 & \textbf{91.8} & 74.7 & \textbf{52.2} & 95.0 & 57.8 & \textbf{43.5} & \multirow{-2}{*}{\textbf{35.0}} \\
 & & S1 & \underline{97.3} & 80.0 & \underline{98.9} & \textbf{99.6} & \underline{82.2} & \underline{96.2} & \underline{94.2} & \textbf{97.6} & \underline{79.6} & 69.2 &  \\
\multirow{-2}{*}{Qwen3-VL-SFT} & \multirow{-2}{*}{4B} & S2 & \underline{81.7} & 71.1 & 82.1 & \textbf{98.4} & 82.9 & \underline{78.2} & \underline{45.2} & \underline{96.2} & \underline{79.1} & 40.2 & \multirow{-2}{*}{28.4} \\
\rowcolor{gray!12}
 & & S1 & \textbf{98.9} & \underline{86.0} & \textbf{99.7} & \textbf{99.6} & \underline{82.2} & \textbf{97.6} & 93.8 & \textbf{97.6} & \textbf{81.3} & \underline{76.3} &  \\
\rowcolor{gray!12}
\multirow{-2}{*}{\method} & \multirow{-2}{*}{4B} & S2 & \textbf{81.8} & \underline{73.4} & \underline{84.7} & \underline{98.2} & \underline{83.9} & \textbf{78.8} & 44.6 & \textbf{96.6} & \textbf{79.7} & \underline{41.0} & \multirow{-2}{*}{\underline{31.3}} \\
\bottomrule
\end{tabular}
\end{table*}

\label{sec:supp:wod}
\paragraph{WOD-E2E.} Fine-tuned on the training split of WOD-E2E~\cite{xu2026wode2e} (\cref{tab:supp:settings}), \method improves on Qwen3-VL-SFT in all 11 scenario types on the test split (\cref{tab:wod-test-sft}), and comes within 0.07 RFS of the best VLM without reinforcement learning. With the same fine-tuning, Qwen3-VL-SFT reaches 7.62, and we attribute the 0.22 gain of \method over it to the multi-teacher distillation. The best VLM, Poutine-Base~\cite{rowe2025poutine} (7.91), is pre-trained on 83 hours of additional driving video. \method reaches its scores with the unaltered VLM, which writes the trajectory as text, without a planning head, a reasoning stage or reinforcement learning. Keeping the VLM unaltered is meant to retain its open-set knowledge, and \method scores the highest in the table on foreign object debris (8.14), the scenarios with rare objects such as animals or furniture on the road. It also scores the highest on single-lane maneuvers (8.47), and the second highest on multi-lane maneuvers, special vehicles and others. On Spotlight, a set of manually selected challenging scenarios, \method ranks second among the methods that report it (7.10), and as on navhard (\cref{tab:navhard}), its gain over Qwen3-VL-SFT is larger there (0.31 against 0.22 overall), which is where the distilled geometry and motion should matter most.

\begin{table*}[t]
\centering
\caption{\textbf{WOD-E2E test split.} RFS overall (All), on the Spotlight category (Spot.) and per scenario type, and ADE in meters at 3 and 5\,s, for VLMs fine-tuned without reinforcement learning. Methods that also report a variant with reinforcement learning are listed without it. Rows come from the public leaderboard (November 2026) where an entry matches the published method, and otherwise from the paper. Cons.\ construction, Int.\ intersections, Ped.\ pedestrians, Cyc.\ cyclists, ML and SL multi-lane and single-lane maneuvers, Cut cut-ins, FOD foreign object debris, SV special vehicles, Oth.\ others. Best and second best are in bold and underlined.}
\label{tab:wod-test-sft}
\small
\setlength{\tabcolsep}{3.6pt}
\begin{tabular}{@{}llcccccccccccccc@{}}
\toprule
& & \multicolumn{12}{c}{RFS} & \multicolumn{2}{c}{ADE} \\
\cmidrule(lr){3-14}\cmidrule(l){15-16}
Method & Size & All & Spot. & Cons. & Int. & Ped. & Cyc. & ML & SL & Cut & FOD & SV & Oth. & 3\,s & 5\,s \\
\midrule
NaiveEMMA~\cite{xu2026wode2e} & -- & 7.53 & 6.60 & 8.27 & 7.62 & 7.67 & 7.52 & 7.30 & 7.85 & \textbf{7.87} & 7.76 & 7.46 & 6.89 & 1.32 & 3.02 \\
dVLM-AD~\cite{ma2025dvlmad} & 8B & 7.63 & 6.56 & 8.12 & \underline{7.97} & 7.68 & \underline{7.58} & 7.64 & 8.11 & 7.45 & \underline{8.07} & 7.58 & 7.22 & 1.28 & 3.02 \\
HMVLM~\cite{wang2025hmvlm} & 3B & 7.74 & 6.73 & \textbf{8.67} & 7.90 & 7.86 & 7.39 & 7.56 & 8.36 & 7.58 & 7.88 & 7.97 & 7.20 & 1.33 & 3.07 \\
MindVLA-U1~\cite{huang2026mindvla} & 2B & 7.77 & -- & -- & -- & -- & -- & -- & -- & -- & -- & -- & -- & \textbf{1.16} & \underline{2.67} \\
Qwen-Drive-1.0-SFT~\cite{qwendrive2026} & 4B & 7.78 & -- & -- & -- & -- & -- & -- & -- & -- & -- & -- & -- & \underline{1.19} & \textbf{2.65} \\
Fast-dDrive~\cite{zhang2026fastddrive} & 3B & 7.82 & 6.67 & \underline{8.53} & 7.87 & \textbf{7.91} & 7.49 & 7.66 & \underline{8.40} & \textbf{7.87} & 7.90 & \underline{8.20} & \textbf{7.57} & 1.25 & 2.91 \\
DriveMA-2B-SFT~\cite{zheng2026drivema} & 2B & 7.89 & \textbf{7.19} & -- & -- & -- & -- & -- & -- & -- & -- & -- & -- & -- & 2.77 \\
BEV-Forcing~\cite{azevedo2026bevforcing} & 2B & \underline{7.90} & -- & -- & -- & -- & -- & -- & -- & -- & -- & -- & -- & -- & 2.89 \\
Poutine-Base~\cite{rowe2025poutine} & 3B & \textbf{7.91} & 7.04 & 8.52 & \textbf{8.04} & \underline{7.87} & \textbf{7.82} & \textbf{7.89} & 8.37 & \underline{7.83} & 8.05 & \textbf{8.22} & 7.37 & 1.27 & 2.94 \\
Qwen3-VL-SFT & 4B & 7.62 & 6.79 & 7.93 & 7.91 & 7.70 & 7.28 & 7.58 & 8.17 & 7.46 & 7.82 & 8.09 & 7.15 & 1.33 & 3.22 \\
\rowcolor{gray!12}
\method & 4B & 7.84 & \underline{7.10} & 8.43 & 7.92 & 7.85 & 7.42 & \underline{7.78} & \textbf{8.47} & 7.54 & \textbf{8.14} & \underline{8.20} & \underline{7.45} & 1.29 & 3.06 \\
\bottomrule
\end{tabular}
\end{table*}

\subsection{Benchmark Fine-Tuning}
\label{sec:supp:continuations}
\label{sec:supp:protocol}

For a fair comparison with published methods, \method is fine-tuned for two epochs on each benchmark in the main paper, and so is the control, Qwen3-VL-SFT (\cref{tab:surds,tab:nuinstruct,tab:planning}). \method improves on Qwen3-VL-SFT both with and without this fine-tuning. At stage two, \method reaches a text $\delta_1$ of 0.854, 82.2 on SURDS, 46.6 on NuInstruct and a collision rate of 0.17\,\%, against 0.120, 77.5, 39.0 and 0.30\,\% for Qwen3-VL-SFT. Here SURDS uses the official single image, as in~\cref{tab:surds}, while~\cref{tab:supp:continuations} uses our six views, as in~\cref{tab:ablations-main}.

\medskip
\noindent\textit{Competing benchmarks.} The fine-tuned models show where the benchmarks compete (\cref{tab:supp:continuations}). Fine-tuning on SURDS raises its yaw accuracy by 7.5 points but lowers NuInstruct by 5.0, mostly in the risk-object mAP, and fine-tuning on NuInstruct lowers SURDS by 1.9, mostly in yaw. Qwen3-VL-SFT shows the same trade-off, losing 4.2 points on NuInstruct when fine-tuned on SURDS and 2.6 on SURDS when fine-tuned on NuInstruct, so it comes from the benchmarks and not from distillation. We therefore fine-tune on each benchmark separately, so that each comparison shows \method's full potential trained for that benchmark rather than a compromise between benchmarks.

\medskip
\noindent\textit{Distillation for planning.} Fine-tuning on the distillation objectives alone, which contain no trajectories, lowers the collision rate of \method from 0.17 (stage two) to 0.10\,\%, with the same budget as the other benchmark fine-tunings. Fine-tuning on planning itself reaches 0.13\,\% and a higher L2 (0.34 against 0.33). We attribute the difference to the sharper perception that the distillation targets train. The distillation fine-tuning also changes depth and SURDS less, so it competes less with these benchmarks, while general ability falls by 0.8 points. This finding supports the premise of the main paper, that richer physical supervision improves driving, and~\cref{tab:planning} therefore reports this model. Qwen3-VL-SFT has no distillation objectives, and fine-tuned on planning its collision rate rises from 0.30 to 0.35\,\%.

\begin{table*}[t]
\centering
\caption{\textbf{Benchmark fine-tuning of \method.} Both models at stage two and after fine-tuning on one benchmark, with the columns of~\cref{tab:ablations-main}. Qwen3-VL-SFT is the control on the same base VLM, trained without the distillation and the perception questions.}
\label{tab:supp:continuations}
\footnotesize
\setlength{\tabcolsep}{3.5pt}
\begin{tabular}{@{}l c ccc ccccc cc c@{}}
\toprule
 & Depth & \multicolumn{3}{c}{SURDS} & \multicolumn{5}{c}{NuInstruct} & \multicolumn{2}{c}{Planning} & Gen.VQA \\
\cmidrule(lr){2-2}\cmidrule(lr){3-5}\cmidrule(lr){6-10}\cmidrule(lr){11-12}\cmidrule(lr){13-13}
Model & $\delta_1\uparrow$ & Score & Yaw & Dist. & Avg$^\ast$ & Ego$\downarrow$ & Other$\downarrow$ & Speed$\downarrow$ & mAP & L2$\downarrow$ & Col.$\downarrow$ & change \\
\midrule
\method, stage two & 0.854 & 82.6 & 72.0 & 84.9 & 46.6 & 0.49 & 1.19 & 2.06 & 42.5 & 0.33 & 0.17 & $-3.8$ \\
\quad + SURDS & 0.795 & 85.0 & 79.5 & 84.8 & 41.6 & 0.89 & 1.73 & 2.36 & 29.6 & 0.34 & 0.21 & $-3.7$ \\
\quad + NuInstruct & 0.828 & 80.7 & 64.6 & 83.5 & 47.4 & 0.50 & 1.18 & 1.96 & 45.0 & 0.33 & 0.18 & $-4.0$ \\
\quad + Planning & 0.838 & 81.5 & 71.2 & 84.0 & 46.6 & 0.59 & 1.27 & 2.22 & 43.9 & 0.34 & 0.13 & $-3.7$ \\
\quad + Distillation & 0.853 & 82.0 & 71.6 & 84.3 & 46.4 & 0.52 & 1.18 & 2.06 & 42.1 & 0.33 & 0.10 & $-4.6$ \\
\midrule
Qwen3-VL-SFT, stage two & 0.120 & 73.4 & 42.9 & 78.9 & 39.0 & 1.25 & 1.44 & 2.59 & 18.7 & 0.36 & 0.30 & $-4.2$ \\
\quad + SURDS & 0.142 & 79.1 & 58.8 & 82.4 & 34.8 & 1.85 & 1.90 & 2.73 & 10.2 & 0.36 & 0.30 & $-5.2$ \\
\quad + NuInstruct & 0.147 & 70.8 & 33.0 & 77.3 & 39.7 & 1.14 & 1.33 & 2.53 & 21.6 & 0.35 & 0.33 & $-4.9$ \\
\quad + Planning & 0.135 & 70.2 & 38.6 & 77.3 & 37.2 & 1.31 & 1.54 & 2.61 & 13.1 & 0.37 & 0.35 & $-5.9$ \\
\bottomrule
\end{tabular}
\end{table*}

\subsection{Additional Ablations}
\label{sec:supp:ablations}
\label{sec:supp:phis}

\paragraph{Effect of PHI-S.} Balancing the teachers with PHI-S improves SURDS, the collision rate and general ability (\cref{tab:supp:phis-downstream}). Without it, the yaw questions of SURDS fall from 72.0 to 66.7, the collision rate rises from 0.17 to 0.21\,\%, and general ability falls 4.8 points instead of 3.8, while the text depth and NuInstruct are marginally higher. The diagnostics show the same trade-off. Without PHI-S, the geometry answers improve slightly, while the similarity answers and the decoded flow get worse (\cref{tab:supp:complete-perception,tab:supp:complete-flow}). Without balancing, the geometry teacher thus appears to gain in the shared tokens at the cost of semantics and motion.

\begin{table*}[t]
\centering
\caption{\textbf{Downstream effect of PHI-S.}}
\label{tab:supp:phis-downstream}
\footnotesize
\setlength{\tabcolsep}{4.5pt}
\begin{tabular}{@{}l c ccc ccccc cc c@{}}
\toprule
& Depth & \multicolumn{3}{c}{SURDS} & \multicolumn{5}{c}{NuInstruct} & \multicolumn{2}{c}{Planning} & Gen.VQA \\
\cmidrule(lr){2-2}\cmidrule(lr){3-5}\cmidrule(lr){6-10}\cmidrule(lr){11-12}\cmidrule(lr){13-13}
Model & $\delta_1\uparrow$ & Score & Yaw & Dist. & Avg$^\ast$ & Ego$\downarrow$ & Other$\downarrow$ & Speed$\downarrow$ & mAP & L2$\downarrow$ & Col.$\downarrow$ & change \\
\midrule
w/o PHI-S & \textbf{0.857} & 81.0 & 66.7 & 84.2 & \textbf{46.7} & \textbf{0.40} & 1.26 & 2.07 & \textbf{43.4} & 0.34 & 0.21 & $-4.8$ \\
\rowcolor{gray!12}
\method & 0.854 & \textbf{82.6} & \textbf{72.0} & \textbf{84.9} & 46.6 & 0.49 & \textbf{1.19} & \textbf{2.06} & 42.5 & \textbf{0.33} & \textbf{0.17} & $\mathbf{-3.8}$ \\
\bottomrule
\end{tabular}
\end{table*}

\label{sec:supp:lora}

\begin{table*}[t]
\begin{minipage}[t]{\columnwidth}
\centering
\caption{\textbf{Where to adapt.} Stage-two models with LoRA adapters of rank $r$ on the attention (Attn.) and feed-forward (FFN) layers of the language model and on the vision encoder.}
\label{tab:lora}
\scriptsize
\setlength{\tabcolsep}{1.5pt}
\begin{tabular}{@{}lrrrrrr@{}}
\toprule
Placement & $\delta_1$ & SURDS & NuInstr. & L2 & Col. & Gen.VQA \\
\midrule
a) Attn., $r=16$ & 0.791 & 75.1 & 42.5 & 0.33 & 0.29 & $-0.9$ \\
b) Attn., $r=128$ & 0.822 & 79.1 & 44.9 & 0.33 & 0.23 & $-9.0$ \\
c) Attn.\ + FFN, $r=16$ & 0.813 & 78.2 & 44.2 & 0.34 & 0.30 & $-2.7$ \\
d) Attn.\ + vision, $r=16$ & 0.848 & 79.6 & 45.0 & 0.32 & 0.16 & $-3.3$ \\
\rowcolor{gray!12}
e) \method, Attn.\ + FFN + vision & 0.854 & 82.6 & 46.6 & 0.33 & 0.17 & $-3.8$ \\
f) \method w/o general VQA & 0.861 & 83.4 & 48.1 & 0.35 & 0.18 & $-15.9$ \\
\bottomrule
\end{tabular}
\end{minipage}\hfill
\begin{minipage}[t]{\columnwidth}
\centering
\caption{\textbf{Which layer to align.} Stage-two models that align the features at layer 18 of the language model or at all of its layers, compared with the last layer as in \method.}
\label{tab:supp:layers}
\footnotesize
\setlength{\tabcolsep}{3pt}
\begin{tabular}{@{}lcccccc@{}}
\toprule
Aligned layer & $\delta_1$ & SURDS & NuInstr. & L2 & Col. & Gen.VQA \\
\midrule
Layer 18 & 0.853 & 81.2 & 46.1 & 0.34 & 0.22 & $-6.3$ \\
All layers & 0.850 & 80.8 & 46.4 & 0.33 & 0.20 & $-4.9$ \\
\rowcolor{gray!12}
Last layer (\method) & 0.854 & 82.6 & 46.6 & 0.33 & 0.17 & $-3.8$ \\
\bottomrule
\end{tabular}
\end{minipage}
\end{table*}

\paragraph{Where to Adapt.} \Cref{tab:lora} varies where the LoRA adapters sit, on the stage-two recipe of \method. Since \method adds no tokens or modules for the teachers, the adapters are the only parameters that change the patch tokens, which makes their placement an important design choice. The rank $r$ uses the LoRA scaling $\alpha=2r$. Adapters on the attention layers of the language model alone keep the most general ability ($-0.9$) but fit the teachers poorly, with a text $\delta_1$ of 0.791 and a SURDS score of 75.1. Raising their rank to 128 recovers part of the gap at a loss of general ability ($-9.0$), and adding the feed-forward layers instead recovers less but keeps more general ability ($-2.7$). Adapting the vision encoder, which produces the patch tokens that the teachers supervise, raises the text $\delta_1$ to 0.848 at a loss of general ability of $-3.3$. Adding the feed-forward layers to it gives the best depth, SURDS and NuInstruct of the placements, at a loss of general ability of $-3.8$, and is the recipe of \method. All placements train with the general conversations. Without them (f), \method gains at most 1.5 points on the driving benchmarks but loses 15.9 points of general ability instead of 3.8. We keep them, since they retain most of the base model's general ability at little cost to driving.

\label{sec:supp:layers}

\paragraph{Which Layer to Align.} \Cref{tab:supp:layers} compares the layer variants of~\cref{sec:supp:layer} with aligning the last layer. Layer 18 matches it in depth, scores 1.4 points lower on SURDS, has a higher collision rate (0.22 against 0.17\,\%) and loses more general ability ($-6.3$ against $-3.8$). With all layers, SURDS is 1.8 points lower (80.8 against 82.6) and the collision rate is higher (0.20\,\%), while depth and NuInstruct stay close. Neither variant improves on the last layer.

\label{sec:supp:variants}

\paragraph{Model Size.} \Cref{tab:supp:sizes} compares \method with Qwen3-VL-SFT at 2B and 4B, at stage two and on NAVSIM after fine-tuning on navtrain, with the columns of~\cref{tab:ablations-main} and the general change against the base model of the same size. At both sizes, \method improves on its control in depth, SURDS, NuInstruct, the collision rate and PDMS. At 2B it loses 1.9 points more general ability than its control ($-4.4$ against $-2.5$), possibly because the smaller model has less capacity, while at 4B it loses less ($-3.8$ against $-4.2$).

\begin{table*}[t]
\centering
\caption{\textbf{Both model sizes, 2B and 4B.} Stage-two models with the columns of~\cref{tab:ablations-main}, PDMS after fine-tuning on navtrain, and the general change from the base model of the same size.}
\label{tab:supp:sizes}
\small
\setlength{\tabcolsep}{5pt}
\begin{tabular}{@{}ll c cc c cc c c@{}}
\toprule
& & Depth & \multicolumn{2}{c}{SURDS} & NuInstruct & \multicolumn{2}{c}{Planning} & NAVSIM & Gen.VQA \\
\cmidrule(lr){3-3}\cmidrule(lr){4-5}\cmidrule(lr){6-6}\cmidrule(lr){7-8}\cmidrule(lr){9-9}\cmidrule(lr){10-10}
Model & Size & $\delta_1\uparrow$ & Score & Yaw & Avg$^\ast$ & L2$\downarrow$ & Col.$\downarrow$ & PDMS & change \\
\midrule
Qwen3-VL-SFT & 2B & 0.011 & 72.3 & 36.4 & 39.1 & 0.34 & 0.20 & 87.4 & $-2.5$ \\
\method & 2B & 0.841 & 77.4 & 57.1 & 46.3 & 0.33 & 0.13 & 87.7 & $-4.4$ \\
\midrule
Qwen3-VL-SFT & 4B & 0.120 & 73.4 & 42.9 & 39.0 & 0.36 & 0.30 & 87.0 & $-4.2$ \\
\method & 4B & 0.854 & 82.6 & 72.0 & 46.6 & 0.33 & 0.17 & 88.3 & $-3.8$ \\
\bottomrule
\end{tabular}
\end{table*}

\subsection{Qualitative Results}
\label{sec:supp:qualitative}
\paragraph{Patch tokens against teacher tokens.}
\label{sec:supp:teacher-tokens}

\begin{figure*}[t]
\centering
\includegraphics[width=\textwidth,page=1]{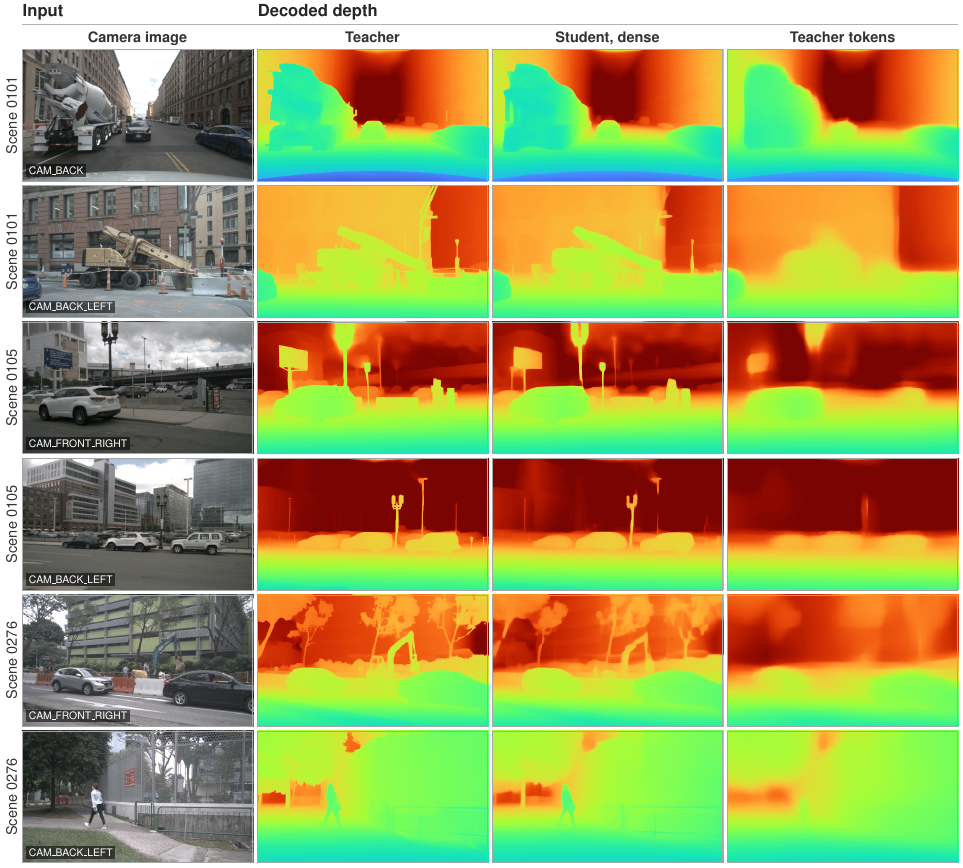}
\caption{\textbf{Qualitative examples of decoded depth.} Columns show the camera image, the teacher's depth, and the depth decoded from the student's patch tokens and from the teacher tokens of the ablation.}
\label{fig:supp:teacher-tokens-depth}
\end{figure*}

\begin{figure*}[t]
\centering
\includegraphics[width=\textwidth,page=2]{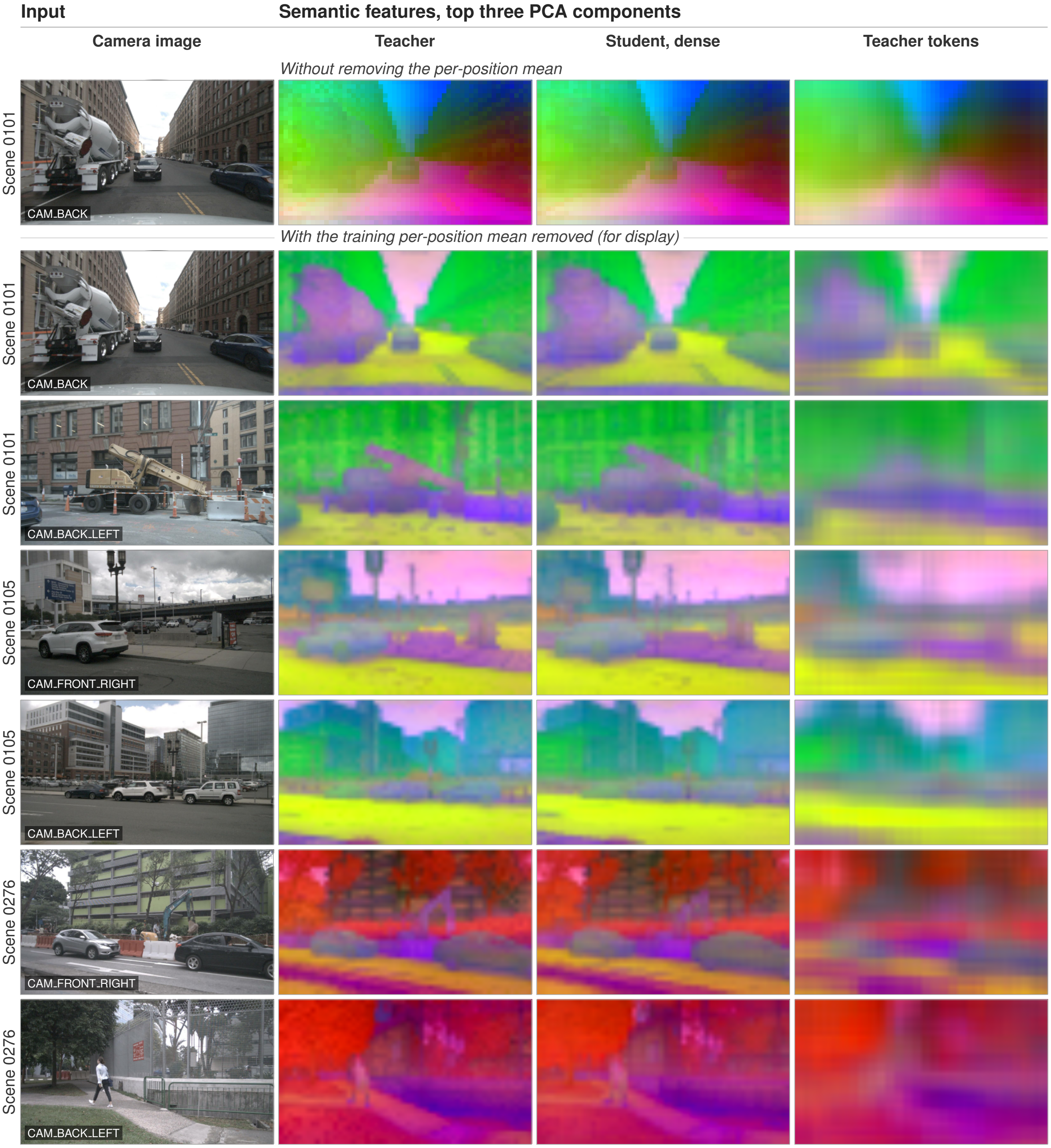}
\caption{\textbf{Qualitative examples of semantic features.} Columns show the camera image, the teacher's features, and the features decoded from the student's patch tokens and from the teacher tokens of the ablation. The top row shows the first view of scene 0101 without removing the per-position mean, where the leading principal components follow the position in the image rather than its content. In the other rows, the per-position mean of the training set is removed from all three sources (for display only).}%
\label{fig:supp:teacher-tokens-dino}
\end{figure*}

\begin{figure*}[t]
\centering
\includegraphics[width=\textwidth,page=3]{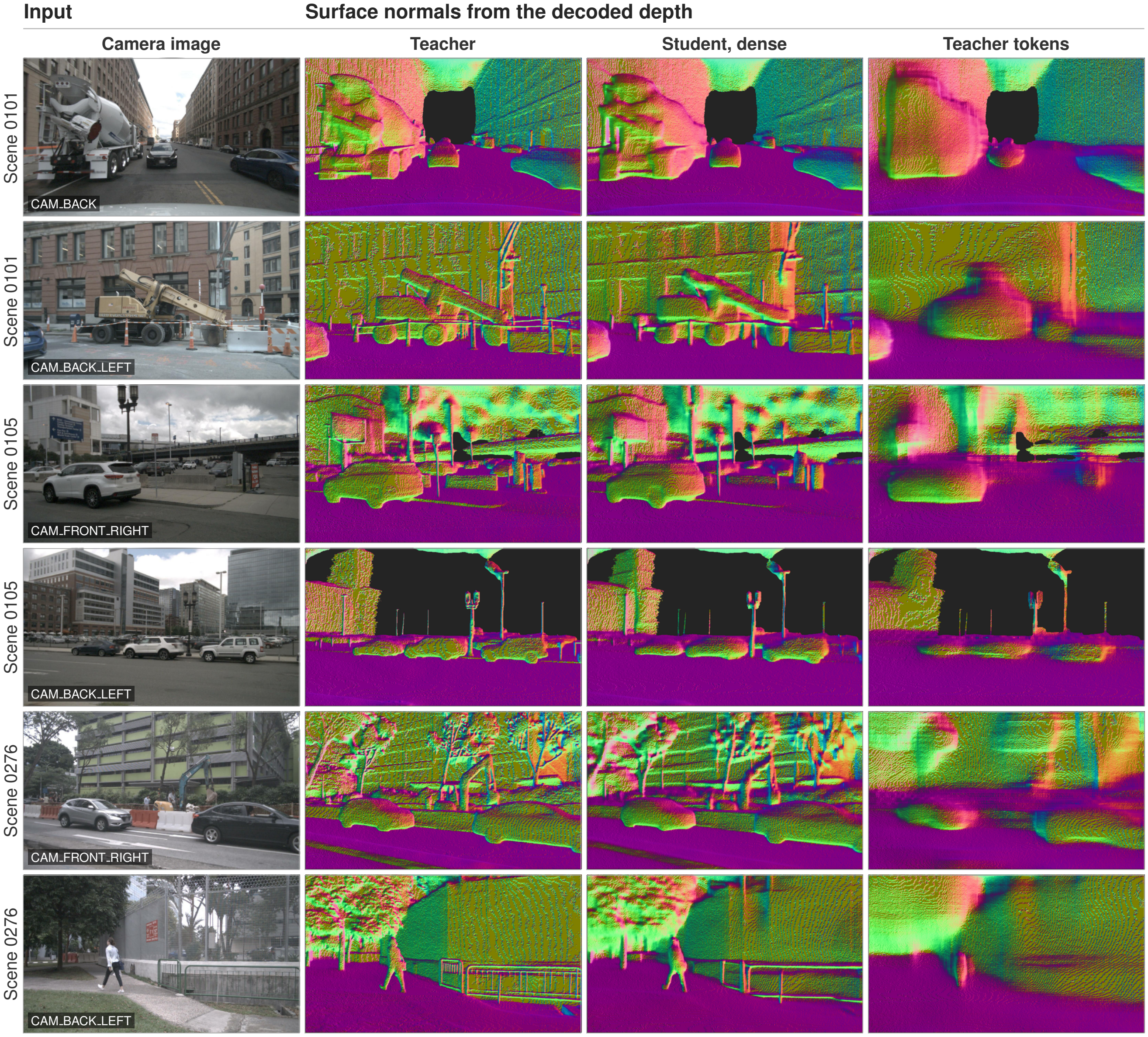}
\caption{\textbf{Qualitative examples of surface normals.} Columns show the camera image and the normals computed from the three depths of~\cref{fig:supp:teacher-tokens-depth}. Black pixels lie beyond 80\,m in the teacher depth.}
\label{fig:supp:teacher-tokens-normal}
\end{figure*}

\begin{figure*}[t]
\centering
\includegraphics[width=\textwidth,page=4]{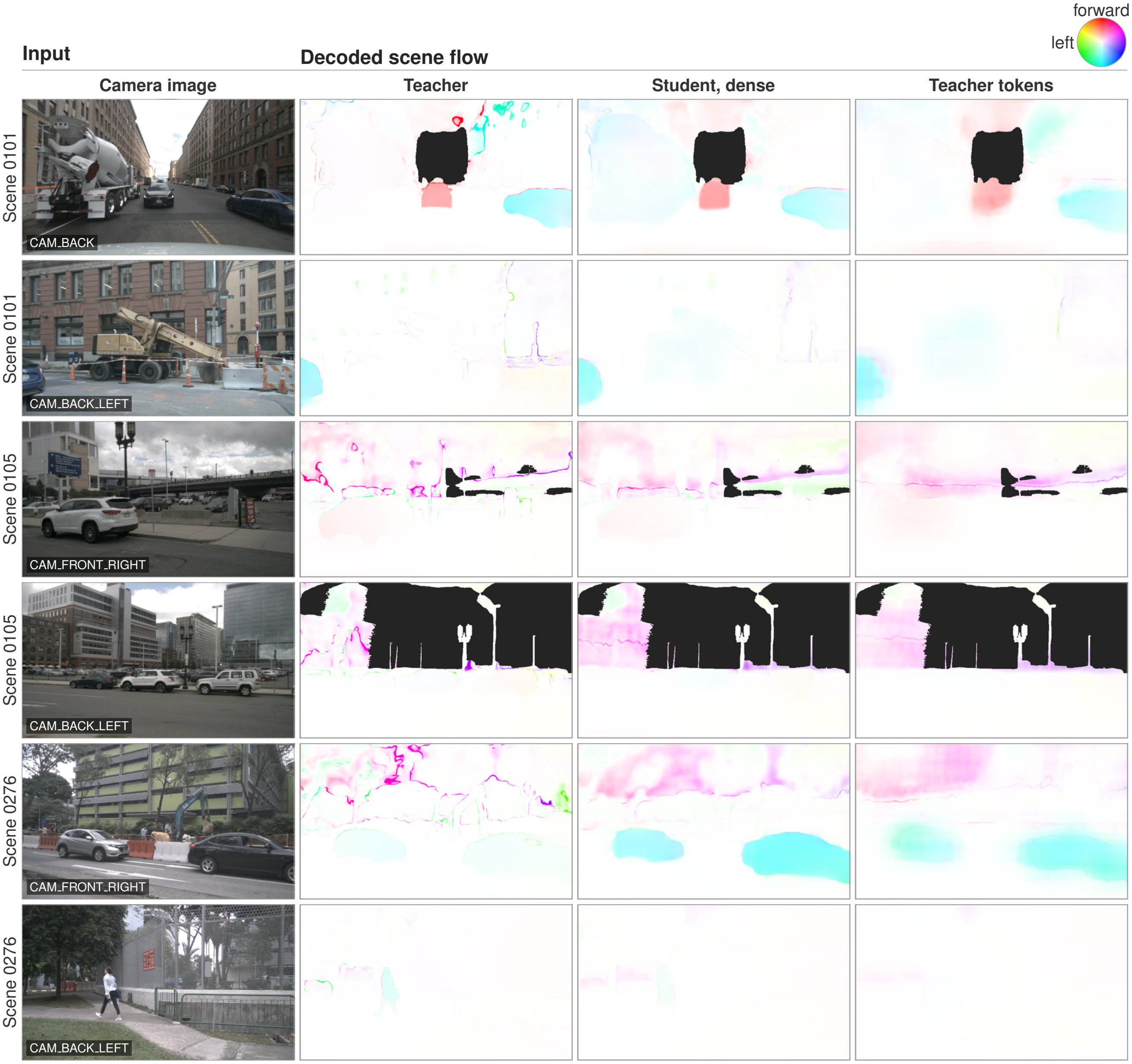}
\caption{\textbf{Qualitative examples of decoded scene flow.} Columns show the camera image, the teacher's flow, and the flow decoded from the student's patch tokens and from the teacher tokens of the ablation. The 3D motion of each pixel over 0.5\,s, rotated into the ego frame. Hue gives the direction, as in the wheel at the top right, and saturation the speed up to 15\,m/s, with white for static. Black pixels lie beyond 80\,m in the teacher depth.}
\label{fig:supp:teacher-tokens-flow}
\end{figure*}

Distilling into the patch tokens gives sharper dense outputs than distilling into dedicated teacher tokens. \Cref{fig:supp:teacher-tokens-depth,fig:supp:teacher-tokens-dino,fig:supp:teacher-tokens-normal,fig:supp:teacher-tokens-flow} compare the decoded depth, semantic features, surface normals and scene flow of the two on six views of three validation keyframes. The normals show the difference most clearly. From the patch tokens they keep the fine structure of the teacher, such as the fence and the pedestrian, while from the teacher tokens they are blurred. The eight tokens per teacher must be upsampled to the teacher's grid (\cref{sec:supp:ablation-variants}), whereas every patch token is aligned at its own location. Decoded from the patch tokens, the depth is also more accurate (\cref{tab:supp:complete-depth}), without the 144 added tokens.

\begin{figure*}[t]
\centering
\includegraphics[width=0.95\textwidth]{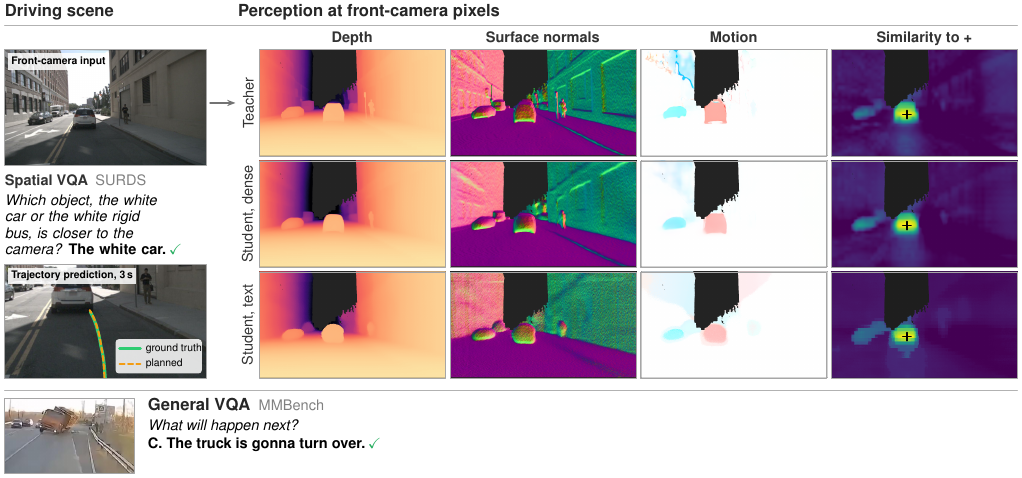}
\caption{\textbf{The outputs of \method} on one validation frame. Right: teacher targets (top), the student's dense readouts (middle) and its text answers to one perception question per pixel (bottom). Normals are computed from each row's depth over a four-pixel baseline, and similarity is to the pixel marked with a cross. Left: the input, a spatial question from SURDS~\cite{surds2025} and the planned trajectory against the ground truth. Bottom: a general question from MMBench~\cite{liu2024mmbench}. \checkmark{} marks a correct answer.}
\label{fig:supp:qualitative-full}
\end{figure*}

\begin{figure*}[t]
\centering
\includegraphics[width=0.95\textwidth]{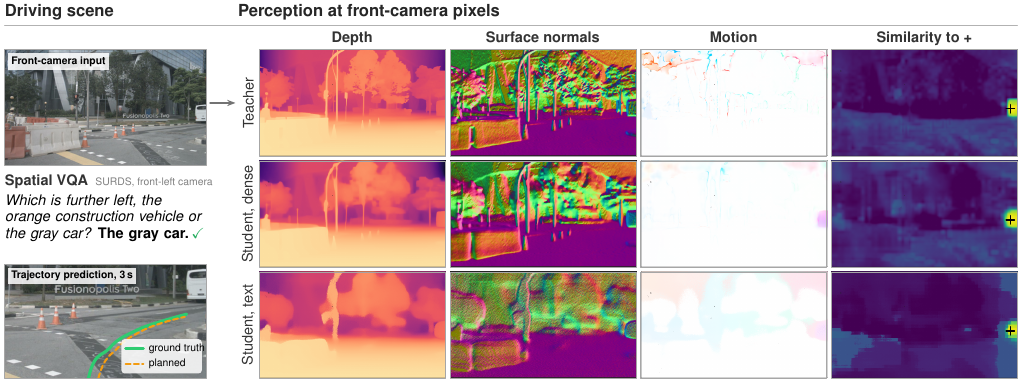}
\caption{\textbf{More outputs of \method.} Layout as in~\cref{fig:supp:qualitative-full}, on another validation frame.}
\label{fig:supp:qualitative-more}
\end{figure*}

\paragraph{Outputs of \method.} \Cref{fig:supp:qualitative-full} repeats~\cref{fig:qualitative} with the student's dense readouts, decoded from its patch tokens through the teachers' heads. \Cref{fig:supp:qualitative-more} gives another example, which shows a failure, where the model marks a parked bus as moving while the flow teacher shows it as static.

\clearpage

\end{document}